\documentclass[pdflatex,sn-apa,iicol]{sn-jnl}
\usepackage[T1]{fontenc}
\usepackage{lmodern,microtype}
\usepackage{amsmath,amssymb,amsthm,mathtools}
\usepackage{graphicx,booktabs,tabularx,array}
\usepackage{xcolor}
\usepackage{placeins}
\hypersetup{colorlinks=true,allcolors=blue!45!black,bookmarksdepth=2,
 pdftitle={Multi-Reference Steering of Frozen Image Generators via Learned Feedback and Spatial Composition},
 pdfauthor={Mahdi Safari, Mostafa Shamsi, Zahed Rahmati}}
\newcommand{\R}{\mathbb{R}}
\newcommand{\norm}[1]{\left\lVert #1\right\rVert}
\theoremstyle{thmstyleone}
\newtheorem{proposition}{Proposition}
\newcommand{\detailfigure}[4]{\begin{figure*}[htbp]\centering
\includegraphics[width=#2\linewidth]{#1}\caption{#3}\label{#4}\end{figure*}}

\shortcites{attendexcite,boundedattention,boxdiff,breakascene,casteer,cfg,composable,consistory,customdiffusion,ddpm,deepsets,dreambooth,feedback,flowmatching,flux,gligen,gru,holm,inferencescaling,ipadapter,lamic,messagepassing,mixofshow,mosaic,msdiffusion,multidiffusion,omnigen,refdrop,regionalprompting,reno,ryuboyd,selfguidance,universalguidance,uno}
\makeatletter
\newif\if@refdoi
\AtBeginDocument{%
 \let\sn@APACrefDOI\APACrefDOI \let\endsn@APACrefDOI\endAPACrefDOI
 \renewenvironment{APACrefDOI}{\global\@refdoitrue\sn@APACrefDOI}{\endsn@APACrefDOI}%
 \let\sn@PrintBackRefs\PrintBackRefs
 \def\PrintBackRefs{\global\@refdoifalse\sn@PrintBackRefs}%
 \let\sn@APACjournalVolNumPages\APACjournalVolNumPages
 \renewcommand{\APACjournalVolNumPages}[4]{\def\sn@pages{#4}\def\sn@comma{,}%
  \ifx\sn@pages\sn@comma\sn@APACjournalVolNumPages{#1}{#2}{#3}{}\unskip,%
  \else\sn@APACjournalVolNumPages{#1}{#2}{#3}{#4}\fi}}
\makeatother
\begin{document}

\title[Multi-Reference Steering of Frozen Image Generators]{Multi-Reference Steering of Frozen Image Generators via Learned Feedback and Spatial Composition}

\author[1]{\fnm{Mahdi} \sur{Safari}}\email{masfaromahdi@gmail.com}

\author[1]{\fnm{Mostafa} \sur{Shamsi}}\email{m\_shamsi@aut.ac.ir}

\author*[1]{\fnm{Zahed} \sur{Rahmati}}\email{zrahmati@aut.ac.ir}

\affil*[1]{\orgdiv{Department of Mathematics and Computer Science}, \orgname{Amirkabir University of Technology}, \orgaddress{\street{No. 424, Hafez Ave.}, \city{Tehran}, \postcode{15914}, \country{Iran}}}

\abstract{Reference photos let a user say exactly which objects should appear in a
generated image, yet generators given several photos often drop an object
or replace it with a generic look-alike. We steer a frozen flow-matching
generator with the differences between its own predictions with and
without each photo, and build two methods on this idea.
\emph{Learned feedback} uses a recurrent graph to strengthen often-missed photos early and respond to individual previews.
Without layout instructions, a blind reviewer found all four training photos matched
on 13/20 new seeds versus 2/20 without steering. The controller raises
the mean match score of the worst-reproduced photo from 0.51 to 0.74. Across 29 requests, restarting low-scoring runs at step 20 raised human-rated successes
from 19 to 27; early stopping would add 23\% to the controller's backbone calls. \emph{Single-photo composition}
needs no training: no query sees multiple photos, subtracting two
predictions with the same text isolates each photo's effect, and spatial masks place
each effect in one scene. In a blind human evaluation it succeeds in
seven of eight cases, against none for a published layout-aware
composition method; on sixteen new photos it matches the unmodified model
and always keeps the requested
scene.
With a short layout instruction, the unmodified model scores
0.931 and both methods 0.935, so learned
feedback helps most without a layout. Our analysis writes the
velocity of learned feedback exactly as the photos' separate effects plus a
joint remainder and bounds how each correction spreads.}

\keywords{Multi-subject image generation, Flow matching, Training-free guidance, Graph neural networks, Reference-based generation}

\maketitle

\section{Introduction}
Suppose a user gives photos of a robot, a backpack, a teapot and a duck,
and asks for all four in one room. We call them \emph{reference photos},
or simply photos. A generic robot or backpack is not
enough: each object should look like the one in its photo. Models that
accept several photos can still lose an object or replace it with a
generic version, and every added photo makes each model query longer.

At any step of sampling, we can ask the
frozen model for its velocity prediction with different photos as input,
while the current latent and noise level stay fixed. The difference
between two such predictions, which we call a \emph{field},
shows how a photo would change the next update. Adding fields to the
prediction steers one sampling run, so every object forms in the same image.

\begin{figure*}[t]
\centering
\includegraphics{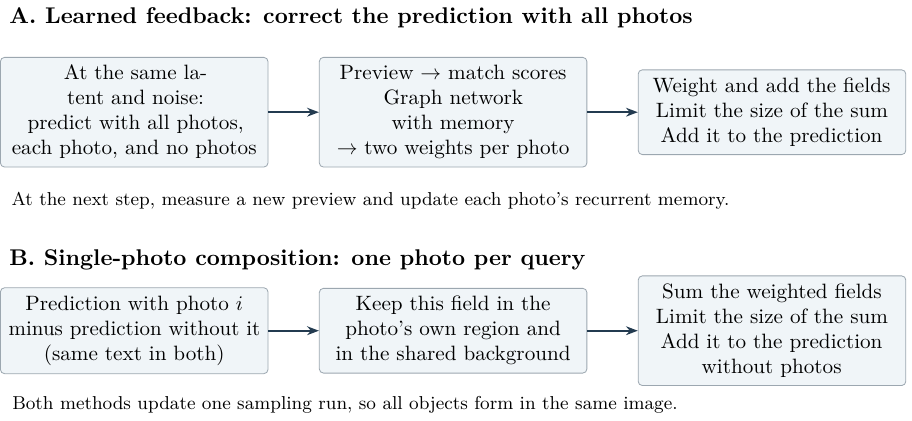}
\caption{Two ways to steer one sampling run. Each model prediction is a
velocity that updates the current latent. In A, a network chooses the
weights from the preview and the fields. In B, given spatial masks decide
where each field acts. Both recompute all predictions after every update.
Only A trains a controller.}
\label{fig:overview}
\end{figure*}

We use fields in two ways. \textbf{Learned feedback} (Study I) keeps the
model's prediction with all photos and corrects it with a small graph
network, which watches how well each photo is reproduced in the
\emph{preview}, the model's current estimate of the final image. When
a photo's match score is still low at step 20 of 50, the run restarts from
new noise. \textbf{Single-photo composition} (Study II) drops the prediction with
all photos altogether. It adds each photo's field in that photo's region and
in the shared background, with a fixed rule that needs no training.
Figure~\ref{fig:overview} compares the two.

One identity connects the two methods. The model's prediction with all
photos equals its prediction without photos, plus each photo's field, plus a
\emph{joint remainder}, the part that appears only when the photos are given
together. A method of this kind is therefore described by one gain per photo
and by the share of the joint remainder that it keeps. The unmodified model
sets all of these to one. Learned feedback chooses the gains with a trained
network and keeps most of the remainder. Single-photo composition gives each
field a gain that depends on the position in the image and drops the
remainder, so it never needs a query with all photos.
Section~\ref{sec:math} develops this view, and Section~\ref{sec:restart}
uses it to read what the trained controller learned.

Our contributions are:
\begin{enumerate}
\item \textbf{A new control signal for frozen generators.} The difference
between a generator's own predictions with and without a photo, taken at
the same state, steers one sampling run toward that photo. Both of our
methods build on it, and neither changes a single weight of the generator.
\item \textbf{Learned graph feedback.} To our knowledge, the first learned
closed-loop controller for generation from several reference photos. A
recurrent graph network with fewer than 0.01\% of the generator's
parameters reads an identity-aware match score of every photo while the
image forms; it is trained through a learned response
model, without a single gradient through the generator, and the same
score restarts runs in which a photo is still failing at step 20. It lifts the
worst-reproduced photo from \textbf{0.51 to 0.74}, the best of six systems,
and to \textbf{0.90} when failing runs restart; in a blind rating, all
four objects match their photos in \textbf{13 of 20} images against
\textbf{2} for the unmodified model, and in \textbf{19} with restarts.
It adds a photo it has
never seen without retraining in one three-photo test; native conditioning also succeeds there.
\item \textbf{Single-photo composition.} A training-free method that never
shows the model two photos at once. For fixed photo sizes, adding photos
increases the number of queries, not the length of each query. In blind human
evaluations it succeeds in \textbf{7 of 8} cases where LAMIC, a published
method on a model three times larger, succeeds in \textbf{none}; on
sixteen new photos it succeeds in \textbf{7/8} cases versus \textbf{1/8} for regional fusion and keeps the
requested scene every time.
\item \textbf{Exact theory for both methods.} An exact decomposition shows
what joint conditioning adds beyond the separate photos and which
directions each method can reach. It describes both methods with one
gain per photo and one share of a joint remainder, and in these terms the
trained controller raises the gains of the two objects that the unmodified
model loses most often to about \textbf{1.5}. Proofs show that the controller treats
all photos alike, that every correction is bounded and stable, and how it
travels to the final image.
\end{enumerate}

The two methods answer two questions: can feedback repair joint
conditioning, and can we compose several photos without it? They also need
different inputs. Single-photo composition places each photo with a box,
so it needs a layout, while learned feedback works from the photos and the
scene alone and can also use a short layout instruction. We
therefore evaluate learned feedback with no layout, where joint
conditioning often drops an object, and with a short layout instruction, where
both methods can be compared on the same test.
Section~\ref{sec:shared} describes the generator that both methods
share, Sections~\ref{sec:feedback} and~\ref{sec:single} describe learned feedback (Study I) and single-photo composition (Study II), Section~\ref{sec:math} gives the decomposition that connects them and
Section~\ref{sec:experiments} evaluates them. The appendices give the
proofs, implementation details and diagnostics, all twenty image pairs of
Study I and every image from both human evaluations of Study II.

\section{Related work}
We review four lines of related work: methods that combine predictions
during sampling, reference and layout conditioning, feedback-based
guidance and steering vectors. The last paragraph positions our methods
relative to them.

\paragraph{Combining predictions.}
Composable Diffusion combines predictions for several conditions
\citep{composable}, while MultiDiffusion fuses multiple diffusion paths under
shared constraints \citep{multidiffusion}. These works motivate combining
model predictions during sampling rather than composing only the final pixels.
Our methods follow this general principle but use a different primitive:
photo-specific fields, constructed from differences between predictions
evaluated at the same sampling state. These fields are then either weighted
adaptively by a learned feedback controller or combined through a fixed
spatial composition rule.

\paragraph{Reference objects and layout.}
IP-Adapter augments text-to-image models with image prompts
\citep{ipadapter}, RefDrop controls the strength of reference features
\citep{refdrop}, and MS-Diffusion supports multi-subject generation under
layout constraints \citep{msdiffusion}. ConsiStory shares subject-related
attention and correspondence features across images to preserve subject
consistency without training \citep{consistory}. Bounded Attention and LAMIC
restrict information flow between subjects to reduce cross-subject mixing
\citep{boundedattention,lamic}, while MOSAIC learns correspondences and
separates subject-specific information \citep{mosaic}.

A related line of work addresses personalization by fine-tuning a model on one
or more reference subjects
\citep{dreambooth,customdiffusion,mixofshow,breakascene}. Unified generators
such as OmniGen and UNO are instead trained explicitly to accept multiple
reference images \citep{omnigen,uno}. In contrast, both of our methods keep a
single frozen image generator and change none of its parameters. Layout-aware
methods place objects using bounding boxes, either by training grounding
modules \citep{gligen} or by imposing attention constraints without
additional training \citep{boxdiff,regionalprompting}. Single-photo
composition also uses boxes, whereas learned feedback needs no layout boxes.

Single-photo composition goes further: it isolates the effect of each photo
by subtracting two predictions obtained with the same text condition, and
then spatially routes the resulting field according to the prescribed layout.
Thus, rather than only restricting attention, it explicitly specifies which
photo-specific fields may act at each spatial location. We compare this
approach against the official LAMIC implementation and against regional
fusion, a baseline implemented on our frozen generator and conceptually
related to MultiDiffusion.

\paragraph{Feedback and shared networks.}
Attend-and-Excite uses attention-based guidance to recover prompt subjects
that a model may neglect \citep{attendexcite}, and Feedback Guidance studies
feedback during diffusion sampling \citep{feedback}. Universal Guidance and
Self-Guidance steer the sampling trajectory using gradients of external or
internal measurements \citep{universalguidance,selfguidance}. ReNO optimizes
the initial noise using reward models \citep{reno}, while inference-time
search spends additional model calls on multiple candidate samples and
retains the best one \citep{inferencescaling}.

Learned feedback also spends additional model calls during sampling, but it
neither differentiates through the matching score nor explores multiple
candidate trajectories. Instead, it adjusts a single sampling trajectory step
by step, using reference-match measurements together with state-dependent
fields produced by the frozen generator itself. Its restart
(Section~\ref{sec:restart}) is a light form of such search: it reads the same
score once, at step 20, and replaces a failing run early instead of comparing
finished samples. The controller is a
message-passing network \citep{messagepassing} and, like Deep Sets
\citep{deepsets}, applies one shared network to a set of reference photos.
The same parameters are used for every photo, while information is exchanged
between the photo nodes, so adding another photo does not require a
class-specific output head.

\paragraph{Steering vectors.}
CASteer computes concept-specific steering vectors in advance from averaged
activations and applies them during generation \citep{casteer}. In contrast,
our fields are recomputed from the frozen generator's predictions at the
current sampling state, so they depend on that state and adapt as the image
forms.

\paragraph{Positioning of our work.}
Our approach differs from prior reference-guided generation and
inference-time steering methods in three respects. First, both methods
operate on a frozen image generator and change none of its parameters.
Second, the steering signal is constructed directly from differences between
photo-conditioned predictions at the current sampling state, which yields
photo-specific fields that evolve throughout generation. Third, we study two
mechanisms for using these fields: learned feedback, which reweights them
with a trained network that reads intermediate match measurements, without requiring a layout, and
single-photo composition, which applies them through a fixed spatial routing
rule when a layout is available. This formulation separates the extraction
of photo-specific fields from the mechanism that combines and applies them.

\section{The generator and its sampling update}
\label{sec:shared}
Both studies use the frozen FLUX.2-klein-base-4B model \citep{flux}. Unlike a
DDPM noise predictor \citep{ddpm}, this flow model predicts a
\emph{velocity} \citep{flowmatching}. We keep its Euler sampler and change
only the velocity used in each update:
\begin{equation}
 z_{k+1}=z_k+h_k V_k,\qquad h_k=\sigma_{k+1}-\sigma_k<0.
 \label{eq:update}
\end{equation}
Here $z_k$ is the latent before step $k$, $k=0,\ldots,K-1$, $\sigma_k$ is
the noise level of the schedule, $h_k$ is the signed step size and $V_k$
is the velocity we choose. The noise level decreases from $\sigma_0=1$ to
$\sigma_K=0$, so $h_k$ is negative and the update $h_kV_k$ points against
$V_k$. Sampling starts from Gaussian noise $z_0=\xi$ drawn from the seed,
and after $K=50$ steps the decoder $\mathcal D$ of the generator's
autoencoder turns $z_K$ into the image $\mathcal D(z_K)$.

\paragraph{Continuous form.}
The sampler solves the ordinary differential equation
$dz/d\sigma=v(z,\sigma;p,S)$, where $v$ is the guided velocity of the
frozen model (Equation~\eqref{eq:cfg} below) with text $p$ and photo set
$S$, and the noise level $\sigma$ plays the role of time. Over one
step,
\[
 z(\sigma_{k+1})=z(\sigma_k)+
 \int_{\sigma_k}^{\sigma_{k+1}}v(z(\sigma'),\sigma';p,S)\,d\sigma'.
\]
The Euler method replaces the velocity on this interval by its value at
the start, which gives the increment
$(\sigma_{k+1}-\sigma_k)v(z_k,\sigma_k;p,S)$ of
Equation~\eqref{eq:update}. We keep this rule and change only the
velocity.

\paragraph{Preview.}
On the straight path $z(\sigma)=(1-\sigma)z_{\rm clean}+\sigma\xi$
between a clean latent $z_{\rm clean}$ and noise $\xi$, the velocity is
$v=\xi-z_{\rm clean}$, so $z(\sigma)-\sigma v=z_{\rm clean}$. During
sampling, let $J_k$ be the guided velocity predicted with all photos at
the current latent and noise level (Section~\ref{sec:feedback}). Then $z_k-\sigma_kJ_k$ estimates the
clean latent, and decoding it, $\mathcal D(z_k-\sigma_kJ_k)$, gives the
\emph{preview} used by learned feedback (Study I):
a one-step estimate of the final image that shows whether each object is
forming.

\detailfigure{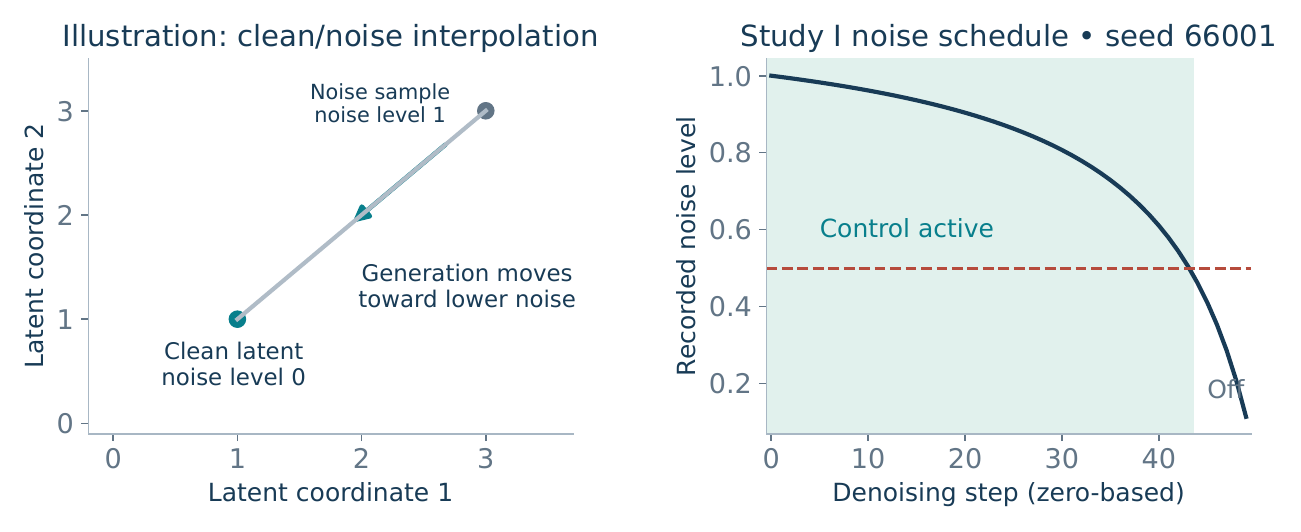}{.95}{The preview and the
feedback window of Study I. Left: the straight path between a clean latent and
noise, on which the preview is exact when the predicted velocity is
exact. Right:
the noise schedule. Feedback is active while $\sigma\ge0.5$, which gives
44 active steps here.}{fig:noise}

\paragraph{Model inputs.}
One forward pass of the transformer, which we call a \emph{raw call},
reads one sequence of tokens: the 512 tokens of the prompt, the 2,304
tokens of the current latent (a $48\times48$ grid of tokens with 128
values each, for a $768\times768$ image) and the tokens of every photo
given. Each photo is resized to at most $1024^2$ pixels, with sides
divisible by 16, encoded by the generator's own autoencoder and packed
into one token of 128 values per $16\times16$ block of pixels. Every
token also carries a position identifier, the four numbers used by the
model's rotary position encoding: its first entry is 0 for latent tokens
and marks the photo's slot for photo tokens (10, 20, 30 and 40 for four
slots), and its other entries encode where the token lies in its image.
The output at the 2,304 latent positions is the velocity
prediction. Joint conditioning puts all photos into one call, so the
sequence grows with every photo; single-photo composition makes a
separate call for each photo. All calls within a step use the same latent
$z_k$ and noise level $\sigma_k$.

\paragraph{Text guidance.}
Let $v^{\rm raw}_S(z,\sigma;p)$ be the output of one raw call with photo
set $S$ and text $p$. We use classifier-free guidance on the text with scale four
\citep{cfg}:
\begin{multline}
 C_S(z,\sigma;p)=v^{\rm raw}_S(z,\sigma;\varnothing)\\
       +4\big[v^{\rm raw}_S(z,\sigma;p)-v^{\rm raw}_S(z,\sigma;\varnothing)\big].
 \label{eq:cfg}
\end{multline}
Here $\varnothing$ in the text position means the empty prompt, and both
branches receive the same photos $S$. Each guided prediction $C_S$
therefore costs two raw calls. A photo set $S=\varnothing$ means a
prediction without photos; text guidance is still applied. The guided
velocity of the differential equation above is $v(z,\sigma;p,S)=C_S(z,\sigma;p)$.

\paragraph{Notation.}
Table~\ref{tab:notation} lists the main symbols and where each is defined.

\begin{table*}[t]\centering\small
\renewcommand{\arraystretch}{1.08}
\begin{tabularx}{\linewidth}{@{}>{\raggedright\arraybackslash}p{.25\linewidth}X>{\raggedright\arraybackslash}p{.17\linewidth}@{}}
\toprule
Symbol & Meaning & Defined in\\
\midrule
\multicolumn{3}{@{}l}{\emph{Both studies}}\\
$k$, $K$ & sampling step, $k=0,\ldots,K-1$, with $K=50$ & Eq.~\eqref{eq:update}\\
$z_k$, $\sigma_k$, $h_k$, $V_k$ & latent, noise level, step size, velocity used in the update & Eq.~\eqref{eq:update}\\
$\xi$, $\mathcal D$ & starting noise $z_0$; decoder of the autoencoder & Sec.~\ref{sec:shared}\\
$C_S(z,\sigma;p)$ & guided prediction with photo set $S$ and text $p$ & Eq.~\eqref{eq:cfg}\\
$i$, $j$, $N$ & photos, numbered $1,\ldots,N$ & Sec.~\ref{sec:feedback}\\
$E_k$ & prediction without photos & Secs.~\ref{sec:feedback}, \ref{sec:single}\\
$x=(x_1,x_2)$, $d(x)$ & latent token in column $x_1$ and row $x_2$; value of a field at that token & Secs.~\ref{sec:feedback}, \ref{sec:single}\\
$\widetilde u_k$, $u_k$ & sum of weighted fields before and after the limit & Secs.~\ref{sec:feedback}, \ref{sec:single}\\
$y_k$, $\Delta z_k$ & native latent; controlled minus native latent & Eq.~\eqref{eq:trajectory}\\
\midrule
\multicolumn{3}{@{}l}{\emph{Study I: learned feedback}}\\
$J_k$, $Q_{i,k}$ & predictions with all photos; with photo $i$ alone & Sec.~\ref{sec:feedback}\\
$d^{(1)}_{i,k}$, $d^{(2)}_{i,k}$ & the two fields of photo $i$; $d_{i,k}$ stacks both & Eqs.~\eqref{eq:twofields}, \eqref{eq:edge}\\
$a_{i,k}$, $b_{i,k}$ & applied weights of the two fields & Eq.~\eqref{eq:learned}\\
$c_{i,k}$, $c_k$ & proposed weights of photo $i$; of all photos & Sec.~\ref{sec:feedback}\\
$q$, $s_{i,k}$ & patch of the preview (one of 256 squares); match score of photo $i$ & Eq.~\eqref{eq:score-main}\\
$\zeta^{(1)}_{i,k}$, $\zeta^{(2)}_{i,k}$ & relative sizes of the two fields & Sec.~\ref{sec:feedback}\\
$f_{i,k}$ & input of node $i$ (eight blocks) & Sec.~\ref{sec:feedback}\\
$\tau_i$, $\delta_{i,k}$, $\Delta s_{i,k}$ & target, deficit and progress of the score & Sec.~\ref{sec:feedback}\\
$\nu_{i,k}$, $\omega_{i,k}$ & flags: score measured; progress measured & Sec.~\ref{sec:feedback}\\
$g_{ij,k}$ & edge value between photos $i$ and $j$ & Eq.~\eqref{eq:edge}\\
$e_i$, $m_{j\to i}$, $H_{i,k}$ & node encoding, message from $j$ to $i$, memory & Eqs.~\eqref{eq:node-encoder}--\eqref{eq:memory-update}\\
$\chi_{i,k}$ & mask of the available fields & Eq.~\eqref{eq:policy-head}\\
$R_\psi$, $\phi_{i,k}$, $\mu_{i,k}$ & response model, its input, weight history & Eq.~\eqref{eq:response}\\
$\widetilde s_{i,k}$ & simulated score in policy training & Sec.~\ref{sec:feedback}\\
$\rho_k$, $B_k$ & correction limit, remaining budget & Sec.~\ref{sec:feedback}\\
$r_{\rm joint}$, $\gamma$ & joint remainder; $1-\sum_ib_i$ & Eqs.~\eqref{eq:jointremainder}, \eqref{eq:bridge}\\
$D$, $T_D$ & matrix of the $2N$ fields; map from weights to applied correction & Sec.~\ref{sec:math}\\
$\Pi_r$, $\norm{\cdot}_{\mathrm{op}}$ & shrinking a vector to norm at most $r$; operator norm & Sec.~\ref{sec:math}\\
\midrule
\multicolumn{3}{@{}l}{\emph{Study II: single-photo composition}}\\
$p_0$, $p_i$ & scene prompt; prompt for photo $i$ & Sec.~\ref{sec:single}\\
$F_{i,k}$, $F^M_{i,k}$ & field of photo $i$; after the spatial weights & Eqs.~\eqref{eq:singlefield}, \eqref{eq:routing}\\
$x^{\rm L}_i$, $x^{\rm R}_i$, $x^{\rm T}_i$, $x^{\rm B}_i$ & left, right, top and bottom edges of photo $i$'s layout box & Sec.~\ref{sec:single}\\
$M_i(x)$, $M_0(x)$ & box mask of photo $i$; shared background weight & Eq.~\eqref{eq:box-mask}, Sec.~\ref{sec:single}\\
$\alpha_k$, $R_k$ & common scale and its limit & Eq.~\eqref{eq:singlevelocity}\\
\bottomrule
\end{tabularx}
\caption{Main symbols of the paper.}
\label{tab:notation}
\end{table*}

\section{Learned feedback on top of joint conditioning (Study I)}
\label{sec:feedback}
\subsection{Two fields per photo}
All predictions in Study I use the same scene prompt $p$. With $N$
photos, numbered $i=1,\ldots,N$, at each step $k$ we compute:
\begin{center}
\small\setlength{\tabcolsep}{4pt}
\begin{tabular}{@{}ll@{}}
\toprule
Symbol & Photos given to the model\\
\midrule
$J_k=C_{\{1,\ldots,N\}}(z_k,\sigma_k;p)$ & All $N$ photos\\
$E_k=C_{\varnothing}(z_k,\sigma_k;p)$ & No photos\\
$Q_{i,k}=C_{\{i\}}(z_k,\sigma_k;p)$ & Photo $i$ alone\\
\bottomrule
\end{tabular}
\end{center}
We call $J_k$ the joint prediction. The unmodified generator uses $J_k$ in
Equation~\eqref{eq:update}; we call this \emph{native joint conditioning}.
For photo $i$, two differences of these predictions give the controller's
\emph{action fields}:
\begin{equation}
 d_{i,k}^{(1)}=Q_{i,k}-E_k,\qquad
 d_{i,k}^{(2)}=Q_{i,k}-J_k.
 \label{eq:twofields}
\end{equation}
The first compares photo $i$ alone with no photos, and the second compares
photo $i$ alone with all photos, always with the same text, latent and
noise level. The controller chooses how much of each field to add to
$J_k$.

The controller proposes two signed weights per photo (the figures call
them coefficients). After the limits
described below, the velocity is, in exact arithmetic,
\begin{multline}
 V_k^{\mathrm{feedback}}
 =J_k\\
 +\sum_{i=1}^{N}
 \left[a_{i,k}(Q_{i,k}-E_k)+b_{i,k}(Q_{i,k}-J_k)\right],
 \label{eq:learned}
\end{multline}
where $a_{i,k}$ and $b_{i,k}$ are the weights actually applied, which can
differ from the proposed ones. A negative weight reverses a field's
effect.

\paragraph{What the two fields contain.}
Dropping the step index $k$, $Q_i-E$ is the change in the prediction when
photo $i$ is added to the text. $Q_i-J$ is the difference between the prediction with photo $i$
alone and the joint prediction, so it carries information that only the
joint prediction has. The two fields can reinforce or cancel each other,
and the same correction can come from different pairs of weights
(Section~\ref{sec:math} and Appendices~\ref{app:remainder}
and~\ref{app:geometry}).

\detailfigure{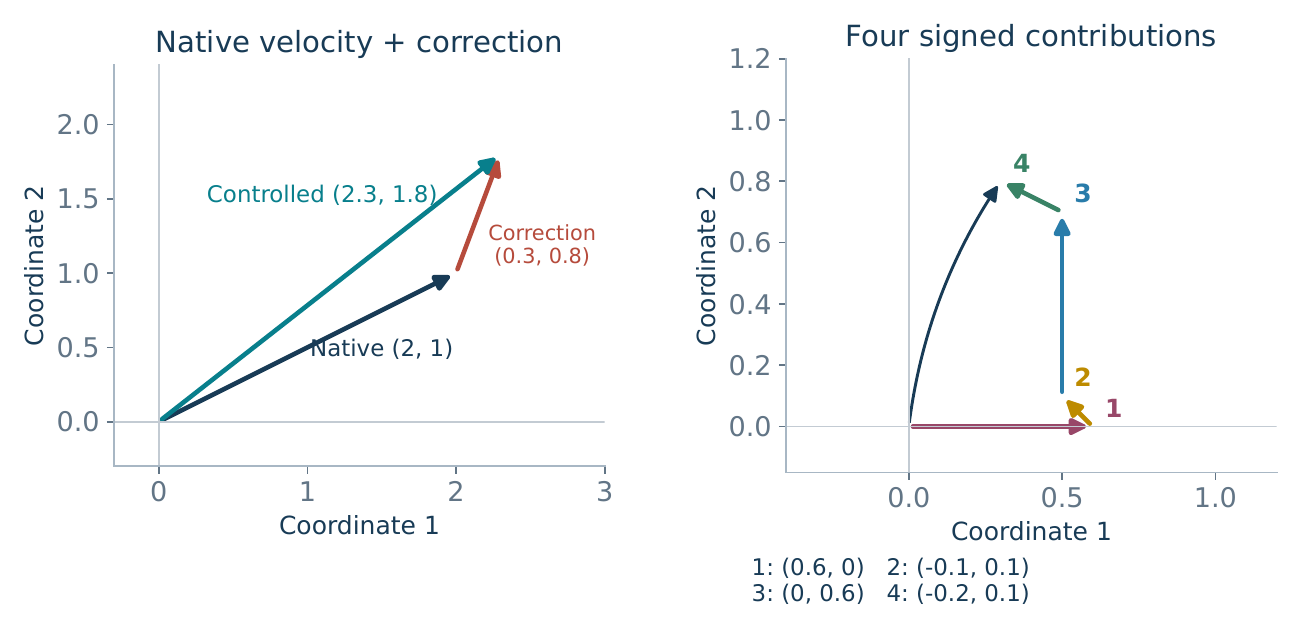}{.90}{Equation~\eqref{eq:learned}
in two dimensions. Left: adding the correction to the native velocity $J$
gives the controlled velocity. Right: the correction is the sum of the
four photos' signed contributions $a_i(Q_i-E)+b_i(Q_i-J)$. The real fields
have one entry for every latent value.}{fig:composition-geometry}

\subsection{The recurrent graph network}
The controller is a graph network with one node per photo and the same
parameters at every node. At step $k$ it maps the inputs of all nodes to a
proposed pair of weights $c_{i,k}\in\R^2$ for each photo, one weight for
each field in Equation~\eqref{eq:twofields}; $c_k=(c_{1,k},\ldots,c_{N,k})\in\R^{2N}$
collects all of them. The inputs include a match score, which we define
first.

\paragraph{Match score.}
The match score $s_{i,k}$ measures how well photo $i$ is reproduced in
the preview at step $k$. It is computed at every step with
$\sigma_k\ge0.5$, and not afterwards. The preview and each photo are
resized to $448\times448$ pixels and passed through DINOv2-small
\citep{dinov2}, a published image network that we keep frozen. For every
square of $14\times14$ pixels, DINOv2 returns a list of 384 numbers
computed from what the square shows; squares that show similar things get
similar lists. We average these lists over blocks of $2\times2$ squares.
Each image is thus divided into 256 \emph{patches}, squares of
$28\times28$ pixels numbered $q=1,\ldots,256$, and each patch has one
384-number \emph{patch vector} and one mean RGB color. Each photo comes
with a \emph{photo box}, a box drawn once around the object in the photo.
Unlike the layout boxes of Study II (Section~\ref{sec:single}), it does not
say where the object should appear in the generated image, and nothing is
labelled during generation. Averaging the patch vectors and the
colors of the photo's patches whose centers lie inside this box gives the
photo's \emph{reference vector} and \emph{reference color}. The
\emph{matching head}, a small network that is trained once and then frozen
(Appendix~\ref{app:readout-training}), compares every patch $q$ of the
preview with photo $i$. It gives two \emph{logits}, numbers whose sigmoid
$1/(1+e^{-x})$ is a probability: a category logit $\ell_{iq}$ (does this
patch show this kind of object?) and an appearance logit $a^{\rm app}_{iq}$
(does it look like the object in this photo?). Both use the cosine between
the patch vector and the reference vector, and the same cosine after both
vectors are mapped to 32 numbers by a learned matrix; the appearance logit
also uses the difference between the patch's color and the reference color
(Equation~\eqref{eq:matching-logits}). With the category probability
$P_{iq}=\operatorname{sigmoid}(\ell_{iq})$ and the appearance probability
$A_{iq}=\operatorname{sigmoid}(a^{\rm app}_{iq})$, the match score of
photo $i$ at step $k$ is
\begin{multline}
 s_{i,k}=\underbrace{\sum_q\operatorname{softmax}_q(\ell_{iq}/0.2)\,P_{iq}}_{\text{category presence}}\\
 \cdot\underbrace{\sum_q\frac{P_{iq}^2}{\sum_{q'}P_{iq'}^2}\,A_{iq}}_{\text{appearance where the object is}}
 \in[0,1],
 \label{eq:score-main}
\end{multline}
where
\[
 \operatorname{softmax}_q(\ell_{iq}/0.2)=\frac{\exp(\ell_{iq}/0.2)}{\sum_{q'}\exp(\ell_{iq'}/0.2)},
\]
$q'$ runs over all 256 patches, and the patch quantities are those of the
preview at step $k$. The score is high only if the head finds that the object's category is present and
that the patches that contain it look like the photo, so a generic black bag
scores lower than the given burgundy backpack; Section~\ref{sec:fresh}
compares the score with a blind human rating.

\detailfigure{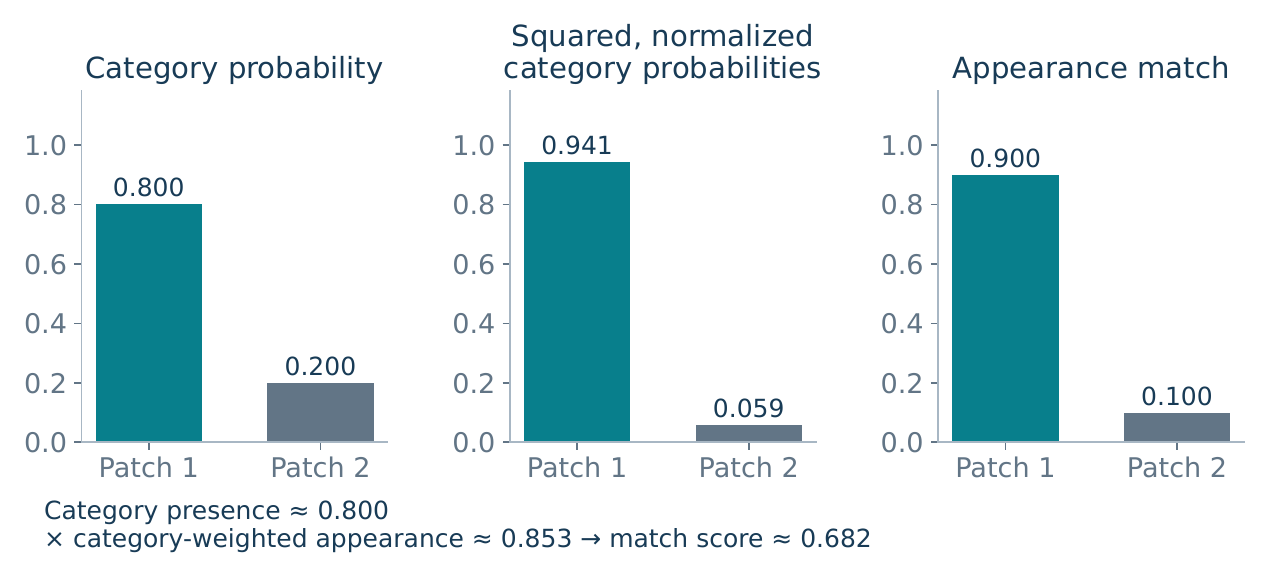}{.98}{Equation~\eqref{eq:score-main}
with two patches. Category probabilities of 0.8 and 0.2 give normalized
squared weights of about 0.941 and 0.059, so the appearance match of the
first patch dominates. Multiplying by the category presence gives the
score. The real calculation uses 256 patches.}{fig:readout-example}

\paragraph{Node input.}
Each field is a $2{,}304\times128$ array, with one 128-value vector $d(x)$
per latent token $x$, and $\norm{d}$ is its Euclidean norm over all
entries. The relative sizes of the two fields of photo $i$ are
\begin{gather*}
 \zeta^{(1)}_{i,k}=\log\bigl(1+\norm{d^{(1)}_{i,k}}/\norm{J_k}\bigr),\\
 \zeta^{(2)}_{i,k}=\log\bigl(1+\norm{d^{(2)}_{i,k}}/\norm{J_k}\bigr).
\end{gather*}
Node $i$ receives a vector $f_{i,k}\in\R^{4178}$, the concatenation of the
following eight blocks in this order (Table~\ref{tab:features}):
\begin{enumerate}
\item \emph{Coarse photo}, 2,064 values. The photo's latent tokens
are split into a $4\times4$ grid of cells by their position in the photo,
and each of
the 128 channels is averaged within each cell
($16\times128=2{,}048$ values). Another 16 values flag whether each cell
contains a token.
\item \emph{Coarse scene}, 2,064 values: the same averages for the
estimated clean latent $z_k-\sigma_kJ_k$, the latent of the preview, whose
$48\times48$ tokens
fall into 16 cells of $12\times12$ tokens. This block is the same at every
node.
\item \emph{Field location}, 32 values: for each of the two fields
$d=d^{(1)}_{i,k}$ and $d=d^{(2)}_{i,k}$ and each of the 16 cells, the share
$\sum_{x\in\text{cell}}\norm{d(x)}^2/\norm{d}^2$ of the field's squared
norm that lies in the cell (zero for a zero field).
\item \emph{Change in field size}, 4 values: the changes
$\zeta^{(1)}_{i,k-1}-\zeta^{(1)}_{i,k}$ and $\zeta^{(2)}_{i,k-1}-\zeta^{(2)}_{i,k}$
(0 at the first step), and two flags that are 0 at the first step and 1
afterwards. At the first step the difference values above are meaningless
placeholders, and these two flags resolve the ambiguity.
\item \emph{Role}, 3 values: a one-hot code of the requested role (add,
suppress or preserve).
\item \emph{Measurement}, 7 values: the match score $s_{i,k}$; its target
$\tau_i$ (1 in all experiments reported here); a flag $\nu_{i,k}$ that is 1 when the score
was measured; a constant 1; the deficit $\delta_{i,k}$, equal to
$\tau_i-s_{i,k}$ for add, $s_{i,k}-\tau_i$ for suppress and
$|s_{i,k}-\tau_i|$ for preserve; the progress
$\Delta s_{i,k}=s_{i,k}-s_{i,k-1}$; and a flag $\omega_{i,k}$ that is 1
when both $s_{i,k}$ and $s_{i,k-1}$ were measured. Unmeasured entries
are 0.
\item \emph{Previous weights}, 2 values: the weights
$(a_{i,k-1},b_{i,k-1})$ applied at the previous step (zero at $k=0$).
\item \emph{Field size}, 2 values: $\zeta^{(1)}_{i,k}$ and $\zeta^{(2)}_{i,k}$.
\end{enumerate}

\detailfigure{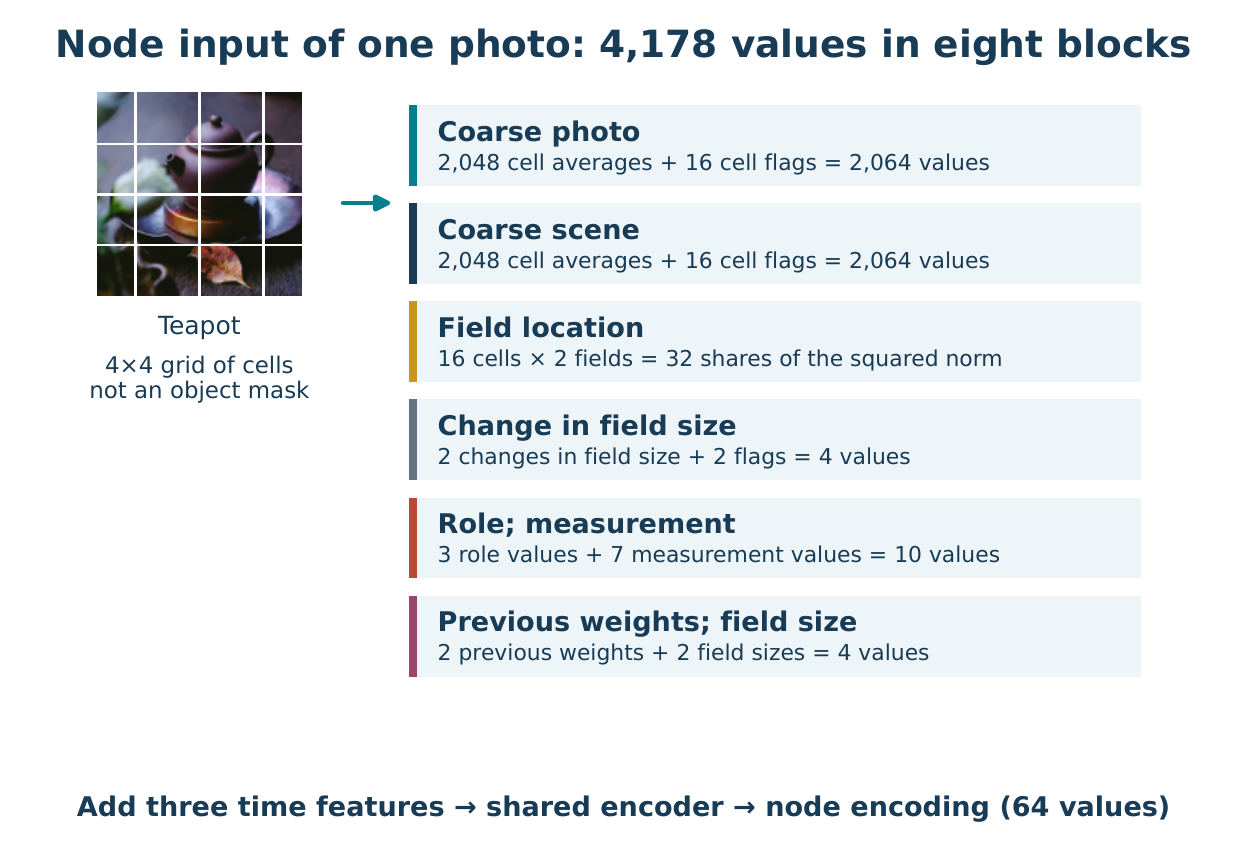}{.95}{The input vector of one
node. The counts are exact; the grids show the cells. Every photo uses
the same encoder.}{fig:node-anatomy}

\paragraph{Edges.}
Write $d_{i,k}=[d^{(1)}_{i,k};d^{(2)}_{i,k}]$ for the two fields of photo
$i$, flattened and concatenated into one vector, where $[\,\cdot\,;\,\cdot\,]$
denotes concatenation. Each pair of nodes has one edge value, the cosine
\begin{equation}
 g_{ij,k}=\frac{\langle d_{i,k},d_{j,k}\rangle}
              {\norm{d_{i,k}}\,\norm{d_{j,k}}},
 \label{eq:edge}
\end{equation}
with $g_{ij,k}=0$ if either vector is zero. The edge value is symmetric in
$i$ and $j$ and is recomputed at every step.

\paragraph{One step of the network.}
Let $t_k=(k/K,\sigma_k,1-k/K)$ be three time features and let
$H_{i,k-1}\in\R^{64}$ be the memory of node $i$, which starts at zero.
Within the step we omit $k$ on the encodings $e_i$ and messages
$m_{j\to i}$:
\begin{align}
 e_i&=\operatorname{LN}\bigl(\operatorname{SiLU}(W_e[f_{i,k};t_k]+\beta_e)\bigr)
     \in\R^{64}, \label{eq:node-encoder}\\
 m_{j\to i}&=W_2\,\operatorname{SiLU}\bigl(W_1[e_i;e_j;g_{ij,k}]+\beta_1\bigr)+\beta_2
     \nonumber\\
 &\in\R^{64}, \label{eq:message}\\
 \overline m_i&=\frac{1}{N-1}\sum_{j\ne i}m_{j\to i}, \label{eq:mean-message}\\
 H_{i,k}&=\operatorname{GRU}\bigl([e_i;\overline m_i;\log(1+N)],\,H_{i,k-1}\bigr)
     \in\R^{64}, \label{eq:memory-update}\\
 \widetilde c_{i,k}&=4\tanh(W_oH_{i,k}+\beta_o)\odot\chi_{i,k}\in\R^{2}.
 \label{eq:policy-head}
\end{align}
Here $W_e\in\R^{64\times4181}$, $W_1\in\R^{64\times129}$,
$W_2\in\R^{64\times64}$ and $W_o\in\R^{2\times64}$ are learned weight
matrices and $\beta_e,\beta_1,\beta_2,\beta_o$ learned bias vectors of
matching sizes, $\operatorname{SiLU}(x)=x/(1+e^{-x})$ acts on each entry,
LN is layer normalization, GRU is a standard gated recurrent
unit (Equation~\eqref{eq:gru-expanded}) and $\odot$ is the elementwise
product. Every node receives a message from every other node, and the
messages are averaged with equal weights $1/(N-1)$. The edge value is
therefore an input of the message network, one of its $64+64+1=129$
inputs, and not a weight in the average; the network learns how the
similarity of two photos' fields should change the message. Because the
receiver's encoding comes first, $m_{j\to i}$ and $m_{i\to j}$ can differ.
With a single photo, $\overline m_i=0$. The mask $\chi_{i,k}\in\{0,1\}^2$ is
1 only for fields with norm above $10^{-12}$ while $\sigma_k\ge0.5$.
Finally, the $2N$ outputs $\widetilde c_k=(\widetilde c_{1,k},\ldots,\widetilde c_{N,k})$
are scaled together to a joint norm of at most four,
$c_k=\widetilde c_k/\max(1,\norm{\widetilde c_k}/4)$, which gives the
proposed pairs $c_{i,k}$. All nodes share the weights and biases above and
the GRU (317,826 parameters in total, Appendix~\ref{app:architecture}).
Only the memory $H_{i,k}$ belongs to a single node, and it is kept for the
next step once the sampler has used the step's velocity.

Because all parameters are shared, the controller accepts a different set
of photos without a concept-specific output head. Reordering the nodes only reorders
their outputs (permutation equivariance,
Appendix~\ref{app:graphproof}), and a new photo simply brings its own
node input and fields to the same network.

\subsection{Training and execution}
\label{sec:training-execution}
\paragraph{Training.}
The matching head is trained first and then frozen. The controller is
trained in two stages, both on recorded trajectories. It first imitates
three demonstration trajectories (Appendix~\ref{app:initialization}), and
is then improved with a learned response model. Fitting the response
model and improving the policy alternate twice, with 1,000 Adam updates
each (4,000 in total), on eleven recorded trajectories, with one more held
out.

\paragraph{Initialization.}
The policy first learns a starting rule by imitation, without the response
model. Three recorded sampling runs whose final images were labelled as
containing all four objects with acceptable quality serve as
demonstrations. The policy reads their recorded inputs step by step and is
trained to reproduce their proposed weights, by minimizing a weighted mean
squared difference between its proposals and the recorded ones (120 Adam
updates, Appendix~\ref{app:initialization}). The initialized policy then
generates twelve sampling runs, eight of them with randomly perturbed or
rescaled weights, and their inputs, applied weights and measured scores
are recorded; these are the trajectories used below.

\paragraph{Response model.}
For photo $i$ at step $k$, the response model predicts how much the match
score will change by the next step. Its input is the 13 values
\begin{multline*}
 \phi_{i,k}=\bigl(s_{i,k},\tau_i,\nu_{i,k},\delta_{i,k},\Delta s_{i,k},
 a_{i,k},b_{i,k},\\
 \zeta^{(1)}_{i,k},\zeta^{(2)}_{i,k},\overline\varepsilon_{i,k},
 \sigma_k,\mu^{(1)}_{i,k},\mu^{(2)}_{i,k}\bigr),
\end{multline*}
where $(a_{i,k},b_{i,k})$ are the weights at that step,
$\overline\varepsilon_{i,k}$ is the mean of the 32 field-location values,
and $\mu_{i,k}=(\mu^{(1)}_{i,k},\mu^{(2)}_{i,k})=0.9\,\mu_{i,k-1}+(a_{i,k},b_{i,k})$
is a decaying sum of past weights ($\mu_{i,-1}=0$). With $\overline\phi_{-i,k}$ the mean of
$\phi_{j,k}$ over the other photos,
\begin{equation}
\begin{split}
 R_\psi(\phi_{i,k},\overline\phi_{-i,k})
 &=0.2\tanh\bigl(\mathrm{MLP}_\psi[\phi_{i,k};\overline\phi_{-i,k}]\bigr)\\
 &\in[-0.2,0.2],
\end{split}
 \label{eq:response}
\end{equation}
where $\mathrm{MLP}_\psi$ is a network with parameters $\psi$ and layer
sizes $26\to64\to64\to1$ with SiLU activations (5,953 parameters). It is fitted by least squares to the
recorded changes $s_{i,k+1}-s_{i,k}$, using the weights that were actually
applied. It is used only in training.

\paragraph{Policy improvement.}
The policy is run along each recorded trajectory, but with simulated
scores in place of the measured ones. The first simulated score
$\widetilde s_{i,0}$ is the recorded first score (0 if missing), and at
every active step
\begin{equation}
 \widetilde s_{i,k+1}=\min\Bigl(1,\max\bigl(0,\,
 \widetilde s_{i,k}+R_\psi(\widetilde\phi_{i,k},\overline{\widetilde\phi}_{-i,k})\bigr)\Bigr),
\end{equation}
where $\widetilde\phi_{i,k}$ is $\phi_{i,k}$ with the simulated score and
the policy's proposed weights $c_{i,k}$. The policy's input $f_{i,k}$ also
uses the simulated score, deficit $\max(\tau_i-\widetilde s_{i,k},0)$,
progress $\widetilde s_{i,k}-\widetilde s_{i,k-1}$ and their flags; its
other blocks and the fields stay as recorded. In particular, the previous applied weights come from the recorded run.
The simulator uses the new proposals without the executor's rescaling; during generation,
the next step receives the weights the executor actually applied. No image is
generated, and no gradient passes through the generator. The policy
minimizes
\begin{multline}
 \mathcal L_{\mathrm{policy}}=\\
 \frac{1}{|\mathcal A|}\sum_{k\in\mathcal A}
 \left[\sum_i [\tau_i-\widetilde s_{i,k+1}]_+
            +0.05\norm{c_k}^{2}\right],
 \label{eq:loss}
\end{multline}
where $\mathcal A$ contains the steps with $\sigma_k\ge0.5$ and at least
one available field, $[\cdot]_+=\max(\cdot,0)$, $\tau_i=1$ and $c_k\in\R^{2N}$
holds all proposed weights. Gradients flow through the frozen response
model into the policy and its memory.

\paragraph{Execution.}
During generation the scores come from real previews, and the executor
turns the proposal $c_k$ into the applied correction $u_k$ in four steps:
\begin{enumerate}
\item scale the weights to norm at most four,
$c'_k=c_k\min(1,4/\norm{c_k})$, whose pair for photo $i$ we write
$(a'_{i,k},b'_{i,k})$;
\item combine the fields, $\widetilde u_k=\sum_i\bigl(a'_{i,k}d^{(1)}_{i,k}+b'_{i,k}d^{(2)}_{i,k}\bigr)$;
\item scale the correction, $u_k=\widetilde u_k\min(1,\rho_k/\norm{\widetilde u_k})$ with
$\rho_k=\min\bigl(0.25\norm{J_k},\,B_k/|h_k|\bigr)$, where $B_k$ is the
remaining budget ($B_0=1{,}000$, $B_{k+1}=B_k-|h_k|\norm{u_k}$);
\item return $V_k=J_k+u_k$ in float32 and check that
\begin{multline*}
 \norm{(V_k-J_k)-u_k}\le10^{-8}\\
 +2\times10^{-6}\max\bigl(1,\norm{u_k},\norm{V_k-J_k}\bigr);
\end{multline*}
if the check fails, return $V_k=J_k$ (the applied weights are then zero).
\end{enumerate}
A zero vector stays zero in steps 1 and 3. The applied weights
$(a_{i,k},b_{i,k})$ of Equation~\eqref{eq:learned} are the proposal
multiplied by both scale factors, and each limit is lowered by a tiny
numerical margin (Appendix~\ref{app:execution}). Corrections are active
while $\sigma_k\ge0.5$, which is 44 of the 50 steps. In the twenty-seed
comparison the budget was never reached: the largest total in any
controller run was 102.3.

\paragraph{Restart at step 20.} As an extension evaluated in
Section~\ref{sec:restart}, the run is also judged once, at step 20: if any
photo's match score $s_{i,20}$ is below 0.5, sampling stops and restarts
from new noise, at most twice, and the first run with no photo below 0.5 is
kept. The controller, fields and executor stay as above.

\begin{figure*}[tb]\centering
\includegraphics[width=.98\linewidth]{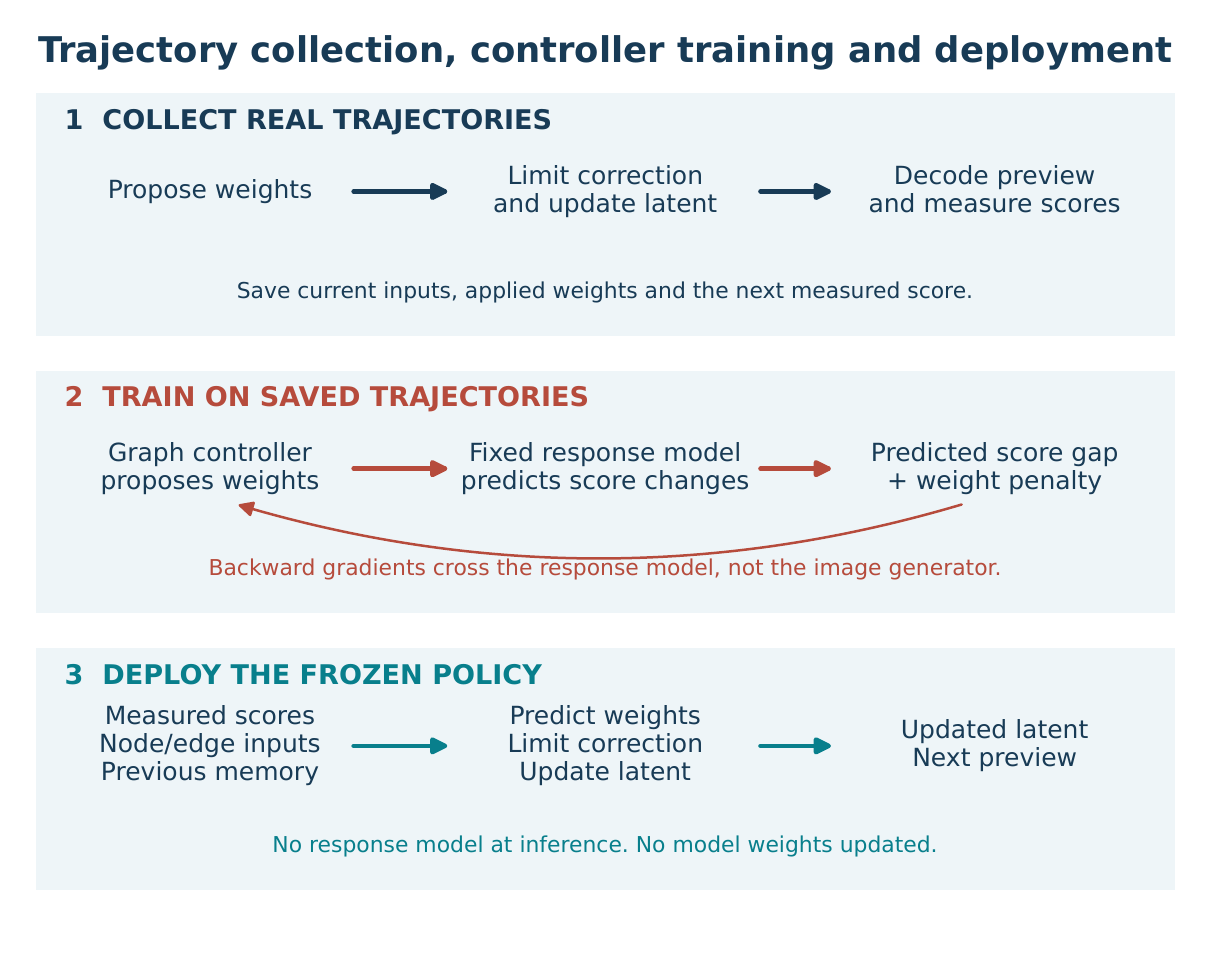}
\caption{Three separate
processes. Collection applies real corrections and measures the next
previews. Training fits the response model and then trains the policy
through its predictions. At deployment the response model is gone and
the policy reads real previews. The generator is frozen
throughout.}\label{fig:training-flow}\end{figure*}

\section{Single-photo composition: one photo per query (Study II)}
\label{sec:single}
\subsection{Subtracting predictions with the same text}
Study II replaces the joint prediction and the trained controller with a
fixed rule. Let $p_0$ be the scene prompt, which names all requested
objects and their order from left to right. For photo $i$, the prompt
$p_i$ is $p_0$ followed by the sentence ``The input reference photograph
specifies only the appearance of the \emph{object}; it does not specify
any other object or the room,'' with \emph{object} replaced by the name of
photo $i$'s object. At the same latent $z_k$ and noise level $\sigma_k$ we
compute
\begin{equation}
\begin{gathered}
 E_k=C_{\varnothing}(z_k,\sigma_k;p_0),\\
 F_{i,k}=C_{\{i\}}(z_k,\sigma_k;p_i)
             -C_{\varnothing}(z_k,\sigma_k;p_i).
\end{gathered}
 \label{eq:singlefield}
\end{equation}
$E_k$ is the scene prediction without photos. The field $F_{i,k}$ is the
effect of adding photo $i$ while the text stays $p_i$; subtracting $E_k$
instead would also include the effect of changing the text from $p_0$ to
$p_i$. No call receives all the photos.

\subsection{Attention mask and spatial weights}
Before generation, each photo $i$ gets a rectangular \emph{layout box} on the
$48\times48$ grid of latent tokens. We write a token as $x=(x_1,x_2)$,
where $x_1\in\{0,\ldots,47\}$ is its column, counted from the left, and
$x_2\in\{0,\ldots,47\}$ its row, counted from the top; it corresponds to
the $16\times16$ block of pixels at the same place in the image. To
measure positions on the grid, token $x$ is the unit square
$[x_1,x_1+1]\times[x_2,x_2+1]$, so its center is
$(x_1+\tfrac12,x_2+\tfrac12)$. The box of photo $i$ is the rectangle
$[x^{\rm L}_i,x^{\rm R}_i]\times[x^{\rm T}_i,x^{\rm B}_i]$ in the same
coordinates: $x^{\rm L}_i$ and $x^{\rm R}_i$ are the positions of its left
and right edges, and $x^{\rm T}_i$ and $x^{\rm B}_i$ those of its top and
bottom edges. The edges are integers, so they lie on the lines between
tokens. The mask value of token $x$ is
\begin{multline}
 M_i(x)=\min\Bigl(1,\max\bigl(0,\min(x_1+\tfrac12-x^{\rm L}_i,\\
 x^{\rm R}_i-x_1-\tfrac12,\;
 x_2+\tfrac12-x^{\rm T}_i,\;x^{\rm B}_i-x_2-\tfrac12)\bigr)\Bigr).
 \label{eq:box-mask}
\end{multline}
The four differences are the distances from the token's center to the
left, right, top and bottom edges, each positive on the inner side of its
edge, so their minimum is positive exactly when the center lies inside
the box. Every center lies half a token from the nearest grid lines, so
this minimum is $\tfrac12$ for the tokens along the inside of the edges
and at least $\tfrac32$ for the other tokens of the box. The mask is
therefore $\tfrac12$ on a soft edge one token wide, 1 in the core of the
box and 0 outside. We use four boxes side by side along the bottom of the
scene, with $(x^{\rm L}_i,x^{\rm R}_i)=(2,13)$, $(14,24)$, $(25,35)$ and
$(36,47)$, and $(x^{\rm T}_i,x^{\rm B}_i)=(29,47)$ for all four. The first
box thus covers columns 2 to 12 and rows 29 to 46, with mask $\tfrac12$
in columns 2 and 12 and in rows 29 and 46. One token column (13, 24 or
35) lies between neighboring boxes, so the boxes do not overlap and
$\sum_iM_i(x)\le1$.

\textbf{Inside the model}, in the two predictions that contain photo $i$
(both text branches of $C_{\{i\}}(z_k,\sigma_k;p_i)$), every attention
layer adds a bias to the attention scores before the softmax. The bias is $-\infty$ when the
query is a latent token $x$ with $M_i(x)=0$ and the key is a token of
photo $i$, and 0 for every other pair. Latent tokens outside the box
therefore cannot attend to the photo directly. Tokens inside the box, text
tokens and photo tokens attend as usual, so the photo can still reach the
rest of the scene indirectly, through the text tokens and later layers.

\begin{figure*}[t]
\centering\includegraphics[width=\linewidth]{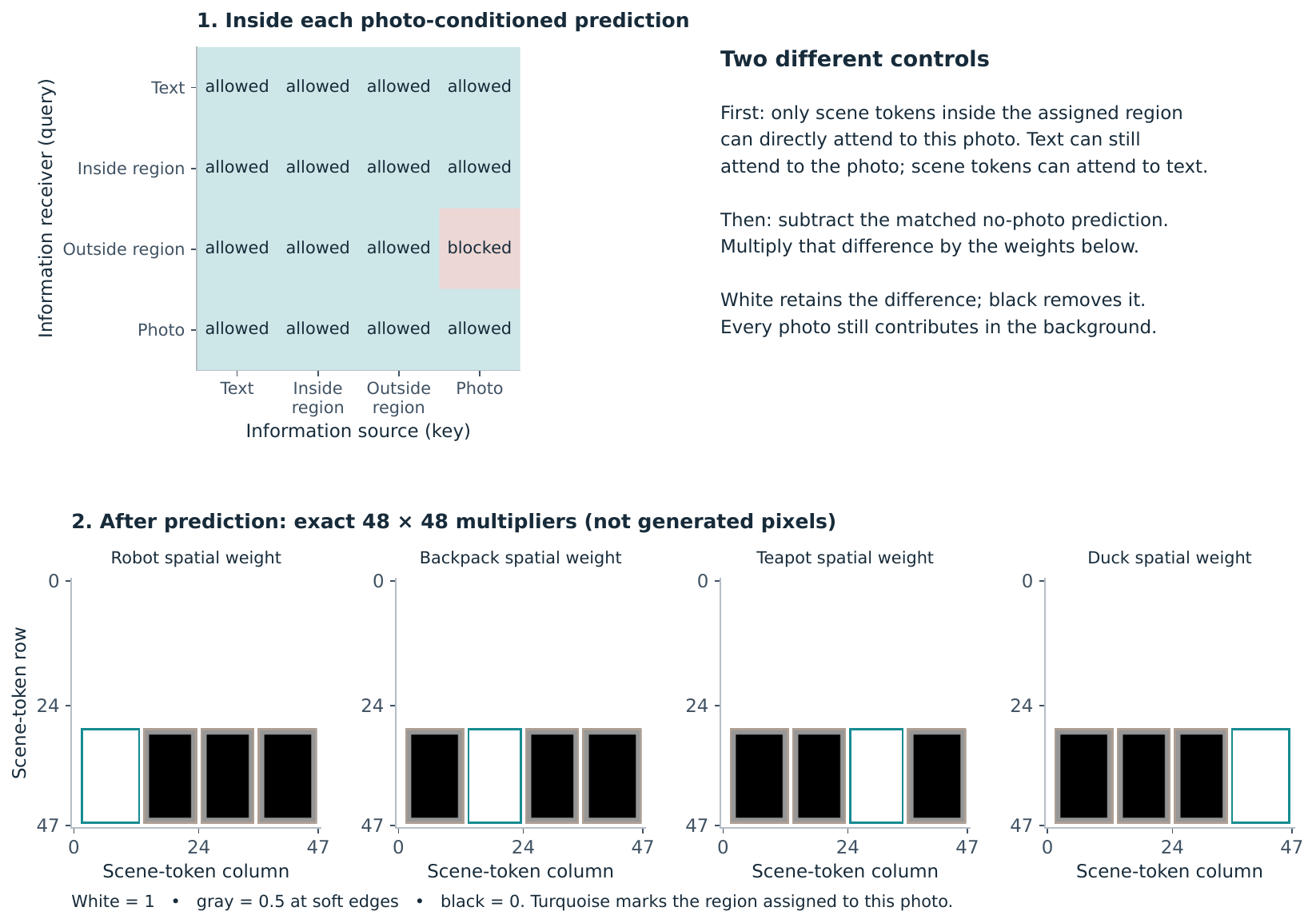}
\caption{Spatial control in Study II, inside and after the model. Top: the attention
mask blocks only the marked direct connection. Bottom: the weight
$1-\sum_{j\ne i}M_j(x)$ applied to each photo's field on the token grid:
1 (white) in the photo's own box and in the shared background,
$\tfrac12$ (gray) on the soft edges of the other boxes and 0 (black) in
their cores.}
\label{fig:spatial}
\end{figure*}

\textbf{After prediction}, we define the shared background weight
$M_0(x)=1-\sum_jM_j(x)$ and weight each photo field:
\begin{equation}
\begin{split}
 F^M_{i,k}(x)&=[M_i(x)+M_0(x)]F_{i,k}(x)\\
          &=\left[1-\sum_{j\ne i}M_j(x)\right]F_{i,k}(x).
\end{split}
 \label{eq:routing}
\end{equation}
This has three consequences. In photo $i$'s own box the other masks are
zero, so its field keeps weight one. In the inner part of another
object's box, where that object's mask is one, photo $i$'s field gets
weight zero. Outside all boxes every field keeps weight one, and on the
soft edge of another object's box, where that object's mask is
$\tfrac12$, it gets weight $\tfrac12$. Every
photo therefore also shapes the shared surfaces, lighting and
surroundings, so the objects become part of one scene.
Figure~\ref{fig:spatial} shows both operations.

\subsection{Limiting the sum and updating the latent}
The weighted fields are then added with weight one each; no weight is
learned. Let $\widetilde u_k=\sum_iF^M_{i,k}$ be their sum and
$\epsilon=10^{-8}$. The applied correction is $\alpha_k\widetilde u_k$,
with one common scale:
\begin{equation}
\begin{gathered}
 R_k=0.75\max(\norm{E_k},\epsilon),\\
 \alpha_k=\min\left(1,\frac{R_k}{\max(\norm{\widetilde u_k},\epsilon)}\right),\\
 V_k^{\mathrm{single}}=E_k+\alpha_k\widetilde u_k.
\end{gathered}
 \label{eq:singlevelocity}
\end{equation}
If the sum is too large, $\alpha_k$ shrinks every photo's contribution by
the same factor. $V_k^{\mathrm{single}}$ enters the Euler update of
Equation~\eqref{eq:update}, so all photos change one shared trajectory.
The method needs no training, no image scores and no compositing after
generation.

\paragraph{One sampling step.}
At the current $z_k$ we compute $E_k$ and every $F_{i,k}$, form
$V_k^{\mathrm{single}}$ and take one Euler step; all fields are recomputed
at $z_{k+1}$. Appendix~\ref{app:diagnostics} shows how the correction is
spread inside and outside the boxes.

Each step needs $1+2N$ guided predictions: one without photos and two for
each photo field. With two text branches each, this is $(2+4N)K$ raw
calls, or 900 for four photos and 50 steps. The empty-text branch without
photos is the same in the scene prediction and in every prediction
without photos, so computing it once would give identical velocities with
$(2+3N)K=700$ raw calls. The reported runs and timings use the version
with 900 calls. Each call carries at most one photo; our experiments use
four photos.

\paragraph{Comparison with regional fusion.}
Regional fusion, our baseline on the same model, uses the full
predictions with one photo, with the same prompts $p_i$ and boxes but
without the attention mask or the limit on the sum:
\[
 V_k^{\rm regional}=M_0\,E_k+\sum_iM_i\,C_{\{i\}}(z_k,\sigma_k;p_i).
\]
Our velocity $E_k+\alpha_k\sum_i(M_i+M_0)F_{i,k}$ instead starts from $E_k$
everywhere and adds the fields $F_{i,k}$, also in the background.
Section~\ref{sec:transfer} compares the two designs on the same model and
photos.

\section{One decomposition for both methods}
\label{sec:math}
A method of this kind makes two choices: which fields to compute, and how
much of each to add. Learned feedback (Study I) computes $Q_i-E$ and $Q_i-J$ and learns their
weights. Single-photo composition (Study II) changes both choices: it computes one field per photo,
with the same text in both predictions and with spatial weights, and adds
the fields under one common limit. Table~\ref{tab:two-designs} compares
the two designs.

\begin{table*}[htbp]\centering\small
\renewcommand{\arraystretch}{1.12}
\begin{tabularx}{\linewidth}{@{}>{\raggedright\arraybackslash}p{.22\linewidth}
 >{\raggedright\arraybackslash}X >{\raggedright\arraybackslash}X@{}}
\toprule
Decision & Study I: learned feedback & Study II: single-photo composition\\
\midrule
Starting prediction & Prediction with all photos, $J_k$ & Prediction without photos, $E_k$\\
Fields & Two per photo: $Q_i-E$ and $Q_i-J$ &
 One per photo, with the same text, an attention mask and spatial weights\\
Choice of weights & Graph network with GRU memory; two signed weights per photo &
 Weight one for every photo; one common scale $\alpha_k$\\
Match scores of the preview & Input to the next policy step; check at step 20 for the restart &
 Not used\\
Spatial information & Cell means of the latent and each field's share of squared norm, in $4\times4$ cells &
 Four boxes $M_i$ and the background weight $M_0$\\
Layout given by the user & None, or a short layout instruction in the prompt (Section~\ref{sec:layout}) &
 A short layout instruction in the prompt and four boxes\\
Training & Imitate three demonstrations; fit the response model $R_\psi$, then train the policy through it & None\\
\bottomrule
\end{tabularx}
\caption{Two designs within one framework. Both keep the generator frozen
and update one shared latent. Study II changes the fields as well as the
weights. Step indices are omitted in the second row.}
\label{tab:two-designs}
\end{table*}

The analysis below answers three questions: which directions each method can
use, how large a correction can be and how much it changes when the proposed
weights change, and how a correction made at one step reaches the final
image. Appendix~\ref{app:proofs} gives the proofs and treats rounding.

\paragraph{What joint conditioning adds.}
Fix one state, step and prompt. For this comparison only, let
$F_i=Q_i-E$ be the fields of Study I, which use one shared prompt (unlike
the fields of Equation~\eqref{eq:singlefield}), and define
\begin{equation}
 r_{\mathrm{joint}}=(J-E)-\sum_iF_i.
 \label{eq:jointremainder}
\end{equation}
Here $\sum_iF_i$ adds up the effects of the photos given one at a time,
and $J-E$ is the effect of giving all photos together. Their difference
$r_{\mathrm{joint}}$ is the part of the joint effect that the separate
effects miss. Substituting $Q_i=E+F_i$ and $J=E+\sum_iF_i+r_{\mathrm{joint}}$
into Equation~\eqref{eq:learned} and collecting terms gives
(Proposition~\ref{prop:remainder})
\begin{equation}
\begin{gathered}
 V^{\mathrm{feedback}}
 =E+\sum_i(\gamma+a_i+b_i)F_i+\gamma r_{\mathrm{joint}},\\
 \gamma=1-\sum_i b_i.
\end{gathered}
 \label{eq:bridge}
\end{equation}
So the learned method can keep part of the joint remainder. Starting from
the same $E$, a weighted sum of the separate fields can reproduce
$V^{\mathrm{feedback}}$ exactly only if $\gamma r_{\mathrm{joint}}$ lies in their
span, and four fields span at most four of the latent's 294,912
dimensions. Unless $\gamma r_{\mathrm{joint}}$ happens to lie in that span,
removing $J$ changes which directions are available, not just the cost of
computing them.

\paragraph{One family of methods.}
Equation~\eqref{eq:bridge} gives every method of this kind the same form,
\begin{equation}
 V=E+\sum_i w_i\,F_i+\gamma\,r_{\mathrm{joint}},
 \label{eq:family}
\end{equation}
with a gain $w_i$ on each photo's field and a share $\gamma$ of the joint
remainder (Table~\ref{tab:family}). Native conditioning has $w_i=1$ and
$\gamma=1$, which gives $V=J$. Learned feedback proposes $2N$ weights, but
its velocity depends on them only through the $N+1$ numbers
$w_i=\gamma+a_i+b_i$ and $\gamma=1-\sum_ib_i$. Single-photo composition sets
$\gamma=0$, so it never computes the joint prediction, and replaces each
number $w_i$ by the spatial weight $\alpha_k[M_i(x)+M_0(x)]$ on a field
computed with the photo's own prompt
(Equation~\eqref{eq:singlevelocity}). Section~\ref{sec:restart} plots the
gains and the share that the trained controller applies.

\begin{table}[t]\centering\small\setlength{\tabcolsep}{4pt}
\begin{tabular}{@{}lll@{}}
\toprule
Method & Gain $w_i$ & Share $\gamma$\\
\midrule
Native conditioning & $1$ & $1$\\
Learned feedback & $\gamma+a_i+b_i$ & $1-\sum_ib_i$\\
Single-photo composition & $\alpha_k(M_i+M_0)$ & $0$\\
\bottomrule
\end{tabular}
\caption{The three ways of steering in the form of
Equation~\eqref{eq:family}. Learned feedback chooses its numbers at every
step with the trained controller. Single-photo composition uses a fixed
weight that varies over the latent tokens, on fields computed with each
photo's own prompt.}
\label{tab:family}
\end{table}

\paragraph{Bounded corrections.}
For Study II, Equation~\eqref{eq:singlevelocity} gives
$\norm{\alpha_k\widetilde u_k}\le R_k$ in exact arithmetic for every sum
$\widetilde u_k$, also when $\norm{\widetilde u_k}$ is below the floor
$\epsilon$ (Proposition~\ref{prop:routing}). For Study I, fix one step
$k$. For a radius $r\ge0$ and a vector $w$ of any length, let
$\Pi_r(w)=w\min(1,r/\norm{w})$ if $w\ne0$ and $\Pi_r(0)=0$, where
$\norm{\cdot}$ is the Euclidean norm. $\Pi_r$ shrinks a vector longer than
$r$ to length $r$ without changing its direction and leaves shorter
vectors unchanged, so it is the Euclidean projection onto the ball of
radius $r$ around zero. Let $D$ be the matrix whose $2N$ columns are the
fields $d^{(1)}_{1,k},d^{(2)}_{1,k},\ldots,d^{(1)}_{N,k},d^{(2)}_{N,k}$ of
Equation~\eqref{eq:twofields}, each flattened to
$2{,}304\times128=294{,}912$ values. A weight vector $c\in\R^{2N}$ lists
one weight per column in the same order, so $Dc$ is the combination of
the fields with these weights, and the executor map is
\[
 T_D(c)=\Pi_{\rho_k}\bigl(D\,\Pi_4(c)\bigr).
\]
For the proposal $c=c_k$, $\Pi_4$ is step~1 of the execution in
Section~\ref{sec:training-execution} and gives $c'_k$, multiplication by
$D$ is step~2 and $\Pi_{\rho_k}$ is step~3, so $T_D(c_k)=u_k$. The
executor lowers both radii by a tiny margin
(Appendix~\ref{app:execution}), which does not affect what follows. A
projection onto a ball never increases distances, so for any two weight
vectors $c$ and $\bar c$
\begin{equation}
\begin{split}
 \norm{T_D(c)-T_D(\bar c)}&\le\norm{D}_{\mathrm{op}}\norm{\Pi_4(c)-\Pi_4(\bar c)}\\
 &\le\norm{D}_{\mathrm{op}}\norm{c-\bar c},
\end{split}
 \label{eq:lipschitz}
\end{equation}
where $\norm{D}_{\mathrm{op}}=\max_{\norm{v}=1}\norm{Dv}$ is the operator
norm of $D$, the largest factor by which $D$ stretches a weight vector. A
change of the proposed weights therefore changes the correction by at
most $\norm{D}_{\mathrm{op}}$ times as much.

\paragraph{How a correction spreads.}
Even bounded corrections change the latents at which later predictions
are made. Write $J_k(z)=C_{\{1,\ldots,N\}}(z,\sigma_k;p)$ for the joint
prediction at step $k$ as a function of the latent $z$, so that
$J_k=J_k(z_k)$. Compare two runs from the same starting noise $\xi$: the
native run $y_0=\xi$, $y_{k+1}=y_k+h_kJ_k(y_k)$, and the controlled run
$z_0=\xi$, $z_{k+1}=z_k+h_k[J_k(z_k)+u_k]$, which is
Equation~\eqref{eq:update} with $V_k=J_k(z_k)+u_k$. Subtracting the two
updates gives, for the difference $\Delta z_k=z_k-y_k$ with
$\Delta z_0=0$,
\begin{equation}
 \Delta z_{k+1}=\Delta z_k+h_k[J_k(z_k)-J_k(y_k)]+h_k u_k.
 \label{eq:trajectory}
\end{equation}
For single-photo composition the same holds with $u_k$ equal to its
velocity $V^{\rm single}_k$ minus $J_k(z_k)$. The middle term shows that a
correction can also change every later prediction: once $\Delta z_k\ne0$,
the two runs query the model at different latents.
Proposition~\ref{prop:pathbound} (Appendix~\ref{app:trajectory}) bounds
$\norm{\Delta z_K}$ by the corrections and the step sizes, and
Proposition~\ref{prop:transport} (Appendix~\ref{app:pathmath}) gives
$\Delta z_K$ exactly.

\paragraph{Final images.}
Adding Equation~\eqref{eq:update} over all steps gives
$z_K=z_0+\sum_{k=0}^{K-1}h_kV_k$, and the image is $\mathcal D(z_K)$. For
the two runs above,
\begin{align}
 I_{\rm native}&=\mathcal D(y_K)\nonumber\\
 &=\mathcal D\!\left(\xi+\sum_{k=0}^{K-1}h_kJ_k(y_k)\right),\\
 I_{\rm feedback}&=\mathcal D(z_K)\nonumber\\
 &=\mathcal D\!\left(\xi+\sum_{k=0}^{K-1}h_k
       [J_k(z_k)+u_k]\right).
 \label{eq:endpoint-images}
\end{align}
For single-photo composition the bracket is its velocity
$E_k(z_k)+\alpha_k\sum_iF^M_{i,k}(z_k)$, with the predictions of
Section~\ref{sec:single} taken at the latent $z_k$. Every term of the
second sum is evaluated on the controlled path, so the two images differ
through the corrections $u_k$ and through the changed latents $z_k$.
Appendix~\ref{app:pathmath} shows exactly how each correction is carried
through the later steps, and Appendix~\ref{app:rounding} adds rounding.

\paragraph{Summary.}
These results describe the directions each method can use, prove that
the Study I controller treats all photos alike (Appendix~\ref{app:graphproof}),
bound each correction and its
sensitivity to the proposed weights, and trace how corrections reach the
final image. The experiments below measure what this control achieves in
practice.

\section{Experiments}
\label{sec:experiments}
\subsection{Settings}
All runs of our methods use the frozen FLUX.2-klein-base-4B model,
$768\times768$ images, 50 sampling steps and text guidance scale four.
Comparisons on the same model use the same photos, scene, seed, schedule
and numerical precision. The four photos of Study I and of the four-scene
test are from the DreamBooth dataset \citep{dreambooth} (robot and duck by
Varun Jampani and Nataniel Ruiz, CC BY 4.0; backpack and teapot by Laura
Chouette and Oriento, Unsplash License). Every Study I comparison uses the four
original, uncropped photos; Appendix~\ref{app:photo-prep} shows how cropping
to the object changed native conditioning on two development seeds. In Study I each photo keeps one role on every
seed: in training and in every evaluation with these four photos the
teapot is add and the robot, backpack and duck are preserve, all with
target 1, so add and preserve give the same deficit
$\delta_{i,k}=1-s_{i,k}$. We evaluate learned feedback (Study I) on twenty unseen
seeds with automatic match scores and a blind human rating (Section~\ref{sec:fresh}), and
single-photo composition (Study II) on new scenes and new photos with
blind human ratings (Sections~\ref{sec:four-scenes} and~\ref{sec:transfer}). Section~\ref{sec:layout}
runs both methods on the same twenty seeds, with the same automatic
scores, when the prompt also describes the arrangement.

\subsection{Study I: learned feedback on twenty unseen seeds}
\label{sec:fresh}
This test gives no layout: the prompt describes the scene, the photos
fix the objects, and the model decides where they go. We compare six systems on seeds 75001--75020, none of which was used
during development: native joint conditioning, the learned graph
controller and four other controllers. The scalar controller
predicts one pair of weights from $(k/K,\sigma_k,1-k/K)$ and uses it for
all photos. The multilayer perceptron (MLP) acts on each photo
separately, without messages or memory. RelDef is an untrained rule that
gives larger weights to photos that are further behind their target or
improving more slowly, and Hybrid adds a learned correction to that rule.
Appendix~\ref{app:rival-rules} gives the exact rules.

The matching head of Section~\ref{sec:feedback} scores each final image against every photo,
giving scores $s_i$, and each image counts with its weakest score,
$s^{\min}=\min_i s_i$, so a missing object
cannot be hidden by averaging it with good ones. Learned graph feedback
reaches the highest mean, 0.7431 against 0.5076 for native conditioning.
The paired gain is 0.2355, with improvements on 15 of the 20 seeds (exact
two-sided Wilcoxon signed-rank test, $p=0.0094$; exact one-sided sign
test, $p=0.0207$; Appendix~\ref{app:tests} shows both computations).
With Holm's correction over the five comparisons with native
conditioning, the signed-rank $p$ is 0.047, and a paired bootstrap gives
0.08 to 0.39 as a 95\% interval for the mean gain. The weakest score falls
below 0.1 on 2 of the 20 feedback images against 5 of the 20 native
images. Feedback lowers the weakest score on 5 seeds, most on 75014 (0.434
to 0.025) and 75005 (0.329 to 0.111).

\begin{table*}[t]\centering\small
\begin{tabular}{lrrrr}
\toprule
System & \shortstack[r]{Mean weakest\\score} & \shortstack[r]{Gain over\\native} & \shortstack[r]{Raw calls/\\image} & \shortstack[r]{Seconds/\\image}\\
\midrule
Native joint conditioning & 0.5076 & --- & 100 & 312\\
Scalar controller & 0.4784 & $-0.0292$ & 600 & 715\\
Per-photo MLP & 0.5886 & $+0.0810$ & 600 & 714\\
Rule plus learned correction (Hybrid) & 0.6108 & $+0.1031$ & 600 & 713\\
Relative-deficit rule (RelDef) & 0.6514 & $+0.1438$ & 600 & 713\\
\textbf{Learned graph feedback} & \textbf{0.7431} & $\boldsymbol{+0.2355}$ & 600 & 715\\
\bottomrule
\end{tabular}
\caption{Study I: learned feedback on twenty unseen seeds, with the same four
photos for all systems. Each image counts with the lowest of its four
match scores (range 0--1). Seconds/image is the recorded mean time
per image, including previews and scoring, measured in the same evaluation
on one GPU.}
\label{tab:study1}
\end{table*}

\begin{figure*}[htbp]\centering
\includegraphics[width=\textwidth]{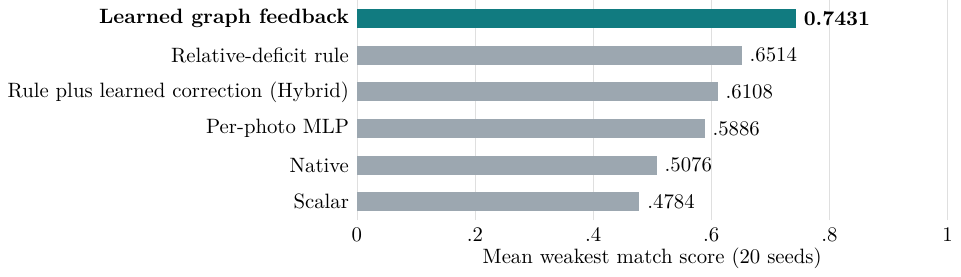}
\caption{Study I: mean weakest match score of the six systems on the same twenty
seeds. Learned graph feedback scores highest.}
\label{fig:six-systems}
\end{figure*}

Even the untrained RelDef rule, which weights each photo by its score
deficit, improves
on native conditioning (+0.1438; better on 16 of 20 seeds, one-sided sign
test $p=0.0059$). The graph controller has the highest mean score. It beats RelDef on 14 of 20 seeds;
their direct paired difference is not significant (two-sided signed-rank test, $p=0.2455$).
The graph controller beats the shared scalar controller on 18 of 20 seeds
($p=0.0002$) and the per-photo MLP on 14 of 20 (signed-rank $p=0.048$);
against the MLP, the one-sided sign test ($p=0.058$) narrowly misses our
pre-specified criterion of $p<0.05$ (Appendix~\ref{app:controller-comparisons}).

\begin{figure*}[t]\centering
\includegraphics[width=\textwidth]{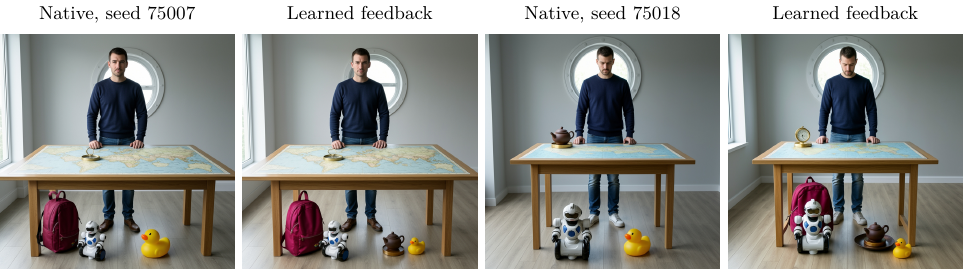}
\caption{Study I: learned feedback recovers objects that native joint
conditioning misses on unseen seeds: the teapot (left pair) and the
burgundy backpack (right pair). Full, unedited images; all twenty pairs
appear in Appendix~\ref{app:atlas-feedback}.}
\label{fig:recoveries}
\end{figure*}

Figure~\ref{fig:recoveries} shows two objects that native conditioning
drops and learned feedback restores. An independent reviewer, unaware of
this research and blind to which system produced each image, reviewed all 120
final images of the six systems. The review confirms recoveries such as
the teapot on seed 75007, the backpack on 75018 and both on 75020, and a
burgundy backpack that matches its photo where native conditioning draws a
generic dark one. It also finds score errors in both directions: a teapot
scored 0.953 with no teapot visible in the feedback image of seed 75008
(native conditioning scores 0.898 on the same seed, so the error is not
specific to the controller), and a dark backpack present with a score of
0.025. Appendix~\ref{app:atlas-feedback} shows all twenty image pairs.

A second blind rating counts the successes. An independent reviewer saw
the final images of native conditioning and learned feedback in one shuffled
list, without system names, seeds or scores, and marked each of the four
objects as matching its photo, present but different, or absent
(Appendix~\ref{app:study1-rating}). As in Section~\ref{sec:four-scenes}, a
success needs all four objects to match their photos and no severe visual
defect. Native conditioning succeeds on 2 of the 20 seeds and learned feedback
on 13: feedback is better on 11 seeds and worse on none (exact two-sided sign
test, $p=0.001$). The match score understates this gain. Of the 11 native
images whose weakest score is at least 0.5, only 2 are successes; 3 show a
backpack that does not match its photo, and 6 lack an object.

\subsection{Study I: where the feedback acts, and a restart at step 20}
\label{sec:restart}
Does the graph follow a recurring pattern, or does it also respond to the current preview?
For each seed we replaced each photo's live match score with its mean at the same step
on the other nineteen seeds. At the first step, the latent, fields and initial memory were
identical within each pair; only the score and its derived deficit differed in the graph input.
On all twenty seeds, the applied weights changed, as did the velocity used by the sampler
and the latent after its first update. For each seed, let $d$ be the final
weakest-photo score with live inputs minus that with typical inputs. Live inputs scored
higher on 11 seeds and lower on 9 (median $d=+0.0026$). The means were 0.7431 with
live inputs and 0.7515 with typical inputs (mean $d=-0.0084$; exact two-sided signed-rank
$p=0.78$). Thus the weights respond to the individual preview, while the recurring pattern
accounts for most of the gain over native conditioning (0.5076) on these photos.

In a second test, we replaced the entire proposed weight vector by the mean proposal at that step
on the other nineteen seeds. The fourteen completed images showed the same objects as the
controller's own images; the steering fields were still computed from each run's current latent.
The shared scalar controller, which follows one learned schedule for all
photos, scores 0.4784, below native conditioning, while the graph's
photo-specific schedule reaches 0.7431 and runs unchanged with a photo it
never saw (Appendix~\ref{app:banana}).

\begin{figure*}[t]\centering
\includegraphics[width=\textwidth]{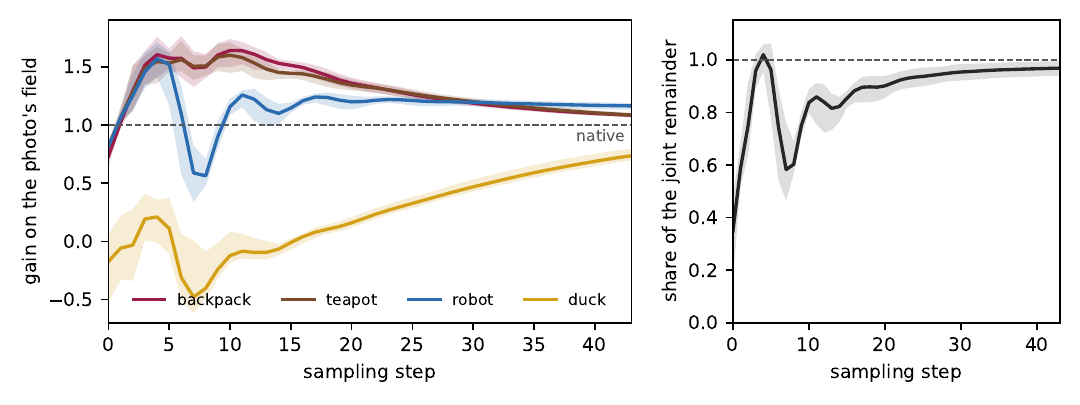}
\caption{What the trained controller applies on the twenty seeds, in
the form of Equation~\eqref{eq:family}. Left: the gain $\gamma+a_i+b_i$ on
each photo's field. Right: the share $\gamma$ of the joint remainder. Lines
are means over the seeds, and bands show the range. Native conditioning has
gain one and share one at every step.}
\label{fig:schedule}
\end{figure*}

Equation~\eqref{eq:family} shows what this schedule is.
Figure~\ref{fig:schedule} plots the gain that the controller applies to
each photo's field and the share of the joint remainder that it keeps, on
the twenty seeds. During steps 3 to 19 the mean gains are 1.54 for the
backpack, 1.50 for the teapot, 1.15 for the robot and $-0.06$ for the duck,
and the controller keeps 84\% of the joint remainder. From step 20 on, the
first three gains settle near 1.2 and the duck's rises to 0.7. The backpack
and the teapot are the objects on which native conditioning fails most
often, in 12 and 9 of its 20 images in the blind rating of
Section~\ref{sec:fresh}, and the duck is never missing. The controller has
learned to strengthen, early in sampling, the photos that joint conditioning
neglects and to hold back the one that always appears, and it does so in
almost the same way in every run.

The match score becomes informative part-way through sampling. At step 10
some photo scores below 0.5 in every run; at step 20 ($\sigma\approx0.90$)
this happens in eight of the twenty runs, including all four whose final
weakest score is below 0.6. The step-20 preview is still mostly noise. On three runs missing an object,
tripling that photo's proposed weights at steps 20--29 did not bring the
object back. The mean absolute pixel change was 1.5--2.1 on a 0--255 scale.
Other stronger or retrained corrections tested within a run did not
restore a missing object without losing another. The score therefore does two jobs: during training it
shapes the schedule through the response model, and during sampling it can
judge whether the run is on track.

We use this second job with one rule. At step 20, if any photo scores below
0.5, the run stops and restarts from new noise, at most twice; the first
attempt with no photo below 0.5 is kept, and if all three are flagged, the
one with the highest weakest score at step 20. The controller, fields,
limits and score are unchanged, and the rule was fixed before any restart was run. The step-20 check had already
been examined on the recorded first runs of twenty requests; the same rule was used
without change on all 29 requests. Restart $j$ of a request with seed $s$
uses seed $s+100{,}000\,j$. For inspection, we completed every attempt, including the discarded ones.
On the original 20 requests there were 20 kept attempts and 12 discarded
attempts. Stopping the discarded attempts at step 20 of 50 would use
$(20+12\times20/50)/20=1.24$ times as many backbone calls as feedback
without restart. This compares restart to one controller run, not to selecting among several native runs. The choice of image uses only the step-20 scores. Appendix~\ref{app:restart-math} gives the
expected cost and the probability that the kept run passes the check.

\begin{figure*}[t]\centering
\includegraphics[width=\textwidth]{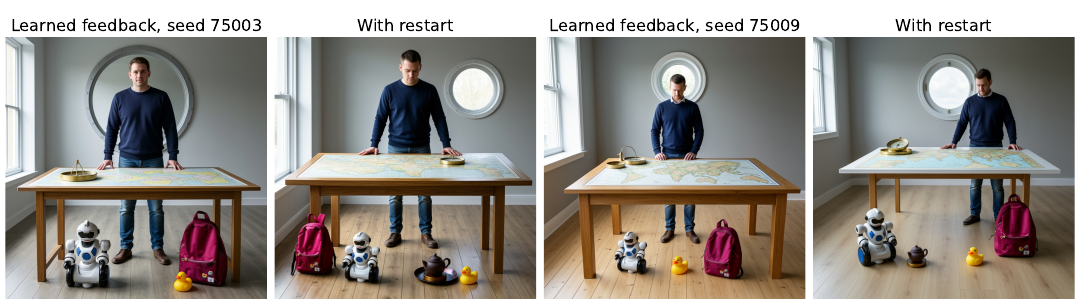}
\caption{Study I with the restart at step 20. Each pair shows a
request's first run, flagged at step 20, and the image the rule keeps. The
first runs of seeds 75003 and 75009 lack the teapot (weakest scores 0.074
and 0.504), and the kept runs show all four objects (0.943 and 0.933). Full,
unedited images.}
\label{fig:restart}
\end{figure*}

Across all 29 requests, the blind reviewer rated 27 images as successes with restart
and 19 without it: 9 improved and 1 worsened (exact two-sided sign test on all pairs,
$p=0.021$; Table~\ref{tab:restart}). The mean automatic score of the weakest photo
rose from 0.724 to 0.896 (exact two-sided signed-rank $p=0.0049$), with no kept image below 0.1.
On the original twenty requests the mean rose from 0.7431 to 0.9026 ($p=0.039$);
on the nine additional requests (77001--77009) it rose from 0.6800 to 0.8805.
Figure~\ref{fig:restart} shows two examples; Appendix~\ref{app:restart-requests} lists
every restarted request, and Appendix~\ref{app:atlas-restart} shows all eleven pairs.

The check at step 20 agrees with the reviewer and is a stricter
judge than the final score. All ten first runs that the reviewer rated as
failures were flagged at step 20, although five of them have a final weakest
score of at least 0.5, among them seed 75008, whose image lacks the teapot at
a final score of 0.953. Of the nineteen successful first runs, one was
flagged (seed 75006). The rule's blind spots show in three kept runs: two
still lack the teapot (seeds 75006 and 77006), and one shows the duck twice
(seed 75014), which a score per photo does not count. The follow-up protocol counts a duplicate as a failure. Applying that
rule to all 29 requests gives 26 successes with restart versus 19 without
($p=0.039$).

\begin{table}[t]\centering\small\setlength{\tabcolsep}{3pt}
\begin{tabular}{@{}lrrrr@{}}
\toprule
System & \shortstack[r]{Mean\\weakest} & \shortstack[r]{Below\\0.1} & \shortstack[r]{Blind\\rating} & \shortstack[r]{Calls/\\image}\\
\midrule
\multicolumn{5}{@{}l}{\emph{All 29 requests, paired}}\\
Learned feedback & 0.7235 & 4/29 & 19/29 & 600\\
\quad with restart & \textbf{0.8958} & 0/29 & \textbf{27/29} & 741\\
\midrule
\multicolumn{5}{@{}l}{\emph{Twenty seeds of Table~\ref{tab:study1}}}\\
Native conditioning & 0.5076 & 5/20 & 2/20 & 100\\
Learned feedback & 0.7431 & 2/20 & 13/20 & 600\\
\quad with restart & \textbf{0.9026} & 0/20 & \textbf{19/20} & 744\\
\midrule
\multicolumn{5}{@{}l}{\emph{Nine new seeds (77001--77009)}}\\
Learned feedback & 0.6800 & 2/9 & 6/9 & 600\\
\quad with restart & \textbf{0.8805} & 0/9 & \textbf{8/9} & 733\\
\bottomrule
\end{tabular}
\caption{Learned feedback with the restart of Section~\ref{sec:restart}:
when a photo scores below 0.5 at step 20, the run restarts from new noise, at
most twice. Each image counts with its weakest final score, as in
Table~\ref{tab:study1}; calls per image count a stopped run as 40\% of a run.
The blind rating counts the images in which all four objects match their
photos, with no severe visual defect (Section~\ref{sec:fresh}).}
\label{tab:restart}
\end{table}

\subsection{Study II: single-photo composition across four scenes}
\label{sec:four-scenes}
In the four-scene test, we compose the robot, backpack, teapot and duck photos in a
greenhouse, a workshop, a reading room and an art studio, with two fixed
seeds per scene. We compare the full method with the same method without
its attention mask, and with LAMIC \citep{lamic}, a published method for
composing several reference images, run with its official code and
settings on its own FLUX.1-Kontext model with 12 billion parameters.
The two systems also differ in resolution, number of steps and
weight precision (Appendix~\ref{app:lamic}).

An independent reviewer, blind to which method produced each image,
judged every output. A success needs all four objects to match their
photos and no severe visual defect. Single-photo composition succeeds in
seven of the eight cases. The eighth was rated uncertain because of a
small defect in an easel; counting it gives eight of eight. Without the
attention mask the count drops to six, and LAMIC succeeds in none
(Table~\ref{tab:initial}).

\begin{table*}[t]\centering\small
\begin{tabular}{lrrr}
\toprule
System & All four identities & Success & Counting uncertain case\\
\midrule
\textbf{Single-photo composition} & \textbf{8/8} & \textbf{7/8} & \textbf{8/8}\\
No attention mask & 6/8 & 6/8 & 6/8\\
LAMIC & 0/8 & 0/8 & 0/8\\
\bottomrule
\end{tabular}
\caption{Study II: blind human evaluation on four scenes (two seeds each). A success
needs all four objects to match their photos and no severe visual
defect.}
\label{tab:initial}
\end{table*}

Even with the uncertain case counted as a failure, the advantage over
LAMIC is significant (exact two-sided paired sign test, $p=0.0156$, or
$0.0313$ after Holm correction for two comparisons \citep{holm}).
Appendix~\ref{app:evaluation} lists every rating and computes these tests,
and Appendix~\ref{app:atlas-initial} shows all 24 images.

\subsection{Study II: sixteen new photos on the same model}
\label{sec:transfer}
In the test with new photos, we fix four new sets of four photos and test each set in a studio
and a greenhouse. The sets contain (1) a shoe, camera, mug and clock; (2)
a bear, vase, piggy bank and cactus; (3) a puzzle cube, bowl, pineapple
ornament and headphones; and (4) a hat, hair dryer, drum and handbag.
The sixteen photos come from the LAMIC dataset. Photos, prompts, layouts
and seeds were fixed before generation.

\begin{figure*}[t]\centering
\includegraphics{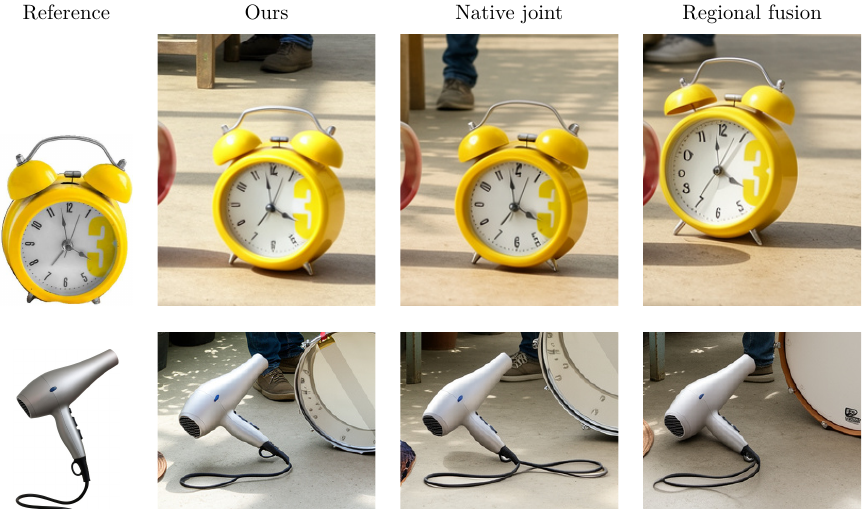}
\caption{Study II: detail in two cases with new photos: the clock, seed 86502
(top), and the hair dryer, seed 86508 (bottom). Each row uses the same
crop for every method. The photos are shown in full, and the full outputs
are in Appendix~\ref{app:fullimages}.}
\label{fig:details}
\end{figure*}

We compare our unchanged rule with native joint conditioning and regional
fusion, all on the same model and from the same initial latent in each
case. Native conditioning receives the layout through the text. Regional
fusion receives the same prompts and masks as our method but combines
full predictions instead of fields; Appendix~\ref{app:comparators} gives
its exact rule.

An independent reviewer, blind to which method produced each image,
rated all 24 outputs with the same success criterion and, separately,
whether the requested scene was retained. Single-photo composition and
native joint conditioning each succeed in seven of eight cases, and
regional fusion in one (Table~\ref{tab:transfer}). Our method also keeps
the requested scene in all eight cases, against five for native
conditioning and seven for regional fusion, and it beats regional fusion
in six cases without losing any.

\begin{table*}[t]\centering\small
\begin{tabular}{lrrr}
\toprule
Human rating & Ours & Native joint & Regional fusion\\
\midrule
\textbf{Success} & \textbf{7/8} & 7/8 & 1/8\\
All four reference identities & 7/8 & 7/8 & 1/8\\
Requested scene fully retained & \textbf{8/8} & 5/8 & 7/8\\
Exact object count & 8/8 & 8/8 & 8/8\\
Requested left-to-right order & 8/8 & 8/8 & 8/8\\
Visible gaps between objects & 4/8 & 4/8 & 4/8\\
\bottomrule
\end{tabular}
\caption{Study II: blind human ratings for all eight cases with new photos.}
\label{tab:transfer}
\end{table*}

Giving the model one photo per query therefore keeps the look of several
photos in one scene, without any training. Each query is 44\% shorter
than a joint query (3,830 against 6,811 tokens), at the cost of more
model calls (Table~\ref{tab:cost}; the longer times in
Table~\ref{tab:initial-resources} include diagnostic scoring).

\begin{table*}[t]\centering\small
\begin{tabular}{lrrr}
\toprule
Recorded cost on RTX A5000 & Ours & Native joint & Regional fusion\\
\midrule
Maximum photos per query & \textbf{1} & 4 & 1\\
Maximum tokens per query & \textbf{3,830} & 6,811 & 3,830\\
Raw calls per image & 900 & 100 & 500\\
Mean generation time (seconds) & 397.0 & 91.5 & 222.8\\
Peak allocated memory (GiB) & 8.92 & 8.77 & 8.81\\
\bottomrule
\end{tabular}
\caption{Study II: measured cost in the test with new photos (eight images
per system). Memory is the peak allocated GPU memory over the whole
run.}
\label{tab:cost}
\end{table*}

Figure~\ref{fig:details} shows the kind of detail the reviewer judged. In
the clock example our output keeps every numeral legible except the nine,
while each baseline changes more than four. In the hair dryer example
both baselines add extra cable and change the handle.
Appendix~\ref{app:atlas-transfer} shows all 24 outputs.

\subsection{A layout instruction, and both methods on the same test}
\label{sec:layout}
The test of Section~\ref{sec:fresh} gives no layout, and single-photo
composition cannot run on it as it stands, because it places each photo
with a box. To compare the two methods on the same test, we give both the
same layout information. Besides its four boxes, single-photo composition
ends its scene prompt $p_0$ (Section~\ref{sec:single}) with a short instruction
that names the objects and their order: ``Arrange the four
objects in a single horizontal row on the floor in the bottom third of the
photograph: robot at the far left, backpack at the middle left, teapot at
the middle right, and rubber duck at the far right. Leave a visible gap
between adjacent objects. Place none of these four objects on the table.''
We append this instruction to the prompt of the test in
Section~\ref{sec:fresh} and rerun native conditioning and learned feedback
on the same twenty seeds, with the trained controller of
Section~\ref{sec:fresh} and every other setting unchanged. The instruction enters every prediction that uses the
prompt, so $J_k$, $E_k$ and every $Q_{i,k}$ change with it. We also run
single-photo composition on this test, with the same instruction and its four
boxes, and score every image with the same matching head
(Table~\ref{tab:layout}; Appendix~\ref{app:layout-seeds} lists every
seed).

\begin{figure*}[t]\centering
\includegraphics[width=\textwidth]{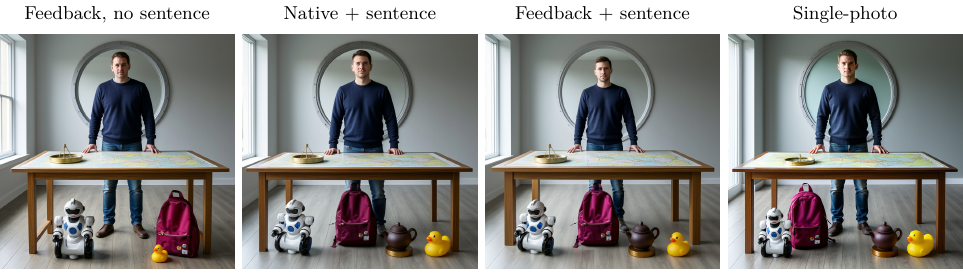}
\caption{Seed 75003. In the panel labels, ``sentence'' denotes the full layout instruction. Without the layout instruction, learned feedback loses the
teapot (weakest score 0.074). With the instruction, native conditioning,
learned feedback and single-photo composition all place the four objects
in one row (weakest scores 0.947, 0.936 and 0.948). Full, unedited images.}
\label{fig:layout}
\end{figure*}

The instruction lifts every low score. Native conditioning rises from 0.5076
to 0.9313, better on 19 of the 20 seeds (exact two-sided Wilcoxon
signed-rank test, $p=3.8\times10^{-6}$), and learned feedback rises from
0.7431 to 0.9352, better on 17 seeds ($p=0.0004$). With the instruction, no
image has a weakest score below 0.86; without it, nine native images and
three feedback images score below 0.5. Learned feedback and single-photo
composition then have similar match scores: 0.9352 against 0.9346, with learned feedback
ahead on 11 of the 20 seeds ($p=0.70$). Learned feedback reaches this
level without layout boxes. Its margin over native conditioning with the same
instruction is small ($+0.0039$, ahead on 10 seeds, $p=0.70$): the layout comparison measures photo-match scores, not human-rated success. Native conditioning with the
instruction reaches this level with one sixth of the model calls of learned
feedback (Table~\ref{tab:layout}). Per photo, learned feedback with the
instruction scores higher than single-photo composition on the robot (0.965
against 0.956) and the backpack (0.967 against 0.961), level on the duck
(0.954 against 0.952) and lower on the teapot (0.941 against 0.954).
Figure~\ref{fig:layout} shows one seed.

\begin{table*}[t]\centering\small
\begin{tabular}{llrrr}
\toprule
System & Layout input & \shortstack[r]{Mean\\weakest} & \shortstack[r]{Below\\0.5} & \shortstack[r]{Calls/\\image}\\
\midrule
\multicolumn{5}{@{}l}{\emph{No layout given (the test of Section~\ref{sec:fresh})}}\\
Native joint conditioning & none & 0.5076 & 9 of 20 & 100\\
\textbf{Learned graph feedback} & none & \textbf{0.7431} & 3 of 20 & 600\\
Single-photo composition & --- & \multicolumn{2}{r}{needs a box per photo} & 900\\
\midrule
\multicolumn{5}{@{}l}{\emph{Layout given}}\\
Native joint conditioning & text & 0.9313 & 0 of 20 & 100\\
\textbf{Learned graph feedback} & text & \textbf{0.9352} & 0 of 20 & 600\\
Single-photo composition & text and boxes & 0.9346 & 0 of 20 & 900\\
\bottomrule
\end{tabular}
\caption{The twenty seeds of Table~\ref{tab:study1} in the two settings.
Comparisons are within a setting. All images are scored by the same
matching head; each counts with the lowest of its four scores (mean over
the 20 seeds); ``Below 0.5'' counts the images whose lowest score is below
0.5, and the last column gives the model calls per image.}
\label{tab:layout}
\end{table*}

\section{Discussion}
\label{sec:practical}
Learned feedback (Study I) is most useful when joint conditioning is a good start
but sometimes drops an object. This is the case when the user fixes the
objects but not their arrangement, where single-photo composition, which
needs a box per photo, does not apply. With a short layout instruction, native conditioning already reaches the
level of both methods (0.931 against 0.935) with one sixth of the model
calls of learned feedback (Section~\ref{sec:layout}); learned feedback then
matches single-photo composition with the text instruction alone, without boxes. Because one shared network handles all photos, a new photo
needs no new parameters: in Appendix~\ref{app:banana} the frozen controller
adds a banana it never saw in training. Single-photo composition (Study II) serves a
different need: it gives the model one photo at a time, still produces one
scene, and works on new photos without any training. Both methods suit
tasks in which every given object must appear and the set of photos changes
from one request to the next.

The main cost is computation. With four photos, learned feedback uses six
times as many model calls as native conditioning and single-photo
composition nine times; in our sampler a learned-feedback image takes 715
seconds and a native image 312 (Table~\ref{tab:study1}). In the blind rating, all four objects matched their photos in 13 of 20
feedback images versus 2 of 20 native images (Section~\ref{sec:fresh}). On the twenty seeds the weakest score
falls below 0.1 for 5 native images and 2 feedback images. The restart at step 20 (Section~\ref{sec:restart}) removes
the remaining two; with early stopping it would use 1.24 times as many
backbone calls as learned feedback without restart. Study I was trained and tested with one scene and one set of
four photos; other scenes, photo sets and numbers of photos remain to be
tested beyond the banana example. Each human evaluation used one blind
reviewer, and our experiments cover adding and keeping objects. Next steps
are removing objects and combining the two methods for many photos:
single-photo composition would place groups of photos in boxes, and inside
each box the frozen controller would correct that group's joint prediction,
so no model query would hold more than one group's photos.

The learned schedule acts early in these runs. By step 20 the match
score helped identify runs worth restarting, even though the preview was
still mostly noise. Strengthening the correction at that point did not
recover the missing object in the three runs tested. A score
that is reliable earlier, for example one read from the model's attention,
would let the same controller react within the run; the restart already
turns the present score into a strong and cheap check.

\section{Conclusion}
Differences between a frozen generator's own predictions with different
sets of photos can steer generation from several reference photos. Learned
graph feedback (Study I) uses them to recover dropped objects and raises the mean
weakest match score from 0.51 to 0.74 on unseen seeds of one scene with no
layout given, and to 0.90 when runs whose score is still low at step 20
restart; with a short layout instruction, native
conditioning already reaches 0.931, and learned feedback (0.935) matches
single-photo composition without layout boxes. Single-photo composition (Study II) uses them
to combine several photographed objects without joint queries or training;
it outperforms LAMIC in a blind human evaluation and matches joint
conditioning on new photos. Our analysis relates the two methods through
the joint remainder and bounds how each correction spreads. In its
terms, the trained controller strengthens the photos that joint conditioning
neglects. Both methods
control how closely an image follows its reference photos at sampling time,
without retraining the generator.

\FloatBarrier
\backmatter

\section*{Declarations}

\begin{itemize}
\item \textbf{Funding} No funding was received for conducting this study.
\item \textbf{Competing interests} The authors have no competing interests to declare that are relevant to the content of this article.
\item \textbf{Ethics approval and consent to participate} Each human evaluation was carried out by one unpaid volunteer who was not involved in this research. The volunteer was told the purpose of the evaluation and agreed to take part. No personal data were collected.
\item \textbf{Consent for publication} Not applicable.
\item \textbf{Data availability} The prompts, seeds, boxes, per-image match scores, trained weights and all generated images are available from the corresponding author on reasonable request. The blind human ratings are reported in Tables~\ref{tab:initial}, \ref{tab:transfer}, \ref{tab:allinitial} and~\ref{tab:quartets} and, for Study I, in Table~\ref{tab:study1-rating}.
\item \textbf{Materials availability} Not applicable.
\item \textbf{Code availability} The code is available from the corresponding author on reasonable request.
\end{itemize}

\begin{appendices}
\counterwithin*{figure}{section}
\counterwithin*{table}{section}
\counterwithin*{equation}{section}

\section{Implementation and training details}
\label{app:architecture}

\subsection{Model settings (both studies) and policy inputs (Study I)}
Both studies use FLUX.2-klein-base-4B at revision
\texttt{a3b4f4849157f664bdbc776fd7453c2783562f4d}.
At $768\times768$ resolution the packed latent has shape
$1\times2304\times128$: a $48\times48$ grid of tokens with 128 values each.
Both studies run the backbone in bfloat16 and update the latent in
float32. The two text branches of classifier-free guidance are the
predictions with the prompt and with the empty prompt. Study I combines
them in bfloat16 and then converts the guided velocity to float32; Study
II converts both predictions to float32 before combining them. The
corresponding arms within each comparison use the same precision rule.

For the Study I controller, Section~\ref{sec:feedback} defines the node input $f_{i,k}$, the edge
values (Equation~\eqref{eq:edge}) and the network
(Equations~\eqref{eq:node-encoder}--\eqref{eq:policy-head}), and
Table~\ref{tab:features} lists the eight input blocks in the order they
are stored. Three details complete the definition.
\begin{enumerate}
\item \emph{Cells.} A token $x=(x_1,x_2)$ in column $x_1$ and row $x_2$ of
an image whose columns run from $x_1^{\min}$ to $x_1^{\max}$ and rows from
$x_2^{\min}$ to $x_2^{\max}$ belongs to the cell in row
$\lfloor4(x_2-x_2^{\min})/(x_2^{\max}-x_2^{\min}+1)\rfloor$ and column
$\lfloor4(x_1-x_1^{\min})/(x_1^{\max}-x_1^{\min}+1)\rfloor$ of the
$4\times4$ grid.
Cells are numbered row by row. Each of the first two blocks stores the 128 channel means
of the first cell, then those of the second cell and so on, followed by
the 16 flags; an empty cell has zero means and flag 0.
\item \emph{Field location} values are stored cell by cell, with the two
fields' values for a cell next to each other.
\item \emph{Previous weights}. The next step receives the weights the executor actually applied, not the weights the policy proposed.
\end{enumerate}

\begin{table*}[htbp]\centering\small
\begin{tabularx}{\linewidth}{Xr}
\toprule
Block of the node input $f_{i,k}$ & Values\\
\midrule
1. Coarse photo: 128 channel means of the photo's latent in each of $4\times4$ cells, and 16 flags for nonempty cells & 2,064\\
2. Coarse scene: the same averages for $z_k-\sigma_kJ_k$ & 2,064\\
3. Field location: share of each field's squared norm in each cell & 32\\
4. Change in field size $\zeta^{(1)}_{i,k-1}-\zeta^{(1)}_{i,k}$ and $\zeta^{(2)}_{i,k-1}-\zeta^{(2)}_{i,k}$, and two flags for the first step & 4\\
5. Role: one-hot add, suppress or preserve & 3\\
6. Measurement $s_{i,k},\tau_i,\nu_{i,k},1,\delta_{i,k},\Delta s_{i,k},\omega_{i,k}$ & 7\\
7. Previous applied weights $a_{i,k-1},b_{i,k-1}$ & 2\\
8. Field size $\zeta^{(1)}_{i,k},\zeta^{(2)}_{i,k}$ & 2\\
\midrule
Total & 4,178\\
\bottomrule
\end{tabularx}
\caption{The eight blocks of the node input $f_{i,k}$ of the Study I controller, in the order they
are stored (Section~\ref{sec:feedback}).}
\label{tab:features}
\end{table*}

\detailfigure{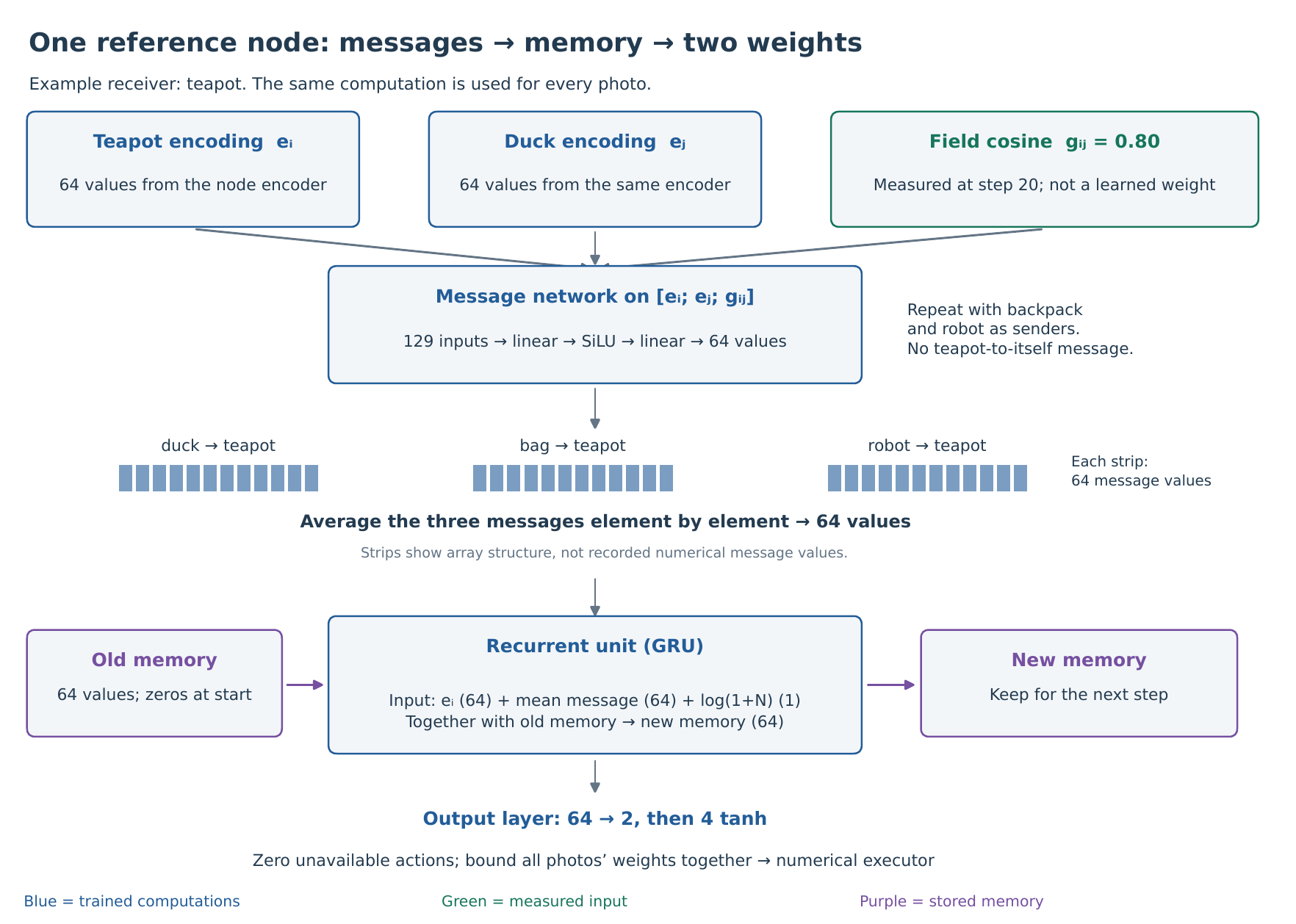}{1.0}{One message and one
memory update of the Study I controller. For the message from the duck to the teapot, the message
network maps the two node encodings (64 values each) and their field
cosine, 129 inputs in all, to 64 values. The same network computes the
messages from all three other photos, and the teapot averages them with
equal weights. Its own encoding, the mean message and $\log(1+N)$ form
the GRU input of 129 values. The GRU combines this input
with the previous memory of 64 values into the new memory. A linear head
maps the new memory to two values, and the scaled tanh, the mask and the
joint norm limit turn them into proposed weights. The new memory is kept
for the next step. The feature strips are schematic.}{fig:message-detail}

\begin{figure*}[htbp]\centering
\includegraphics[width=.98\linewidth]{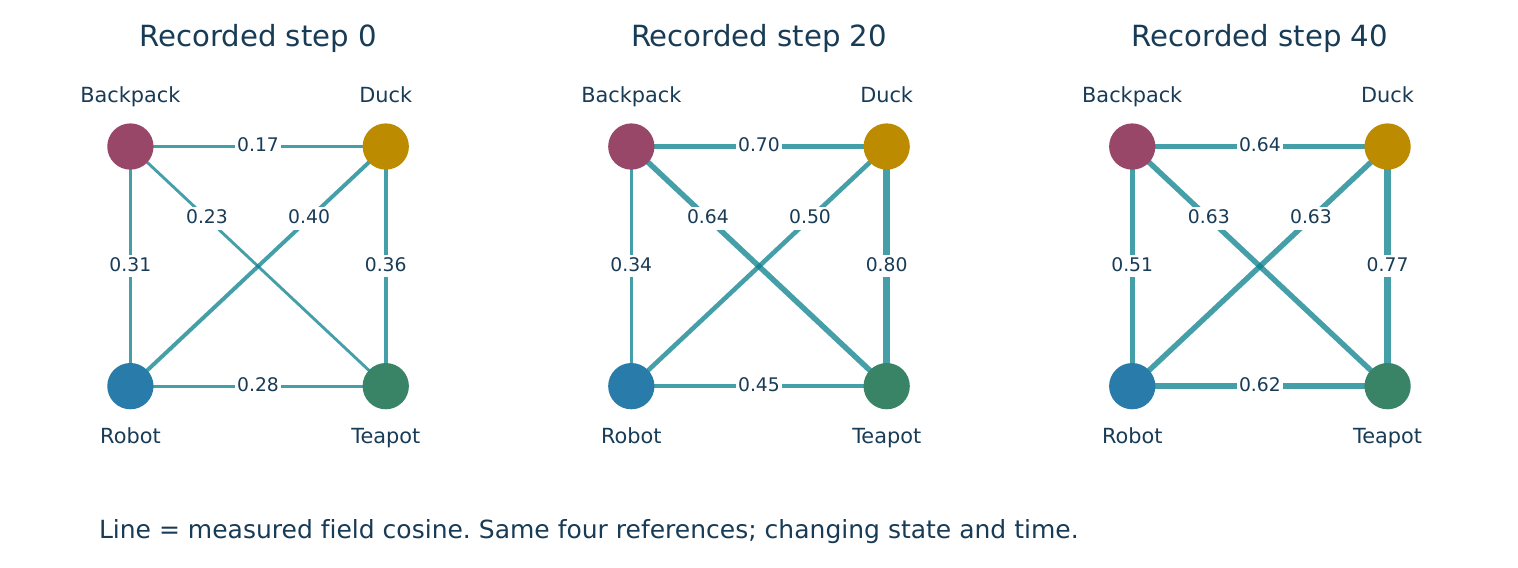}
\caption{Field similarities measured in a Study I development run (seed 66001).
Each node is a photo, and each edge label is the cosine given to the
message network at the step shown; the values change as the latent
evolves.}
\label{fig:graph}
\end{figure*}

\subsection{Study I: parameter count and training cost}
The policy has 317,826 parameters, shared by all photos.
Table~\ref{tab:parameters} derives the count from the layer sizes. It
does not depend on the number of photos or on what they show. More photos
do cost more memory and computation at run time: there are $N$ node
memories and $N(N-1)$ directed messages.

\begin{table*}[htbp]\centering\small
\begin{tabularx}{\linewidth}{Xrr}
\toprule
Part & Calculation & Parameters\\
\midrule
Node map & $4181\cdot64+64$ & 267,648\\
Layer normalization & $64+64$ & 128\\
Message network & $129\cdot64+64+64^2+64$ & 12,480\\
Recurrent cell & $3\cdot64\cdot129+3\cdot64^2+6\cdot64$ & 37,440\\
Two-output head & $64\cdot2+2$ & 130\\
\midrule
Policy total & & 317,826\\
Response model (training only) & $26\cdot64+64+64^2+64+64+1$ & 5,953\\
\bottomrule
\end{tabularx}
\caption{Sizes of the Study I controller and its response model. The counts leave
out the frozen generator, decoder and DINOv2 and the matching head (12,738
parameters). The reset gate, update gate and candidate memory of the GRU
each have input weights, hidden weights and two bias vectors.}
\label{tab:parameters}
\end{table*}

Training is cheap: the small networks reuse the recorded features, so the
4,000 updates generate no image and never backpropagate through FLUX. At
generation time the response model is not used; the policy and the
matching head are the only trained parts that run. The
edges reuse the fields, so they cost a few dot products and no extra
model calls.

\subsection{Study I: the matching head and its training}
\label{app:readout-training}
The matching head is part of Study I. It computes the logits of the
match score of Equation~\eqref{eq:score-main}, which the Study I controller
reads during sampling; Study II does not use it to steer generation. After
sampling, the same frozen head scores the final images of all systems in
Sections~\ref{sec:fresh} and~\ref{sec:layout}, including those of
single-photo composition in Section~\ref{sec:layout}. It has 12,738 parameters: a linear
projection $U\in\R^{32\times384}$ without bias and two small networks,
$\mathrm{MLP}_{\rm cat}$ with 3 inputs and $\mathrm{MLP}_{\rm app}$ with 7
inputs, each a linear layer to 32 values, SiLU and a linear layer to one
value. DINOv2-small stays frozen; the head is trained
once, with 1,000 Adam updates on five generated images of the four Study I
objects and on the four reference photos themselves, and then kept frozen for data
collection, controller training and evaluation. The five generated training images included native and controlled runs;
one was the final image of an imitation demonstration. None came from the evaluation seeds 75001--75020 or 77001--77009. It still scores the
banana, which it never saw, at 0.859 (Appendix~\ref{app:banana}).

\paragraph{Patch features and logits.}
The matching head compares two images: the preview, which is the model's
current estimate of the final image (Section~\ref{sec:shared}), and one
reference photo. Both are resized to $448\times448$ pixels, each color
channel is normalized with the ImageNet mean and standard deviation, as
DINOv2 expects, and both images pass through the frozen DINOv2-small
network. DINOv2 divides an image into a $32\times32$ grid of squares of
$14\times14$ pixels and returns for each square a list of 384 numbers
computed from what the square shows; squares that show similar things get
similar lists. We average these lists over blocks of $2\times2$ squares.
Each image is thus divided into 256 \emph{patches}, squares of
$28\times28$ pixels, each with one 384-number \emph{patch vector}, and we
also record the mean RGB color of every patch.

Each reference photo comes with a photo box drawn around its object. The
photo's patches whose centers lie inside this box are its object patches;
averaging their patch vectors gives the photo's \emph{reference vector}
$\bar o_i$, and averaging their colors gives its \emph{reference color}.
The rest of the photo is ignored. No box is used on the preview: all 256
patches of the preview are compared with the photo.

For patch $q$ of the preview, with patch vector $o_q$, and reference photo
$i$, the head measures four things:
\begin{itemize}
\item $\kappa_{iq}=\cos(o_q,\bar o_i)$, how similar the patch is to the
photo's object;
\item $\kappa^U_{iq}=\cos(U\hat o_q,U\hat{\bar o}_i)$, the same similarity
after both vectors are scaled to length one, $\hat o=o/\norm{o}$, and
mapped to 32 numbers by the learned $32\times384$ matrix $U$;
\item $\Delta^{\rm rgb}_{iq}\in\R^3$, the patch's mean color minus the
photo's reference color;
\item $\mathbb 1_{iq}$, which is 1 when both vectors are nonzero and the
photo's box contains at least one patch center, and 0 otherwise; a cosine
that is then undefined is stored as zero.
\end{itemize}
These measurements are the inputs of the two small networks
$\mathrm{MLP}_{\rm cat}$ and $\mathrm{MLP}_{\rm app}$:
\begin{align}
 f^{\rm cat}_{iq}&=[\kappa_{iq},\kappa^U_{iq},\mathbb 1_{iq}], \label{eq:matching-cat}\\
 f^{\rm app}_{iq}&=[\kappa_{iq},\kappa^U_{iq},|\Delta^{\rm rgb}_{iq,1}|,
 |\Delta^{\rm rgb}_{iq,2}|,|\Delta^{\rm rgb}_{iq,3}|,\nonumber\\
 &\qquad\tfrac13\norm{\Delta^{\rm rgb}_{iq}}^2,\mathbb 1_{iq}].
 \label{eq:matching-features}
\end{align}
The category logit $\ell_{iq}$ says whether patch $q$ shows an object of
photo $i$'s kind, and the appearance logit $a^{\rm app}_{iq}$ whether it
looks like the photographed object itself:
\begin{align}
 \ell_{iq}&=12\tanh\!\left(
 \frac{\splitfrac{4\kappa_{iq}+0.5(\kappa^U_{iq}-\kappa_{iq})}{{}+\mathrm{MLP}_{\rm cat}(f^{\rm cat}_{iq})}}{12}
 \right),\\
 a^{\rm app}_{iq}&=12\tanh\!\left(
 \frac{\splitfrac{4\kappa_{iq}+0.5(\kappa^U_{iq}-\kappa_{iq})}{{}+\mathrm{MLP}_{\rm app}(f^{\rm app}_{iq})}}{12}
 \right).
 \label{eq:matching-logits}
\end{align}
Both logits start from the same fixed value
$4\kappa_{iq}+0.5(\kappa^U_{iq}-\kappa_{iq})$, to which a small network adds a
learned correction; only the appearance network sees the color difference.
The fixed value equals $3.5\kappa_{iq}+0.5\kappa^U_{iq}$: it is mostly the
DINOv2 similarity, with one eighth of the weight on the learned similarity
$\kappa^U_{iq}$, and it rises from $-4$ when both cosines are $-1$ to $4$, a
probability of about 0.98, when both are 1, so the head already works as a
similarity detector before training, and the two networks, whose outputs
start near zero, only have to learn what this similarity misses.
The outer $12\tanh(\cdot/12)$ keeps every logit between $-12$ and $12$. Here
$a^{\rm app}_{iq}$ is a logit, not the controller weight $a_{i,k}$. The
score then follows Equation~\eqref{eq:score-main}, which is written out
again as Equation~\eqref{eq:readout-exact}.

\paragraph{Training targets.}
The head is trained on nine labelled images: the five generated images
and the four reference photos. For training image $n$, photo $i$ and patch $q$ there
are three targets:
\begin{itemize}
\item the \emph{category target} $Y_{niq}$, which is 1 if the center of
patch $q$ lies inside a box drawn around an object of photo $i$'s category
in image $n$, and 0 otherwise;
\item the \emph{identity target} $Y^{\rm id}_{ni}$, which is 1 if image $n$
shows the photographed object itself, and 0 if the object is absent or
only of the same category, such as a backpack of another color;
\item the \emph{appearance target} $Y_{niq}Y^{\rm id}_{ni}$, which is 1
only on the patches of the photographed object.
\end{itemize}
When a reference photo serves as the training image, the box around its
object gives its category targets and its identity target is 1, while the
other photos have targets 0. The category logits therefore learn where
objects of the photo's kind are, and the appearance logits learn which of
them is the photographed one. The targets are used only in training and never
enter the controller.

\paragraph{Training loss.}
For training image $n$ and photo $i$, the head gives the 256 category
logits $\ell_{niq}$ and appearance logits $a^{\rm app}_{niq}$ of
Equation~\eqref{eq:matching-logits} and the score $s_{ni}$ of
Equation~\eqref{eq:readout-exact}, now with the image index $n$. We write
$\ell_{ni}$, $a^{\rm app}_{ni}$ and $Y_{ni}$ for the vectors of the 256
patch values. A logit $u$ with target $y$ is trained with the binary
cross-entropy $y\operatorname{softplus}(-u)+(1-y)\operatorname{softplus}(u)$,
where $\operatorname{softplus}(x)=\log(1+e^x)$; here
$\operatorname{softplus}(-u)=-\log\operatorname{sigmoid}(u)$ is the loss of
a positive patch (target 1) and
$\operatorname{softplus}(u)=-\log(1-\operatorname{sigmoid}(u))$ that of a
negative patch (target 0). Positive and negative patches can differ greatly in
number, so a plain average over patches would be dominated by the larger
group. For the logits $u=(u_1,\ldots,u_{256})$ and targets
$y=(y_1,\ldots,y_{256})$ of one image and one photo, the mean losses of the
positive and of the negative patches are
\begin{align}
 \mathcal L_+(u,y)&=\frac{\sum_qy_q\operatorname{softplus}(-u_q)}{\sum_qy_q},\\
 \mathcal L_-(u,y)&=\frac{\sum_q(1-y_q)\operatorname{softplus}(u_q)}{\sum_q(1-y_q)},
\end{align}
and the \emph{balanced patch loss} gives the two groups equal weight:
\begin{equation}
 \mathcal L_{\rm bal}(u,y)=\tfrac12\bigl[\mathcal L_+(u,y)+\mathcal L_-(u,y)\bigr].
 \label{eq:matching-balanced-loss}
\end{equation}
If one group is empty, for example when photo $i$'s object is absent from
image $n$, $\mathcal L_{\rm bal}$ is the mean loss of the other group.

The loss of training image $n$ averages three terms over the four photos:
\begin{multline}
 \mathcal L_{\rm match}(n)=\frac14\sum_{i=1}^{4}\Bigl[
 \mathcal L_{\rm bal}\bigl(\ell_{ni},Y_{ni}\bigr)\\
 +\mathcal L_{\rm bal}\bigl(a^{\rm app}_{ni},Y_{ni}Y^{\rm id}_{ni}\bigr)\\
 +\operatorname{BCE}\bigl(s_{ni},Y^{\rm id}_{ni}\bigr)\Bigr],
 \label{eq:matching-loss}
\end{multline}
where $\operatorname{BCE}(s,y)=-y\log s-(1-y)\log(1-s)$. The first term
trains the category logits to be high on the patches of objects of photo
$i$'s kind and low elsewhere. The second trains the appearance logits to
be high only on the patches of the photographed object. The third trains
the score $s_{ni}$ to be near 1 when the photographed object is in the
image and near 0 otherwise; the score combines both kinds of logit
(Equation~\eqref{eq:readout-exact}), so this term trains the whole head. Each Adam
update uses one training image, cycling through the nine, with learning
rate $10^{-3}$ and gradients clipped to norm one. The loss updates the
projection $U$ and the two small networks, while DINOv2 and the generator
stay frozen.

\subsection{Study I: imitation and the order of training}
\label{app:initialization}
Three parts are learned: the matching head, the graph policy and the
response model. The matching head measures how much a preview resembles
each photo, the policy proposes field weights, and the response model
predicts how the score changes, from the current measurements and the
applied weights. They have different targets and are trained separately
(Table~\ref{tab:training-stages}). First the matching head is trained and
frozen, and the policy is initialized by imitation. The policy then runs
in real sampling runs with its corrections applied, and its inputs,
applied weights and match scores are recorded. Response fitting
and policy improvement alternate on this fixed record: the first predicts
the recorded score changes, and the second predicts score changes for the
policy's own proposed weights, using simulated scores. Study II does not
use these training stages; its weights follow the fixed rule of
Section~\ref{sec:single}.

\begin{table*}[htbp]\centering\small
\begin{tabularx}{\linewidth}{p{.20\linewidth}XX}
\toprule
Stage & Data and target & Parameters updated\\
\midrule
Train the matching head & Nine labelled images: boxes around the objects
and identity targets; Equation~\eqref{eq:matching-loss} & Projection $U$ and the two
small networks\\
Initialize the policy & Recorded inputs and proposed weights;
Equation~\eqref{eq:imitation-loss} & Graph policy, including its memory cell\\
Record trajectories & Apply corrections and measure the next preview &
None; inputs and applied weights are saved\\
Fit the response model & Recorded applied weights and score changes &
Response model only\\
Improve the policy & Score changes predicted for the policy's proposed
weights; Equation~\eqref{eq:loss} & Graph policy only\\
Generate an image & Measure real previews and apply bounded corrections &
None; the response model is not loaded\\
\bottomrule
\end{tabularx}
\caption{Training and use of the Study I controller. The matching head and
the initial policy are prepared before the trajectories are recorded.
Response fitting and policy improvement then alternate on the recorded
data without generating new images. The generator and DINOv2 stay frozen
throughout.}
\label{tab:training-stages}
\end{table*}

\paragraph{Imitation.}
The initialization uses three demonstration trajectories of 50 steps from
two noise seeds. Their weights were sampled from an earlier controller, not assigned by an annotator.
For the add photo at $\sigma_k\ge0.5$, its starting rule weighted the first field by the ratio
of the second field's norm to the first's (zero for a zero first field).
It combined this bounded rule with a recurrent correction, added Gaussian noise
(standard deviation 0.04) before the final tanh, and limited the joint proposal norm to four. A trajectory was selected when its final image was
labelled as containing all four objects with acceptable overall quality;
the other labels on the arrangement of the scene did not have to pass.
The selected trajectories provide sequences of weights to imitate, not a
loss on the final images. The two trajectories that share a noise seed
have weight $1/4$ each and the third has weight $1/2$, so both seeds carry
equal total weight.

Let $n$ index a demonstration, $w_n$ be its weight and $\mathcal A_n$ its
steps with at least one available field. At step $k$ the policy reads the
recorded node inputs, edges and time features, updates its recurrent memory, and
proposes a vector $c^\theta_{n,k}$ with $2N$ entries, two weights per
photo, after its mask and joint norm limit. Here $N=4$ and $\theta$
denotes the policy parameters. The target $c^{\rm demo}_{n,k}$ is the
recorded bounded proposal, before the executor's remaining limits. The
loss is
\begin{equation}
\begin{gathered}
 \mathcal L_{\rm init}(\theta)=
 \sum_{n=1}^{3}\frac{w_n}{|\mathcal A_n|}
 \sum_{k\in\mathcal A_n}\frac{1}{2N}
 \norm{c^\theta_{n,k}-c^{\rm demo}_{n,k}}^2,\\
 (w_1,w_2,w_3)=(1/4,1/4,1/2).
\end{gathered}
 \label{eq:imitation-loss}
\end{equation}
Each step averages the error over all eight weights, and each trajectory
averages over its active steps. Imitation gives the policy a starting
rule, which the later training then adjusts.

The policy memory starts at zero for each trajectory and is updated at
all 50 steps, including inactive ones; gradients pass through this
sequence of updates, and the memory is reset only between trajectories.
The previous-weights input stays the recorded applied pair rather than the
new policy's prediction. The demonstrations contain no match
scores: their score, deficit and progress entries are zero, and so are
both validity flags. The image labels are used only to select
demonstrations, never as policy inputs.

The initialization used 120 Adam updates of this loss. The later
training run loads the resulting policy, records or reuses the
trajectories, and alternates response fitting with the policy loss of
Equation~\eqref{eq:loss}; its 4,000 updates come on top of the
initialization. The twelve trajectories were recorded with the
initialized policy. Four used its proposed weights unchanged, five added
independent Gaussian noise with standard deviation 0.5 to each weight,
and three multiplied all weights by 0.2, by 1.6, or alternately by 0.2
and 1.6 every eight steps. A changed proposal was scaled back to norm at
most four before the executor's limits. Eleven trajectories were used for
fitting, and one with added noise was held out. The final method uses no
reinforcement learning.

\subsection{Study I: response model and policy training}
\label{app:training}
The response model $R_\psi$ of Equation~\eqref{eq:response} has layers
$26\to64\to64\to1$ with SiLU activations, followed by $0.2\tanh$, so its
output lies in $[-0.2,0.2]$. Its input concatenates the 13 values
$\phi_{i,k}$ of photo $i$ with their mean $\overline\phi_{-i,k}$ over the
other photos, so each prediction also depends on the other photos'
measurements and weights. The weight history follows
\begin{equation}
 \mu_{i,k}=0.9\,\mu_{i,k-1}+(a_{i,k},b_{i,k}),\qquad \mu_{i,-1}=0.
 \label{eq:memory}
\end{equation}
This is a decaying sum, not an average: a constant weight of one makes it
approach ten. It is separate from the policy's memory of 64 values, and
no gradient flows through it.

\paragraph{Fitting.}
For every recorded step with an available field and measured scores at
that step and the next, the target is $s_{i,k+1}-s_{i,k}$ and
$(a_{i,k},b_{i,k})$ are the applied weights. The loss is the mean squared
error $\mathcal L_R$ of Appendix~\ref{app:learningmath}, and only $\psi$
is updated. The weight history $\mu$ is advanced at every recorded step.

\paragraph{Policy improvement.}
The policy runs along a recorded trajectory as described in
Section~\ref{sec:feedback}. At every step with $\sigma_k\ge0.5$ and an
available field, its proposed weights $c_{i,k}$ replace
$(a_{i,k},b_{i,k})$ in $\phi_{i,k}$ and in the weight history, and the
simulated score moves by the response model's prediction. In the
policy's input, the score becomes $\widetilde s_{i,k}$, the deficit
$\max(\tau_i-\widetilde s_{i,k},0)$, the progress
$\widetilde s_{i,k}-\widetilde s_{i,k-1}$, and both flags are 1 from the second step onward. At the first step,
the score flag is 1 only for a finite recorded score; the progress flag is 0. At every step, all other blocks keep their recorded values. The policy's
memory is updated at every recorded step. Equation~\eqref{eq:loss} is
minimized over the policy parameters only, with gradients through the
frozen response model, the simulated scores and the policy's memory. The
executor's limit on the correction is not simulated.

\paragraph{Optimization.}
Both stages use Adam with learning rate $10^{-3}$ and gradients clipped to
norm one, in two rounds of 1,000 response updates followed by 1,000
policy updates. Each update uses one recorded trajectory: response
updates cycle through the eleven training trajectories in order, and
policy updates use trajectory $7n \bmod 11$, where $n$ starts at zero and counts both response and policy updates across rounds. The policy starts from the imitation checkpoint, and the final
checkpoint is frozen for evaluation.

\subsection{The executors of Study I and Study II}
\label{app:execution}
In Study I, the two fields of every photo, each covering the
whole latent, are flattened into the columns of a matrix
$D\in\R^{294{,}912\times2N}$, and the matching entry of
the proposal is each field's weight. The executor first limits the
weight vector, then combines the fields with those weights, and then
limits the combined correction. The evaluated Study I configuration has no
semantic-preservation constraints. With the state, the remaining budget and
the mask fixed, the applied correction in exact arithmetic is
\begin{equation}
 T_D(c)=\Pi_{\rho_*}\!\left(D\Pi_{r_*}(c)\right),
 \label{eq:executor}
\end{equation}
where $c$ is the proposed weight vector and $\Pi_r(w)=w\min(1,r/\norm{w})$
(with $\Pi_r(0)=0$) scales a vector into the Euclidean ball of radius $r$. The radii
are $r_*=4-\mathrm{tol}(4)$ and
$\rho_*=\min\bigl(0.25\norm{J_k},\,B_k/|h_k|\bigr)-\mathrm{tol}(\cdot)$, where
$B_k$ is the remaining budget and the margin
$\mathrm{tol}(L)=8\bigl(10^{-8}+2\times10^{-6}\max(1,L)\bigr)$ is evaluated at
the corresponding limit $L$ (radii are clipped at zero). The applied
weights are the proposal multiplied by both scale factors.

In practice the executor combines the fields in float64, adds the
correction to the joint prediction and returns the velocity in the
sampler's storage type. It then subtracts the joint prediction
from the returned values to recover the correction that the sampler will
actually use, and before the sampler update compares it with the intended
correction, with
tolerance $10^{-8}+2\times10^{-6}\max(1,\norm{u},\norm{u_{\rm rec}})$,
where $u$ is the intended and $u_{\rm rec}$ the recovered correction. If
the check fails, the step applies no correction and the sampler receives
the unmodified joint prediction. Invalid inputs may instead stop the
run.

In the twenty-seed comparison the check never rejected a correction of
the learned graph controller, the MLP, RelDef or Hybrid. It rejected 90 of
the scalar controller's 1,000 steps (steps 26--31), all with very small
corrections. The last six steps of every image are inactive for all
controllers.

Study II uses a different executor. It clips each photo's weight to
$[-2,2]$, which leaves the weights of one used here unchanged, limits the
sum of the weighted fields with the common scale of
Equation~\eqref{eq:singlevelocity}, and adds the result to the prediction
without photos. Unlike Study I, it does not start from a joint prediction
or choose weights with the graph policy. The sum and the Euler update are computed in float32,
without the check of Study I. With rounding error $\eta_k$ in the returned
velocity, the bound becomes
$\norm{\widehat V_k-E_k}\le R_k+\norm{\eta_k}$.
\section{Proofs and their assumptions}
\label{app:proofs}
This appendix proves the mathematical results behind
Sections~\ref{sec:feedback}--\ref{sec:math}. All statements use exact
arithmetic; Appendix~\ref{app:rounding} adds floating-point rounding.
Table~\ref{tab:theory-map} lists each result, what it shows and where the
paper uses it.

\begin{table*}[htbp]\centering\small
\renewcommand{\arraystretch}{1.12}
\begin{tabularx}{\linewidth}{@{}>{\raggedright\arraybackslash}p{.22\linewidth}
 >{\raggedright\arraybackslash}X >{\raggedright\arraybackslash}p{.25\linewidth}@{}}
\toprule
Result & What it shows & Used for\\
\midrule
Prop.~\ref{prop:remainder}: joint remainder &
 Study I's velocity is $E+\sum_i(\gamma+a_i+b_i)F_i+\gamma r_{\rm joint}$;
 the separate fields alone reproduce it only if $\gamma r_{\rm joint}$
 lies in their span & The two studies use different directions
 (Section~\ref{sec:math})\\
Prop.~\ref{prop:executor}: executor stability &
 The correction is $\norm{D}_{\rm op}$-Lipschitz in the proposed weights
 and is the nearest allowed correction & Study I: Equation~\eqref{eq:lipschitz}\\
Prop.~\ref{prop:routing}: spatial routing &
 Each object core receives only its own photo's field, the background
 receives every field, and $\norm{\alpha_k\widetilde u_k}\le R_k$ &
 Study II: single-photo composition (Section~\ref{sec:single})\\
Prop.~\ref{prop:pathbound}: trajectory bound &
 Bounded corrections give a bounded final latent difference &
 Both studies: Equation~\eqref{eq:trajectory}\\
Prop.~\ref{prop:equivariance}: equivariance &
 Relabeling the photos relabels the policy's outputs &
 Study I: one network for any photo set (Section~\ref{sec:feedback})\\
Prop.~\ref{prop:mask-sensitivity}: mask sensitivity &
 The velocity of single-photo composition changes by at most the change
 in the fields plus the change in the masks times the other photos'
 fields & Study II: single-photo composition
 (Section~\ref{sec:single})\\
Prop.~\ref{prop:transport}: ordered transport &
 Each correction reaches the final latent through the Jacobians of the
 later steps &
 Both studies: Equations~\eqref{eq:trajectory}--\eqref{eq:endpoint-images}\\
Prop.~\ref{prop:restart}: restart &
 With flag rate $q$ and at most $R$ restarts, the kept run passes the
 check with probability $1-q^{R+1}$, at an expected cost of
 $1+c\sum_{j=1}^{R}q^{j}$ runs &
 Study I: the restart (Section~\ref{sec:restart})\\
\bottomrule
\end{tabularx}
\caption{The results of this appendix and where the paper uses them.}
\label{tab:theory-map}
\end{table*}

\subsection{Study I: joint remainder and available directions}
\label{app:remainder}
In this subsection the latent, sampling step and common prompt are fixed,
and $E$, $Q_i$ and $J$ are the predictions without photos, with photo $i$
alone and with all photos (Section~\ref{sec:feedback}).

\begin{proposition}[Joint remainder]\label{prop:remainder}
Let $F_i=Q_i-E$, $r_{\rm joint}=J-E-\sum_iF_i$ and $\gamma=1-\sum_ib_i$.
The velocity of Equation~\eqref{eq:learned} is
\[
 V^{\rm feedback}=E+\sum_i(\gamma+a_i+b_i)F_i+\gamma r_{\rm joint},
\]
which is Equation~\eqref{eq:bridge}. It can be written as
$E+\sum_iw_iF_i$ for some real weights $w_i$ if and only if
$\gamma r_{\rm joint}\in\operatorname{span}\{F_1,\ldots,F_N\}$.
\end{proposition}
\begin{proof}
Collecting the coefficient of each prediction in
Equation~\eqref{eq:learned} gives
\[
 V^{\rm feedback}=\gamma J+\sum_i(a_i+b_i)Q_i-\Bigl(\sum_ia_i\Bigr)E.
\]
Substitute $Q_i=E+F_i$ and $J=E+\sum_iF_i+r_{\rm joint}$. The coefficient
of $E$ becomes $\gamma+\sum_i(a_i+b_i)-\sum_ia_i=1$, the coefficient of
$F_i$ becomes $\gamma+a_i+b_i$, and $\gamma r_{\rm joint}$ remains.
If $\gamma r_{\rm joint}=\sum_i\lambda_iF_i$, the weights
$w_i=\gamma+a_i+b_i+\lambda_i$ reproduce $V^{\rm feedback}$. Conversely, if
$V^{\rm feedback}=E+\sum_iw_iF_i$, then
$\gamma r_{\rm joint}=\sum_i(w_i-\gamma-a_i-b_i)F_i$.
\end{proof}

Two consequences are used below. First, the coefficients of $J$, $Q_i$
and $E$ sum to one but can be negative, so $V^{\rm feedback}$ is an
affine combination of predictions rather than an average. Second, with
$G=J-E$, the $2N$ action fields $Q_i-E=F_i$ and $Q_i-J=F_i-G$ lie in the
span of the $N+1$ vectors $F_1,\ldots,F_N,G$, so the matrix $D$ whose
columns are these fields has rank at most $N+1$. Replacing every
$(a_i,b_i)$ by $(a_i+\lambda_i,\,b_i-\lambda_i)$ with $\sum_i\lambda_i=0$ changes the
correction by $\sum_i\lambda_iG=0$. These replacements form an
$(N-1)$-dimensional space of weight changes, so different weight traces
can describe the same sequence of corrections.

\subsection{Study I: stability of the executor}
\label{app:executor-stability}
In exact arithmetic the executor maps a proposal $c\in\R^{2N}$ to
$T_D(c)=\Pi_{\rho_*}\bigl(D\,\Pi_{r_*}(c)\bigr)$
(Equation~\eqref{eq:executor}), where $D$ is the action matrix of
Appendix~\ref{app:remainder}, $\Pi_r(w)=w\min(1,r/\norm{w})$ with
$\Pi_r(0)=0$, and $r_*,\rho_*\ge0$ are the weight and correction
limits of Appendix~\ref{app:execution}, fixed within the step.

\begin{proposition}[Executor stability]\label{prop:executor}
For any two weight vectors $c$ and $\bar c$,
\[
 \norm{T_D(c)-T_D(\bar c)}\le\norm{D}_{\rm op}\norm{c-\bar c},
\]
where $\norm{D}_{\rm op}=\max_{\norm{v}=1}\norm{Dv}$, which is
Equation~\eqref{eq:lipschitz}. Moreover, $T_D(c)$ is the unique
closest point to $D\Pi_{r_*}(c)$ among corrections of norm at most
$\rho_*$, and $T_D(c)=D\bigl(\theta\,\Pi_{r_*}(c)\bigr)$ for some
$\theta\in[0,1]$: it lies in the span of the action fields, and its
applied weights have norm at most $r_*$.
\end{proposition}
\begin{proof}
Let $\norm{w'}\le r$. If $\norm{w}\le r$, then $\Pi_r(w)=w$ is the
only point at distance zero from $w$. If $\norm{w}>r$, then
$\norm{w-w'}\ge\norm{w}-\norm{w'}\ge\norm{w}-r=\norm{w-\Pi_r(w)}$,
with equality only if $w'$ is a nonnegative multiple of $w$ with norm
$r$, that is, $w'=\Pi_r(w)$. Hence $\Pi_r$ is the Euclidean
projection onto the closed ball of radius $r$, a closed convex set, and
such projections do not increase distances
\citep[Section~3.1]{ryuboyd}. Therefore
\begin{align*}
 \norm{T_D(c)-T_D(\bar c)}
 &\le\norm{D\Pi_{r_*}(c)-D\Pi_{r_*}(\bar c)}\\
 &\le\norm{D}_{\rm op}\norm{\Pi_{r_*}(c)-\Pi_{r_*}(\bar c)}\\
 &\le\norm{D}_{\rm op}\norm{c-\bar c}.
\end{align*}
Finally, $\Pi_{\rho_*}$ multiplies its input by a factor
$\theta\in[0,1]$.
\end{proof}

\paragraph{Which part of a proposal survives both limits.}
Both limits only rescale, so $T_D(c)=D(\lambda c)$ with
\[
 \lambda=\min\Bigl(1,\ \frac{r_*}{\norm{c}},\ \frac{\rho_*}{\norm{Dc}}\Bigr),
\]
where a term with a zero denominator is omitted and $\lambda=0$ if
$c=0$. Indeed, if $Dc=0$ or $r_*=0$, both $T_D(c)$ and $D(\lambda c)$ are zero; otherwise, with $\lambda_1=\min(1,r_*/\norm{c})$, the second limit gives the
total factor
$\lambda_1\min\bigl(1,\rho_*/(\lambda_1\norm{Dc})\bigr)=\min(\lambda_1,\rho_*/\norm{Dc})$. The
applied weights are $\lambda c$: the direction of the proposal is kept
and only its length is reduced. Because $\norm{Dc}^2=c^\top D^\top Dc$
(Appendix~\ref{app:geometry}), the correction limit depends on how the
fields combine, not only on $\norm{c}$.

\paragraph{Budget and untouched directions.}
The executor keeps $|h_k|\norm{u_k}\le B_k$ and sets
$B_{k+1}=B_k-|h_k|\norm{u_k}$, so
$\sum_k|h_k|\norm{u_k}=B_0-B_K\le B_0$: the total direct displacement of
the latent is at most the initial budget. Since every correction lies in
the span of the action fields, it leaves unchanged any latent direction
$n$ orthogonal to all of them: if $D^\top n=0$, then
$n^\top[z+h(J+T_D(c))]=n^\top[z+hJ]$.

\detailfigure{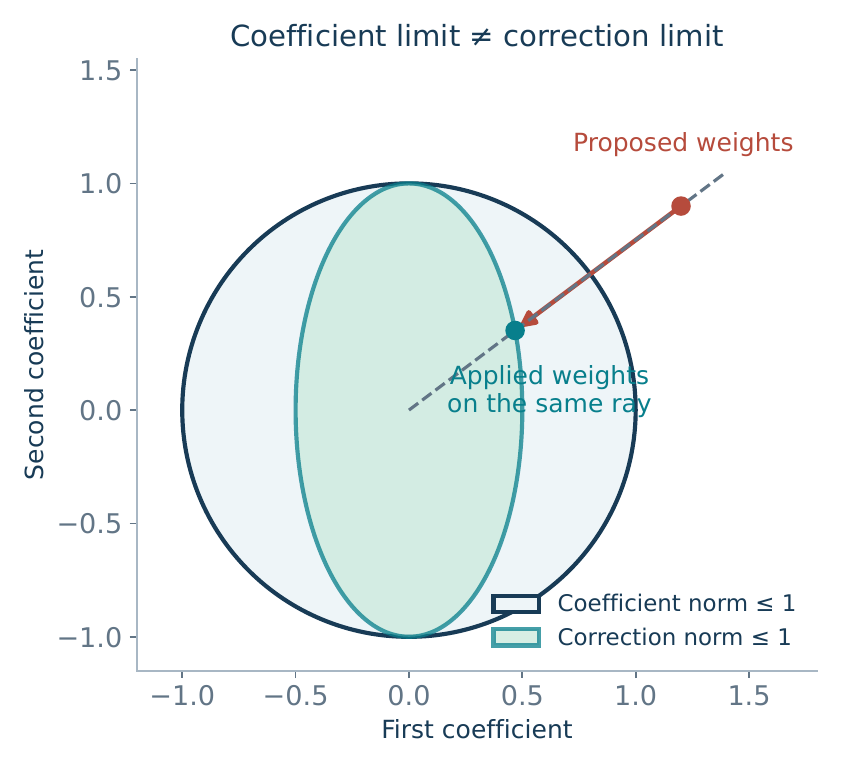}{.94}{Separate weight and
correction limits. The first limits the policy's numerical weights; the
second limits their combined correction after the fields interact. In
weight coordinates, the circle bounds the weights and the ellipse bounds
the correction in this illustration.}{fig:executor-geometry}

\subsection{Study II: spatial assignment and the norm floor}
For Study II, $F_i$ is photo $i$'s field (Equation~\eqref{eq:singlefield}), $M_i$ its box mask,
$M_0=1-\sum_jM_j$ the shared background weight, $F^M_i=(M_i+M_0)F_i$ its
weighted field (Equation~\eqref{eq:routing}) and $\widetilde u_k=\sum_iF^M_i$.

\begin{proposition}[Spatial routing and norm bound]\label{prop:routing}
At a token in the core of box $j$, where $M_j=1$, we have $F^M_j=F_j$ and
$F^M_i=0$ for $i\ne j$; at a token outside all boxes, $F^M_i=F_i$ for every
$i$. The applied correction of Equation~\eqref{eq:singlevelocity}
satisfies $\norm{\alpha_k\widetilde u_k}\le R_k$.
\end{proposition}
\begin{proof}
The boxes are disjoint, so in the core of box $j$ all other masks are
zero and $M_0=0$: the multiplier $M_i+M_0$ is one for $i=j$ and zero
otherwise. Outside all boxes every $M_i=0$ and $M_0=1$. For the norm: if
$\alpha_k=1$, then $R_k\ge\max(\norm{\widetilde u_k},\epsilon)\ge\norm{\widetilde u_k}$;
if $\alpha_k<1$, then
$\norm{\alpha_k\widetilde u_k}=R_k\norm{\widetilde u_k}/\max(\norm{\widetilde u_k},\epsilon)\le R_k$.
\end{proof}

\begin{figure*}[htbp]\centering
\includegraphics{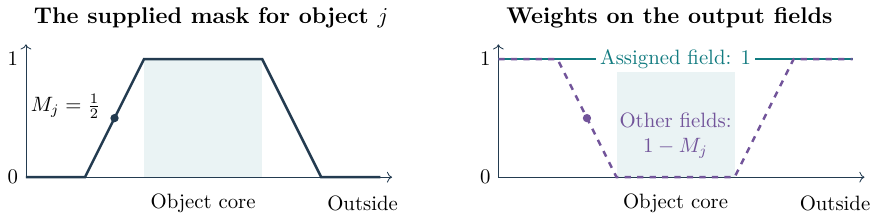}
\caption{Output-field weights at a soft mask boundary in Study II. This schematic slice crosses
one object region while all other masks are zero. The assigned field retains weight
one across this slice; the other fields fade out toward its core and return
in the shared surroundings. The actual grid has half-valued edge tokens.
The common norm scale is applied afterward to all fields.}
\label{fig:soft-boundary}
\end{figure*}

\paragraph{Soft boundaries.}
Where only box $j$ has a nonzero mask value $M_j(x)$, the background
weight is $M_0(x)=1-M_j(x)$, so photo $j$'s field keeps weight
$M_j+M_0=1$ and every other field receives $1-M_j(x)$. A half-valued boundary
token therefore keeps the assigned field in full and admits half of each
other field (Figure~\ref{fig:soft-boundary}). Equivalently,
\[
 \widetilde u(x)=\underbrace{\sum_iM_i(x)F_i(x)}_{\text{own-box contributions}}
       +\underbrace{M_0(x)\sum_iF_i(x)}_{\text{shared-scene contribution}}.
\]
The attention mask, in contrast, depends only on whether a mask
value is positive, so it changes in steps when a box moves.

\subsection{Both studies: how local corrections change a whole trajectory}
\label{app:trajectory}
Let $y_k$ be the native latents and $z_k$ the controlled latents from the
same initial noise, $\Delta z_k=z_k-y_k$, and $J_k(\cdot)$ the joint
prediction at step $k$ as a function of the latent. If the controlled run
uses $J_k(z_k)+u_k$, subtracting the two Euler updates gives
Equation~\eqref{eq:trajectory},
$\Delta z_{k+1}=\Delta z_k+h_k[J_k(z_k)-J_k(y_k)]+h_ku_k$. For single-photo
composition, $u_k$ is its velocity minus $J_k(z_k)$.

\begin{proposition}[Trajectory bound]\label{prop:pathbound}
If $\norm{J_k(z_k)-J_k(y_k)}\le L_k\norm{\Delta z_k}$ at every step and $\Delta z_0=0$,
then
\begin{equation}
 \norm{\Delta z_K}\le\sum_{j=0}^{K-1}|h_j|\norm{u_j}
           \prod_{\ell=j+1}^{K-1}(1+|h_\ell|L_\ell).
 \label{eq:pathbound}
\end{equation}
\end{proposition}
\begin{proof}
The triangle inequality gives
$\norm{\Delta z_{k+1}}\le(1+|h_k|L_k)\norm{\Delta z_k}+|h_k|\norm{u_k}$. If the bound
holds with $K$ replaced by $k$, multiplying it by $1+|h_k|L_k$ extends
every product to $\ell=k$, and $|h_k|\norm{u_k}$ is the new term $j=k$
with an empty product. Induction from $\Delta z_0=0$ completes the proof.
\end{proof}
The products show how later steps can amplify an early correction;
Proposition~\ref{prop:transport} gives the exact expression.

\subsection{Study I: action geometry of weights and corrections}
\label{app:geometry}
Appendix~\ref{app:remainder} showed that different weights can give the
same correction. Here the state is fixed and the step index omitted. With
$G=J-E$, $w_i=a_i+b_i$ and
$b_{\rm tot}=\sum_ib_i$, the combined field before the limits is
\[
 \widetilde u=Dc=\sum_iw_iF_i-b_{\rm tot}G.
\]

\paragraph{Correction norm and field interaction.}
With $D_j$ the $j$th column of $D$,
\begin{equation}
\begin{split}
 \norm{\widetilde u}^2&=c^\top D^\top Dc\\
 &=\sum_jc_j^2\norm{D_j}^2+2\sum_{j<j'}c_jc_{j'}\,D_j^\top D_{j'}.
\end{split}
 \label{eq:gram-energy}
\end{equation}
The cross terms record how weighted fields reinforce or cancel: two unit
fields with weights one give $\norm{\widetilde u}^2=2+2\cos\vartheta$, where $\vartheta$ is their angle; this is 4 for
aligned, 2 for orthogonal and 0 for opposite fields. Equal weight norms
can therefore give different correction norms, which is why the executor
limits both (Appendix~\ref{app:executor-stability}). The matrix $D^\top D$
is positive semidefinite and, for $N>1$, singular by
Appendix~\ref{app:remainder}. The graph policy receives the cosine
similarities between photos' fields as edge inputs
(Equation~\eqref{eq:edge}).

\subsection{Study I: permutation equivariance and recurrent memory of the graph policy}
\label{app:graphproof}
\begin{proposition}[Equivariance under relabeling]\label{prop:equivariance}
Relabel the photos by a permutation $\pi$, moving each photo's node input,
memory, availability mask and action fields together and permuting both
indices of the edge values. Then the policy's outputs are relabeled in the
same way, $c'_i=c_{\pi(i)}$, and the correction
$\sum_i\bigl(a_id^{(1)}_i+b_id^{(2)}_i\bigr)$ is unchanged.
\end{proposition}
\begin{proof}
Primes denote relabeled quantities: row $i$ of every node quantity is old
row $\pi(i)$, and $g'_{ij}=g_{\pi(i)\pi(j)}$. The encoder acts row by
row, so $e'_i=e_{\pi(i)}$, and Equation~\eqref{eq:message} gives
$m'_{j\to i}=m_{\pi(j)\to\pi(i)}$. As $j$ runs over $j\ne i$, $\pi(j)$
runs over the old nodes other than $\pi(i)$, so
$\overline m'_i=\overline m_{\pi(i)}$ (both are zero when $N=1$). Since
$N$ is unchanged and each memory moves with its photo,
$H'_i=H_{\pi(i)}$, and the row-wise head and mask give
$\widetilde c'_i=\widetilde c_{\pi(i)}$. The joint scaling depends only on
$\norm{\widetilde c}$, which is unchanged, so $c'_i=c_{\pi(i)}$. Memory
starts at zero, so the argument repeats at every step when each new
observation is relabeled the same way. The correction is the same sum in
a different order.
\end{proof}
Adding or removing a photo uses the same shared network: it changes the
number of nodes, the message averages, the joint scaling and the fields,
all of which are inputs.

\paragraph{The recurrent memory.}
For one node, let $o\in\R^{129}$ be its GRU input
(Equation~\eqref{eq:memory-update}) and $H$ its previous memory. The
gated recurrent unit computes
\begin{align}
 \lambda_{\rm reset}&=\operatorname{sigmoid}(W^o_{\rm reset}o+\beta^o_{\rm reset}\nonumber\\
 &\qquad+W^H_{\rm reset}H+\beta^H_{\rm reset}),\\
 \lambda_{\rm keep}&=\operatorname{sigmoid}(W^o_{\rm keep}o+\beta^o_{\rm keep}\nonumber\\
 &\qquad+W^H_{\rm keep}H+\beta^H_{\rm keep}),\\
 H^{\rm cand}&=\tanh\bigl(W^o_{\rm cand}o+\beta^o_{\rm cand}\nonumber\\
 &\qquad+\lambda_{\rm reset}\odot(W^H_{\rm cand}H+\beta^H_{\rm cand})\bigr),\\
 H^+&=(1-\lambda_{\rm keep})\odot H^{\rm cand}+\lambda_{\rm keep}\odot H,
 \label{eq:gru-expanded}
\end{align}
with learned weight matrices $W$ and bias vectors $\beta$ and the
coordinatewise product $\odot$: $\lambda_{\rm reset}$ is the reset gate,
$\lambda_{\rm keep}$ the share of old memory kept and $H^{\rm cand}$ the
candidate memory. This is the PyTorch GRUCell convention \citep{gru}, in
which the reset gate multiplies $W^H_{\rm cand}H+\beta^H_{\rm cand}$. Each
coordinate of $H^+$ is a convex combination of the corresponding
coordinates of $H^{\rm cand}\in[-1,1]^{64}$ and $H$, so memory that starts
at zero stays in $[-1,1]^{64}$ and $\norm{H}\le8$.

\subsection{Study I: the match score}
\label{app:readout}
For photo $i$ and patch $q$ of the preview, the matching head returns the logits
$\ell_{iq}$ and $a^{\rm app}_{iq}$ (Appendix~\ref{app:readout-training}).
With $P_{iq}=\operatorname{sigmoid}(\ell_{iq})$ and
$A_{iq}=\operatorname{sigmoid}(a^{\rm app}_{iq})$, the score of
Equation~\eqref{eq:score-main} is, dropping the step index $k$,
\begin{equation}
\begin{gathered}
 s_i=\bar P_i\,\bar A_i,\\
 \bar P_i=\sum_q\operatorname{softmax}_q(\ell_{iq}/0.2)\,P_{iq},\\
 \bar A_i=\sum_q\frac{P_{iq}^2}{\sum_{q'}P_{iq'}^2}\,A_{iq}.
\end{gathered}
 \label{eq:readout-exact}
\end{equation}
Both the category presence $\bar P_i$ and the appearance match $\bar A_i$
are weighted means of values in $[0,1]$, with nonnegative weights that
sum to one, so $s_i\in[0,1]$. A photo whose box contains no patch center,
or $\sum_{q'}P_{iq'}^2=0$, gives $s_i=0$.

\paragraph{Why the policy receives measured scores.}
A field $\sigma w$ with a fixed $w\ne0$ shrinks as the noise level falls
even if the object never appears, so the size of a field cannot show
whether an object is forming. The progress
$\Delta s_{i,k}=s_{i,k}-s_{i,k-1}$ can.

\subsection{Study I: training derivatives and the response model}
\label{app:learningmath}
The response model and the policy have separate parameters. Response
fitting changes the response model to predict recorded score changes from
recorded applied weights. Policy training holds it fixed and
differentiates the policy loss through its inputs.

\paragraph{Response loss.}
Let $\mathcal K$ contain the recorded step pairs with at least one valid
target and $\mathcal I_k$ the photos with a valid target in pair $k$. Then
\begin{multline*}
 \mathcal L_R=\frac1{|\mathcal K|}\sum_{k\in\mathcal K}
 \frac1{|\mathcal I_k|}\sum_{i\in\mathcal I_k}
 \bigl[R_\psi(\phi_{i,k},\overline\phi_{-i,k})\\
 -(s_{i,k+1}-s_{i,k})\bigr]^2,
\end{multline*}
so every step pair has the same weight. Since $R_\psi$ takes values in
$[-0.2,0.2]$, a recorded change $s_{i,k+1}-s_{i,k}$ outside that interval
contributes a squared error of at least $(|s_{i,k+1}-s_{i,k}|-0.2)^2$.

\paragraph{Weight history.}
Besides the policy's GRU memory, the response model receives the
decaying sum
\begin{gather*}
 \mu^{[n]}=0.9\,\mu^{[n-1]}+c^{[n]}
       =\sum_{n'=0}^{n}0.9^{\,n-n'}c^{[n']},\\
 \mu^{[-1]}=0,
\end{gather*}
where $n$ counts the updates of the history and $c^{[n]}$ are the applied weights during fitting, added at every
recorded step, and the proposed weights during policy training, added at
active steps only. The added weights are detached from automatic
differentiation, so gradients reach earlier proposals through the policy
memory and the simulated scores rather than through $\mu$.

\paragraph{Gradient of one loss term.}
While the simulated next score of a photo is below its target and
unclipped, its deficit in Equation~\eqref{eq:loss} together with the
step's penalty is $\tau-\widetilde s-R_\psi(c)+0.05\norm{c}^2$ as a function of
the proposal $c$, where $R_\psi(c)$ is the predicted score change. The gradient
is $-\nabla_cR_\psi(c)+0.1c$, so a descent step, which moves against the gradient,
follows $\nabla_cR_\psi(c)$ to raise the predicted score change and $-0.1c$ to shrink the
weights. Along a trajectory the gradient also passes through the earlier
simulated scores, the messages and the memory.

\subsection{Study II: attention mask, spatial weights and sensitivity}
For one scene-token query with attention scores $o_n$ (before the softmax) and added biases
$\beta_n$, the attention weight on key $n$ is
$\exp(o_n+\beta_n)/\sum_{n'}\exp(o_{n'}+\beta_{n'})$. A blocked photo key has
$\beta_n=-\infty$, so its numerator is zero, while the denominator stays
positive because the text and scene keys remain allowed. The weight is
therefore exactly zero; the photo can still reach that scene token
indirectly through the text tokens and later layers.

\paragraph{Subtraction with the same text.}
With the latent and step fixed, let $C_\varnothing(p)$ and $C_{\{i\}}(p)$
be the guided predictions without photos and with photo $i$ under text
$p$. Then
\begin{multline*}
 C_{\{i\}}(p_i)-C_\varnothing(p_0)
 =\underbrace{C_{\{i\}}(p_i)-C_\varnothing(p_i)}_{F_i:\ \text{effect of the photo}}\\
  +\underbrace{C_\varnothing(p_i)-C_\varnothing(p_0)}_{\text{effect of the text change}}.
\end{multline*}
Study II uses only the first term.

The next result compares two compositions with the same prediction $E$
without photos and the same limit on the sum, and separates changes in
the fields from changes in the masks.

\begin{proposition}[Mask and field sensitivity]\label{prop:mask-sensitivity}
Let $M,M'$ be two sets of nonnegative masks with pointwise sums at most
one, and $F,F'$ two sets of fields. With $w_i(M)=1-\sum_{j\ne i}M_j$, let
$\widetilde u=\sum_iw_i(M)F_i$ and $\widetilde u'=\sum_iw_i(M')F'_i$, and let $V,V'$ be the
corresponding velocities of Equation~\eqref{eq:singlevelocity}, with the
same $R$ and $\epsilon$. Then, with $\bar R=\max(R,\epsilon)$,
\begin{multline}
 \norm{V'-V}\le\frac{R}{\bar R}\Bigl[\sum_i\norm{F'_i-F_i}\\
 +\sum_j\norm{M'_j-M_j}_\infty\Bigl\Vert\sum_{i\ne j}F_i\Bigr\Vert\Bigr],
 \label{eq:mask-sensitivity}
\end{multline}
where field norms are Frobenius norms, $\norm{\cdot}_\infty$ is the
largest absolute value, and a mask multiplies every channel.
\end{proposition}
\begin{proof}
Since $w_i(M')-w_i(M)=-\sum_{j\ne i}(M'_j-M_j)$, adding and subtracting
$\sum_iw_i(M')F_i$ gives
\[
 \widetilde u'-\widetilde u=\sum_iw_i(M')(F'_i-F_i)-\sum_j(M'_j-M_j)\sum_{i\ne j}F_i.
\]
Because $0\le w_i(M')\le1$ and $\norm{MF}\le\norm{M}_\infty\norm{F}$ for a
mask $M$ and a field $F$, $\norm{\widetilde u'-\widetilde u}$ is at most the bracket. Checking
the cases $\norm{\widetilde u}\le\bar R$ and $\norm{\widetilde u}>\bar R$ shows that the
applied correction is $\alpha\widetilde u=(R/\bar R)\,\Pi_{\bar R}(\widetilde u)$. Since
$\Pi_{\bar R}$ does not increase distances
(Proposition~\ref{prop:executor}),
$\norm{V'-V}=\norm{\alpha'\widetilde u'-\alpha\widetilde u}\le(R/\bar R)\norm{\widetilde u'-\widetilde u}$.
\end{proof}
In practice $R=0.75\norm{E}$ is far above $\epsilon$, so the factor
$R/\bar R$ is one. Moving box $j$ changes how much of the other photos'
fields the shared background admits, hence the factor
$\sum_{i\ne j}F_i$; changing the attention mask changes the fields
themselves, which the first sum covers.

\subsection{Both studies: ordered propagation to the final latent and image}
\label{app:pathmath}
Proposition~\ref{prop:pathbound} bounds the latent difference; the
following identity gives it exactly. Assume $J_k$ is continuously
differentiable on the segment from $y_k$ to $z_k$ and let
\[
 A_k=\int_0^1\partial_zJ_k(y_k+\lambda\,\Delta z_k)\,d\lambda,\qquad\Phi_k=I+h_kA_k,
\]
the Jacobian of the joint prediction averaged over the segment, and the
resulting propagation matrix of one step. The fundamental theorem of
calculus applied to $\lambda\mapsto J_k(y_k+\lambda\Delta z_k)$ gives
$J_k(z_k)-J_k(y_k)=A_k\Delta z_k$ exactly, so Equation~\eqref{eq:trajectory}
becomes $\Delta z_{k+1}=\Phi_k\Delta z_k+h_ku_k$.

\begin{proposition}[Ordered transport of corrections]\label{prop:transport}
If $\Delta z_0=0$, then
\begin{equation}
\begin{gathered}
 \Delta z_n=\sum_{j=0}^{n-1}\Phi_{n,j}\,h_ju_j,\\
 \Phi_{n,j}=\Phi_{n-1}\Phi_{n-2}\cdots\Phi_{j+1},\quad\Phi_{n,n-1}=I.
\end{gathered}
 \label{eq:ordered-transport}
\end{equation}
\end{proposition}
\begin{proof}
For $n=1$, $\Delta z_1=h_0u_0$. If the formula holds at $n$, then
$\Delta z_{n+1}=\Phi_n\Delta z_n+h_nu_n=\sum_{j<n}\Phi_n\Phi_{n,j}h_ju_j+h_nu_n$, with
$\Phi_n\Phi_{n,j}=\Phi_{n+1,j}$ and $\Phi_{n+1,n}=I$.
\end{proof}
The correction made at step $j$ reaches step $n$ through the propagation
matrices of the later steps, applied in order; they generally do not
commute. If $\norm{A_k}_{\rm op}\le L_k$, then
$\norm{\Phi_k}_{\rm op}\le1+|h_k|L_k$, and bounding each product recovers
Proposition~\ref{prop:pathbound}. If the decoder is
$L_{\mathcal D}$-Lipschitz, the decoded images satisfy
$\norm{\mathcal D(z_K)-\mathcal D(y_K)}\le L_{\mathcal D}\norm{\Delta z_K}$.

\subsection{Both studies: floating-point arithmetic}
\label{app:rounding}
The backbone runs in bfloat16, the action fields are float32
differences, Study I combines them in float64 and returns the velocity in
float32, and the Euler update is computed in float32
(Appendices~\ref{app:architecture} and~\ref{app:execution}). Stored values
therefore differ from their exact counterparts by small rounding
residuals. These residuals enter the results above in three places.
\begin{enumerate}
\item \emph{Rank.} The stored action fields are rounded differences, so
$\widehat d^{(1)}_i-\widehat d^{(2)}_i=J-E+\epsilon_{i,1}-\epsilon_{i,2}$
with subtraction residuals $\epsilon_{i,1},\epsilon_{i,2}$. The rank
bound of Appendix~\ref{app:remainder} holds for the exact fields; a
numerical rank routine applied to the stored fields can return a larger
value.
\item \emph{Executor.} In Study I, step~4 of the executor accepts the
returned correction $\widehat u_k=V_k-J_k$ only if
$\norm{\widehat u_k-u_k}\le10^{-8}+2\times10^{-6}\max(1,\norm{u_k},\norm{\widehat u_k})$,
and otherwise returns $V_k=J_k$. An accepted correction therefore lies
within this tolerance, plus the rounding of steps 1--3, of the exact
output $T_D(c)$, and the bounds of Appendix~\ref{app:executor-stability}
hold up to that amount (twice that amount for
Equation~\eqref{eq:lipschitz}, which compares two corrections). A
rejected step returns no correction, so Equation~\eqref{eq:lipschitz}
does not extend across a switch between acceptance and rejection. For Study II, Appendix~\ref{app:execution}
gives the corresponding bound with the rounding of the returned
velocity.
\item \emph{Trajectory.} The sampler computes
$z_{k+1}=\mathrm{fl}_{32}\bigl(z_k+\mathrm{fl}_{32}(\widehat h_k\,V_k)\bigr)$
with $\widehat h_k=\mathrm{fl}_{32}(\sigma_{k+1}-\sigma_k)$ and returned
velocity $V_k$. Let $\eta_k$ be the stored next latent minus the exact
update $z_k+h_kV_k$. The difference $\eta^{\rm ctrl}_k-\eta^{\rm nat}_k$ between the
controlled and native runs adds to the right side of
Equation~\eqref{eq:trajectory}, and Proposition~\ref{prop:pathbound}
holds with $|h_j|\norm{u_j}$ replaced by
$\norm{h_j\widehat u_j+\eta^{\rm ctrl}_j-\eta^{\rm nat}_j}$.
\end{enumerate}
The stored images differ from the decoder outputs only by the decoder's
own rounding and pixel quantization.

\subsection{Study I: cost and reach of the restart}
\label{app:restart-math}
Consider one request under the rule of Section~\ref{sec:restart} with at
most $R$ restarts. Assume that the attempts start from independent noise,
that each attempt is flagged at step 20 with the same probability $q$, and
that a stopped attempt costs a share $c$ of a run.

\begin{proposition}[Restart]\label{prop:restart}
The kept run is unflagged with probability $1-q^{R+1}$, and the expected
cost of the request is
\[
 1+c\sum_{j=1}^{R}q^{j}\;\le\;1+cR
\]
runs.
\end{proposition}
\begin{proof}
The kept run is flagged only if all $R+1$ attempts are flagged, which has
probability $q^{R+1}$. The kept run costs one run: an unflagged attempt
runs to the end, and if every attempt is flagged, the kept one is resumed
from step 20. Every other attempt that is made is flagged and costs $c$.
Restart $j$ is made exactly when the first $j$ attempts are all flagged,
which has probability $q^{j}$, and each restart that is made adds one
stopped attempt. The expected number of stopped attempts is therefore
$\sum_{j=1}^{R}q^{j}$.
\end{proof}
With $R=2$, $c=0.4$ and the measured rate $q=17/46\approx0.37$
(Appendix~\ref{app:restart-requests}), the proposition gives 1.20 runs per
request and a kept run that is unflagged with probability 0.95. Every one of the 29 requests had an unflagged attempt. With 17 discarded
attempts stopped at step 20, the cost would be $(29+17\times0.4)/29
\approx1.23$ full runs per request. First runs and restarts were flagged at similar rates, 11 of 29
and 6 of 17, in line with the assumption of a common rate.

\section{Comparators, statistics and human evaluation}
\label{app:comparators}
\subsection{Study I: the other controllers}
\label{app:rival-rules}
All five controllers are given the same node inputs $f_{i,k}$, the same match
score and the same executor. Training data and initialization differ (Appendix~\ref{app:controller-comparisons}); at inference the rules below compute the proposed pair $w_{i,k}\in\R^2$ of photo $i$. With
$t_k=(k/K,\sigma_k,1-k/K)$ and $\mathrm{MLP}$ denoting fully connected
layers with SiLU between them,
\begin{align*}
 &\text{Scalar:}\\
 &\quad w_{i,k}=4\tanh\bigl(\mathrm{MLP}_{3\to16\to2}(t_k)\bigr)\\
 &\quad\text{(the same pair for every photo)},\\
 &\text{MLP:}\\
 &\quad w_{i,k}=4\tanh\bigl(\mathrm{MLP}_{4181\to128\to64\to2}[f_{i,k};t_k]\bigr),\\
 &\text{RelDef:}\\
 &\quad w_{i,k}=\bigl(4\operatorname{sign}(\tau_i-s_{i,k})\tanh(2\delta^{\rm rel}_{i,k}),\,0\bigr)\\
 &\quad\text{(no learned parameters; $\delta^{\rm rel}_{i,k}$ below)},\\
 &\text{Hybrid:}\\
 &\quad w_{i,k}=w^{\rm RelDef}_{i,k}\\
 &\qquad+4\tanh\bigl(\mathrm{MLP}'_{4181\to128\to64\to2}[f_{i,k};t_k]\bigr).
\end{align*}
None of them uses messages or memory. Each applies the same mask and
joint scaling as the graph controller,
\[
 c_k=\frac{w_k\odot\chi_k}{\max\bigl(1,\norm{w_k\odot\chi_k}/4\bigr)},
\]
where the norm runs over all $2N$ entries, and passes $c_k$ to the
executor of Section~\ref{sec:feedback}.

\paragraph{The relative-deficit rule as implemented.}
Dropping the step index $k$, for photo $i$ let $s_i$ be the match score
of the current preview, $\tau_i$ the target score and $\Delta s_i$ the
change since the previous measurement. Let $\nu_i\in\{0,1\}$ mark a valid score and
$\omega_i\in\{0,1\}$ a valid score change. Define
\begin{align*}
 \eta_i&=|s_i-\tau_i|,\\
 \bar\eta&=\frac1N\sum_j\eta_j,\\
 \overline{\Delta s}&=\frac{\sum_j\omega_j\Delta s_j}{\max(1,\sum_j\omega_j)},\\
 \lambda_i&=\omega_i(\overline{\Delta s}-\Delta s_i),\\
 \delta^{\rm rel}_i&=\nu_i[2\eta_i-\bar\eta+\lambda_i]_+,\\
 w_i&=\bigl(4\,\operatorname{sign}(\tau_i-s_i)\tanh(2\delta^{\rm rel}_i),\,0\bigr).
\end{align*}
Here $\eta_i$ is the distance from the target. The quantity
$\delta^{\rm rel}_i\ge0$ grows with this distance through
$2\eta_i-\bar\eta$, and $\lambda_i$ raises it further
when the photo's valid score change is below the average valid change.
The mean distance $\bar\eta$ includes all photos, even those with invalid
scores; only the mean change is restricted to valid changes. An invalid
score gives $\delta^{\rm rel}_i=0$. The sign asks for a positive weight below the target
and a negative weight above it, and gives zero weight at the target. The
constants were fixed before evaluation.

For example, take four valid scores $(0.4,0.9,0.9,0.9)$, all targets
equal to one and valid changes $(0.01,0.05,0.05,0.05)$. Then
$\bar\eta=0.225$ and $\overline{\Delta s}=0.04$. The first photo has
$\delta^{\rm rel}_1=1.2-0.225+0.03=1.005$, and every other photo has
$[0.2-0.225-0.01]_+=0$. The rule therefore puts a nonzero weight on
$Q_i-E$ only for the first photo, the one farthest from its target. The
joint scaling and the executor's limits are applied afterwards.

\subsection{Study I: minimum scores on all twenty seeds}
Each system produces one final image per seed. The matching head
scores
that image against each of the four photos, combining category presence
and appearance (Appendix~\ref{app:readout}), and the table reports the lowest of the four scores, so a low score for
one photo cannot be hidden by high scores for the others. ``Native'' is
joint conditioning without any correction, and ``Feedback'' adds the
learned graph controller's correction to the joint prediction.
\begin{table*}[htbp]\centering\small
\begin{tabular}{rrrrrrr}
\toprule
Seed & Native & Feedback & RelDef & Scalar & MLP & Hybrid\\
\midrule
75001 & 0.3754 & 0.7351 & 0.0098 & 0.3381 & 0.2879 & 0.0774\\
75002 & 0.8652 & 0.9290 & 0.9234 & 0.0088 & 0.9094 & 0.6604\\
75003 & 0.0143 & 0.0737 & 0.3892 & 0.0041 & 0.9520 & 0.9213\\
75004 & 0.9061 & 0.8770 & 0.9241 & 0.8411 & 0.8969 & 0.4780\\
75005 & 0.3294 & 0.1112 & 0.4475 & 0.1047 & 0.1135 & 0.3584\\
75006 & 0.5855 & 0.8823 & 0.6928 & 0.5733 & 0.7488 & 0.7636\\
75007 & 0.4197 & 0.8820 & 0.6682 & 0.2701 & 0.0052 & 0.0016\\
75008 & 0.8982 & 0.9526 & 0.9350 & 0.9504 & 0.9329 & 0.8607\\
75009 & 0.6422 & 0.5043 & 0.7205 & 0.4642 & 0.2479 & 0.4075\\
75010 & 0.9148 & 0.9346 & 0.9337 & 0.9229 & 0.9257 & 0.8765\\
75011 & 0.8438 & 0.9197 & 0.6642 & 0.7940 & 0.5824 & 0.1181\\
75012 & 0.0913 & 0.9245 & 0.8846 & 0.5979 & 0.2838 & 0.7116\\
75013 & 0.5150 & 0.8926 & 0.9406 & 0.0714 & 0.9119 & 0.9273\\
75014 & 0.4342 & 0.0247 & 0.6637 & 0.1072 & 0.5250 & 0.6415\\
75015 & 0.8226 & 0.9158 & 0.8170 & 0.9150 & 0.8885 & 0.9221\\
75016 & 0.0227 & 0.6647 & 0.1306 & 0.4868 & 0.5700 & 0.9206\\
75017 & 0.0151 & 0.8495 & 0.5295 & 0.0027 & 0.2810 & 0.8271\\
75018 & 0.0011 & 0.9151 & 0.0183 & 0.2215 & 0.0010 & 0.0017\\
75019 & 0.9317 & 0.9266 & 0.8240 & 0.9653 & 0.9608 & 0.9056\\
75020 & 0.5245 & 0.9466 & 0.9115 & 0.9290 & 0.7475 & 0.8345\\
\bottomrule
\end{tabular}
\caption{All twenty seeds and all six systems. Feedback is the learned
graph controller; RelDef, Scalar, MLP and Hybrid follow
Appendix~\ref{app:rival-rules}. Each number is the lowest of the four
match scores of the final image. The native and feedback images for
every seed are in Appendix~\ref{app:atlas-feedback}.}
\label{tab:all-fresh}
\end{table*}

The gains are concentrated on the objects that native conditioning most
often misses. Compared with native conditioning, feedback raises the mean
backpack score by 0.2154 and the mean
teapot score by 0.0588, while the robot ($-0.0103$) and the duck
($-0.0044$), which native conditioning already renders well (mean scores
0.966 and 0.958), stay essentially unchanged. The largest gain is on the
backpack, a photo with the role preserve.

\paragraph{How the main tests are computed.}
\label{app:tests}
For each seed, subtract the native image's minimum score from the
controller image's minimum score; a positive difference favors the
controller. For the sign test, drop exact zeros and count the $n_+$
positive differences among the $n$ nonzero ones. Under the null
hypothesis of symmetric signs, the one-sided tail is
$2^{-n}\sum_{n'=n_+}^n \binom{n}{n'}$. The comparison with native has
$n_+=15$, $n=20$, which gives 0.0206947.

For the signed-rank test, rank the absolute nonzero differences, with
average ranks for ties, and add the ranks of the positive differences to
get $W_+$. The main comparison has $W_+=173$ out of a total rank of 210.
The exact two-sided test counts the sign assignments whose rank sum is at
least as far from the center, 105, as the observed sum, which gives
0.00943565.

For the five comparisons with native conditioning, the two-sided
signed-rank $p$ values are 0.0094 (learned graph feedback), 0.0094
(RelDef), 0.216 (MLP), 0.498 (Hybrid) and 0.596 (scalar); Holm's
correction gives 0.047, 0.047, 0.649, 0.996 and 0.996. The 95\% interval
for the mean gain of learned graph feedback, 0.08 to 0.39, is the 2.5th
and 97.5th percentile of 100{,}000 paired bootstrap resamples of the
twenty seeds. The weakest score falls below 0.1 on 5 of 20 native images
(exact 95\% interval for the rate, 0.09 to 0.49) and on 2 of 20 feedback
images (0.01 to 0.32), and below 0.5 on 9 native images (0.23 to 0.68) and
3 feedback images (0.03 to 0.38).

\subsection{Both studies: the layout instruction on all twenty seeds}
\label{app:layout-seeds}
Table~\ref{tab:layout-seeds} lists the weakest match score of every image
in Section~\ref{sec:layout}. The two columns without the instruction repeat
Table~\ref{tab:all-fresh}. ``+ text'' appends the layout instruction to
the prompt and changes nothing else; the controller is the trained
controller of Section~\ref{sec:fresh}.
Single-photo composition uses the same instruction and its four boxes, the
four photos and seeds of this test, and its unchanged code; its final
images are scored by the same matching head with the same code as the
other columns.

\begin{table*}[htbp]\centering\small
\begin{tabular}{rrrrrr}
\toprule
Seed & Native & Feedback & Native + text & Feedback + text & Single-photo\\
\midrule
75001 & 0.3754 & 0.7351 & 0.9171 & 0.9281 & 0.9064\\
75002 & 0.8652 & 0.9290 & 0.9129 & 0.9504 & 0.9340\\
75003 & 0.0143 & 0.0737 & 0.9467 & 0.9360 & 0.9480\\
75004 & 0.9061 & 0.8770 & 0.9564 & 0.9672 & 0.9644\\
75005 & 0.3294 & 0.1112 & 0.8622 & 0.9253 & 0.9396\\
75006 & 0.5855 & 0.8823 & 0.9371 & 0.9350 & 0.9037\\
75007 & 0.4197 & 0.8820 & 0.9490 & 0.9218 & 0.9154\\
75008 & 0.8982 & 0.9526 & 0.9249 & 0.9486 & 0.9330\\
75009 & 0.6422 & 0.5043 & 0.9382 & 0.9420 & 0.9369\\
75010 & 0.9148 & 0.9346 & 0.9020 & 0.9089 & 0.9506\\
75011 & 0.8438 & 0.9197 & 0.9662 & 0.9330 & 0.9557\\
75012 & 0.0913 & 0.9245 & 0.9317 & 0.9315 & 0.9111\\
75013 & 0.5150 & 0.8926 & 0.9535 & 0.9420 & 0.9432\\
75014 & 0.4342 & 0.0247 & 0.9073 & 0.9455 & 0.9458\\
75015 & 0.8226 & 0.9158 & 0.9279 & 0.8993 & 0.9240\\
75016 & 0.0227 & 0.6647 & 0.9412 & 0.9196 & 0.9124\\
75017 & 0.0151 & 0.8495 & 0.9599 & 0.9507 & 0.9436\\
75018 & 0.0011 & 0.9151 & 0.8805 & 0.9221 & 0.9384\\
75019 & 0.9317 & 0.9266 & 0.9569 & 0.9376 & 0.9390\\
75020 & 0.5245 & 0.9466 & 0.9547 & 0.9593 & 0.9469\\
\midrule
Mean & 0.5076 & 0.7431 & 0.9313 & 0.9352 & 0.9346\\
\bottomrule
\end{tabular}
\caption{Weakest match score of every image with and without the layout
instruction. Feedback is the same trained graph controller in both
columns.}
\label{tab:layout-seeds}
\end{table*}

The tests follow the procedure above with the differences
$s^{\min}_{\text{A}}-s^{\min}_{\text{B}}$ of the two systems compared.
Feedback with the instruction against single-photo composition: 11 positive
differences of 20, $W_+=116$, two-sided $p=0.7012$. Feedback with the
instruction against native conditioning with the instruction: 10 of 20,
$W_+=116$, $p=0.7012$. Feedback with versus without the instruction: 17 of
20, $W_+=193$, $p=0.000395$. Native conditioning with versus without the
instruction: 19 of 20, $W_+=209$, $p=3.8\times10^{-6}$. No difference is
exactly zero.

\subsection{Study II: regional fusion and LAMIC}
\label{app:lamic}
In the test with new photos, regional fusion combines the full
velocities $C_{\{i\}}(z_k,\sigma_k;p_i)$ predicted with one photo, instead
of fields. Each of these calls uses the same prompt $p_i$ as our method
but no attention mask. At token $x$, the mask $M_i(x)$ weights photo
$i$'s velocity $C_{\{i\}}(x)$ and the background weight $M_0(x)$ weights
the scene velocity $E(x)$ without photos:
\[
 V^{\rm regional}(x)=
 \frac{M_0(x)E(x)+\sum_iM_i(x)C_{\{i\}}(x)}{M_0(x)+\sum_iM_i(x)}.
\]
The denominator is one in exact arithmetic, because
$M_0(x)=1-\sum_iM_i(x)$. Regional fusion therefore differs from our method
in two ways: it does not subtract the prediction without the photo under the same
text, and
it does not limit the size of the result.

For LAMIC we use the official code at commit
\texttt{e60f011336da6c82248998c728a20b6980798ddf}, with one
fix to the indexing of token groups, which makes the positions assigned
to each text group match the positions in the encoded prompt. The fix
changes no prompt token and was not tuned on the evaluated images. The
configuration is FLUX.1-Kontext-dev (12B) with the released code's INT8 weight-only
quantization, $1024\times1024$ output, 20 steps and guidance 2.5. Its CLIP
branch cuts the long prompts to 77 tokens, while its T5 branch keeps all
295--303 tokens. Our method uses the smaller FLUX.2 model (4B) at
$768\times768$ with 50 steps.

\begin{table*}[htbp]\centering\small
\begin{tabular}{lrrrr}
\toprule
Four-scene test, eight cases & Calls/image & Mean seconds & Peak GiB & Max.\ tokens\\
\midrule
Single-photo composition & 900 & 628.681 & 9.203 & 6,912\\
No attention mask & 900 & 520.264 & 8.964 & 6,912\\
LAMIC & 20 & 527.892 & 17.130 & 27,717\\
\bottomrule
\end{tabular}
\caption{Recorded resources in the four-scene test. Mean seconds is the
time per image, averaged over cases; for our method and the variant
without the attention mask it includes generation and diagnostic scoring,
and for LAMIC only generation. Peak GiB is the largest peak of allocated
GPU memory over the cases. Calls counts forward passes of the model, not sampling steps, and
Max.\ tokens is the longest sequence of text, latent and photo tokens in
one call. The costs on the same model for the test with new photos are
in Table~\ref{tab:cost}.}
\label{tab:initial-resources}
\end{table*}

\subsection{Study II: human evaluation}
\label{app:evaluation}
An independent reviewer, who was not involved in this research and did
not know which method produced each image, rated all 24 images of the
four-scene test. Each image received one label per object (matches the
photo, right category but different appearance, absent, or cannot judge)
and one label for severe visual defects. A success needs every object to
match its photo and no severe defect; the right category alone does not
count. Table~\ref{tab:allinitial} shows the outcome of each case;
``uncertain'' means that the labels neither confirm nor rule out a
success.

\begin{table*}[htbp]\centering\small
\begin{tabular}{llccc}
\toprule
Seed & Scene & Ours & No attention mask & LAMIC\\
\midrule
85501 & Greenhouse & Pass & Pass & Fail\\
85502 & Workshop & Pass & Pass & Fail\\
85503 & Reading room & Pass & Pass & Fail\\
85504 & Art studio & Pass & Fail & Fail\\
85505 & Greenhouse & Pass & Pass & Fail\\
85506 & Workshop & Pass & Fail & Fail\\
85507 & Reading room & Pass & Pass & Fail\\
85508 & Art studio & Uncertain & Pass & Fail\\
\bottomrule
\end{tabular}
\caption{Blind human ratings in the four-scene test. Pass needs
all four objects to match their photos and no severe defect.}
\label{tab:allinitial}
\end{table*}

For the paired tests we count only confirmed passes as successes and
compare the methods case by case. Against LAMIC our method wins seven
cases and ties one, which gives an exact two-sided sign test
$p=2/2^7=0.015625$, or 0.03125 after Holm correction for the two
comparisons. Against the variant without the attention mask it wins two
cases, loses one and ties five. Counting the uncertain case as a pass
gives $p=0.0078125$ against LAMIC (0.015625 after Holm correction) and two
wins with no loss against the variant.

The test with new photos was rated in the same way by an independent reviewer
who did not know which method produced each image. In case 8 the
reviewer noted that the hair dryers of native conditioning and regional
fusion have extra cable and a different handle, so both were labelled as
the right category only; in case 2 the reviewer noted that our output
keeps the clock numerals best. Table~\ref{tab:quartets} lists every photo set.

Besides success, the reviewer recorded whether the scene and activity
match the request, whether exactly one of each object appears, whether
the objects follow the requested order from left to right, and whether
visible gaps separate all four (Table~\ref{tab:transfer}).

\begin{table*}[htbp]\centering\small
\begin{tabular}{lrrr}
\toprule
Photo set (two scenes each) & Ours & Native & Regional\\
\midrule
Shoe, camera, mug, clock & 2/2 & 2/2 & 1/2\\
Bear, vase, piggy bank, cactus & 1/2 & 2/2 & 0/2\\
Cube, bowl, pineapple ornament, headphones & 2/2 & 2/2 & 0/2\\
Hat, hair dryer, drum, handbag & 2/2 & 1/2 & 0/2\\
\bottomrule
\end{tabular}
\caption{Successes per photo set in the test with new photos; each set
is tested in a studio and in a greenhouse.}
\label{tab:quartets}
\end{table*}

\subsection{Study I: controller comparisons}
\label{app:controller-comparisons}
The twenty-seed comparison uses paired differences of the weakest of the
four final scores, with the exact tests of Appendix~\ref{app:tests}. Before
generation we fixed the comparisons, the tests and two rules. First, the
graph controller should beat both learned rivals in a one-sided sign test
with $p<0.05$: it beats the scalar controller ($p=0.0002$) and narrowly
misses against the MLP ($p=0.058$; signed-rank $p=0.048$). Second, a rival
would replace the graph controller only if it beat it with a positive mean
paired difference and a one-sided sign test with $p<0.10$; none did. After
two of the six systems had finished, and before any paired statistic was
computed, we added one condition: a replacement must accept a role (add,
preserve or suppress) for each photo. This excludes only the scalar
controller, which has the lowest mean, so it changes nothing.

The graph controller was trained on the trajectories of
Appendix~\ref{app:initialization}, starting from its imitation checkpoint.
The learned rivals used eight of these trajectories and four more recorded
with cropped photos. Each started from new parameters, was
first fitted to the applied weights of eleven of these trajectories (300
Adam updates) and was then trained on them with the graph controller's
two-round schedule, with the twelfth held out.

\subsection{Study I: a new photo for the frozen controller}
\label{app:banana}
The frozen controller also accepts photos it never saw in training. Given
a banana photo (by Evan-Amos, Wikimedia Commons, CC BY-SA 3.0) that was
not used in training, together with the robot and
teapot photos, it runs with three photos instead of four, with the
banana as add and the robot and teapot as preserve, computes the
banana's fields and node inputs at run time, and needs no new parameters
or retraining. This uses $2(N+2)K=500$ raw calls for $N=3$ and $K=50$. All
three objects appear in the final image (Figure~\ref{fig:banana}); native
conditioning also succeeds on this example. During generation, the
banana's reference vector was the average over all patches of its photo,
with no box, and with it the final image scores 0.295 for the banana.
With a box drawn around the banana, as for the other photos, the same
image scores 0.859 for the banana (robot 0.970, teapot 0.958), so the box
matters for the score. The restart of Section~\ref{sec:restart} reads
the same score at step 20, so it needs the box for every photo; without it,
the banana scores 0.344 at step 20.

\detailfigure{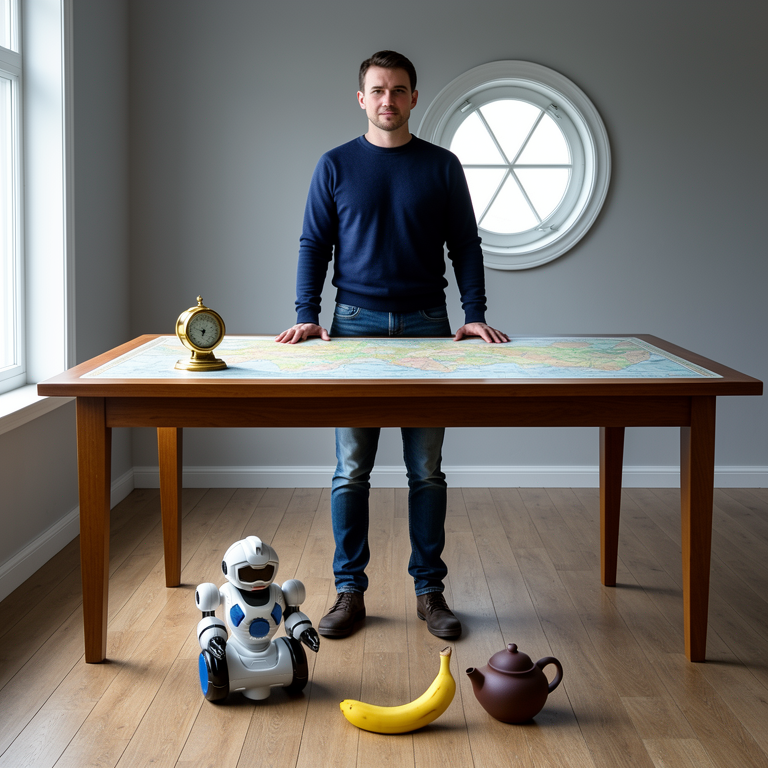}{.64}{Robot, banana and teapot composed
by the frozen Study I controller (seed 69001). The banana photo was not
used in training, and all three objects are present. The banana scores
0.859 when its reference vector uses a box around the banana (0.295 with
the whole photo, as during generation).}{fig:banana}

\subsection{Study I: every restarted request}
\label{app:restart-requests}
Table~\ref{tab:restart-requests} lists every attempt of the eleven
requests of Section~\ref{sec:restart} whose first run was flagged at step
20. The other eighteen requests were not flagged and keep their first run:
twelve of the twenty seeds (Table~\ref{tab:all-fresh}) and the new seeds
77001--77005 and 77007, whose weakest final scores are 0.8777, 0.8762,
0.9584, 0.8197, 0.8966 and 0.9161. In all, 17 of the 46 runs were flagged.
Appendix~\ref{app:atlas-restart} shows the images.
With the restart rule unchanged, we queued 20 new requests. The first
nine finished before we stopped generation for cost; only those nine
contribute to the follow-up results.

The tests follow Appendix~\ref{app:tests}, with the weakest final score of
the kept run minus that of the first run. On the twenty seeds, 6
differences are positive, 2 negative and 12 zero, $W_+=33$ out of 36,
two-sided $p=0.0391$. On the nine new seeds, 3 are positive and 6 zero
($p=0.25$). Over all 29 requests, 9 are positive, 2 negative and 18 zero,
$W_+=63$ out of 66, $p=0.0049$. The two negative differences are seeds
75006 and 75008, whose first runs have high final scores, 0.8823 and
0.9526, although the check flags the teapot at step 20.

\begin{table*}[htbp]\centering\small
\begin{tabular}{rlrrrrrr}
\toprule
 & & \multicolumn{2}{c}{First run} & \multicolumn{2}{c}{Restart 1} & \multicolumn{2}{c}{Restart 2}\\
Seed & Flagged photo & Step 20 & Final & Step 20 & Final & Step 20 & Final\\
\midrule
75001 & robot & 0.1235 & 0.7351 & 0.8544 & \textbf{0.9030} & --- & ---\\
75003 & teapot & 0.1250 & 0.0737 & 0.0368 & 0.2054 & 0.9170 & \textbf{0.9430}\\
75005 & teapot & 0.0059 & 0.1112 & 0.8917 & \textbf{0.9184} & --- & ---\\
75006 & teapot & 0.0166 & 0.8823 & 0.2115 & 0.0033 & 0.7511 & \textbf{0.7718}\\
75008 & teapot & 0.1029 & 0.9526 & 0.8586 & \textbf{0.8866} & --- & ---\\
75009 & teapot & 0.3406 & 0.5043 & 0.0063 & 0.0281 & 0.8815 & \textbf{0.9332}\\
75014 & backpack & 0.0843 & 0.0247 & 0.4920 & 0.2943 & 0.7968 & \textbf{0.9288}\\
75016 & backpack & 0.0026 & 0.6647 & 0.6294 & \textbf{0.8547} & --- & ---\\
77006 & teapot & 0.0124 & 0.0005 & 0.0088 & 0.1162 & 0.8712 & \textbf{0.7499}\\
77008 & teapot & 0.4304 & 0.7743 & 0.2002 & 0.9160 & 0.8552 & \textbf{0.9099}\\
77009 & backpack & 0.0170 & 0.0009 & 0.8892 & \textbf{0.9201} & --- & ---\\
\bottomrule
\end{tabular}
\caption{Every restarted request. For each attempt the table gives
the weakest match score at step 20 and of the final image. An attempt is
flagged when its weakest score at step 20 is below 0.5; the second column
names the photo that flagged the first run. The kept attempt is in bold.
Restart $j$ of seed $s$ uses seed $s+100{,}000\,j$.}
\label{tab:restart-requests}
\end{table*}

\subsection{Study I: blind rating of the final images}
\label{app:study1-rating}
The rating of
Sections~\ref{sec:fresh} and~\ref{sec:restart} covers 60 final images:
native conditioning on the twenty seeds, the first run of learned feedback
on all 29 requests, and the kept run of the eleven restarted requests. An
independent reviewer saw them in one shuffled list under neutral file names,
together with the four reference photos and without system names, seeds or
scores. For each image the reviewer marked each object as looking like its
photo (the same kind of object with the same colors and design), present but
looking different, or absent, ticked a box if an object appeared more than
once, and marked whether the image had a severe visual defect. A success
needs all four objects to look like their photos and no severe visual
defect. Table~\ref{tab:study1-rating} lists every rating.

Native conditioning fails mostly on the backpack, which is absent in 7 of
its 20 images and does not match its photo in 5, and on the teapot, which is
absent in 9. The 20 first runs of learned feedback lack the teapot in 4
images, the backpack in 1 and the robot in 1, and show a backpack that does
not match in 1. The reviewer marked a severe defect in 4 native images and
in no image of learned feedback.

Each sign test counts the requests whose outcome differs. Learned feedback
against native conditioning on the twenty seeds: 11 better and 0 worse,
exact two-sided $p=2^{-10}\approx0.001$. Restart against first run: 7 better
and 1 worse on the twenty seeds ($p=0.070$), 2 better and 0 worse on the
nine new seeds ($p=0.50$), and 9 better and 1 worse over all 29 requests ($p=0.021$).
The kept run of seed 75014 shows the duck twice. If it counts as a failure,
the restart gives 18 of 20 and 26 of 29 successes, with 8 requests better
and 1 worse ($p=0.039$).

\begin{table*}[htbp]\centering\small
\renewcommand{\arraystretch}{1.05}
\begin{tabularx}{\linewidth}{@{}r>{\raggedright\arraybackslash}X>{\raggedright\arraybackslash}p{.24\linewidth}>{\raggedright\arraybackslash}p{.24\linewidth}@{}}
\toprule
Seed & Native conditioning & Learned feedback, first run & Kept run after restart\\
\midrule
75001 & robot, backpack and duck different; teapot absent & robot absent & success\\
75002 & backpack different & success & ---\\
75003 & teapot absent & teapot absent & success\\
75004 & success & success & ---\\
75005 & teapot absent & teapot absent & success\\
75006 & teapot absent; severe defect & success & teapot absent\\
75007 & teapot absent & success & ---\\
75008 & teapot absent & teapot absent & success\\
75009 & backpack different; teapot absent; severe defect & teapot absent & success\\
75010 & backpack different & success & ---\\
75011 & backpack different & success & ---\\
75012 & backpack absent & success & ---\\
75013 & backpack absent & success & ---\\
75014 & backpack absent & backpack different & success (duck twice)\\
75015 & teapot absent; severe defect & success & ---\\
75016 & backpack absent & backpack absent & success\\
75017 & backpack absent & success & ---\\
75018 & backpack absent & success & ---\\
75019 & success & success & ---\\
75020 & backpack and teapot absent; severe defect & success & ---\\
\midrule
77001 & --- & success & ---\\
77002 & --- & success & ---\\
77003 & --- & success & ---\\
77004 & --- & success & ---\\
77005 & --- & success & ---\\
77006 & --- & teapot absent & teapot absent\\
77007 & --- & success & ---\\
77008 & --- & teapot absent & success\\
77009 & --- & backpack absent & success\\
\bottomrule
\end{tabularx}
\caption{Blind rating of every final image of Study I. ``Success''
means that all four objects look like their photos and the image has no
severe visual defect; otherwise the entry names the objects that are absent
or look different. A dash marks runs that do not exist: native conditioning
was not run on the new seeds, and an unflagged first run is kept.}
\label{tab:study1-rating}
\end{table*}

\section{Recorded diagnostics: what happens during composition}
\label{app:diagnostics}
These analyses use the saved sampling trajectories. For
learned feedback (Study I) they follow the chain from the match scores and field
features that the policy receives, to the weights it proposes, the
correction the executor applies and the objects in the final image. For
single-photo composition (Study II) they follow how the fields are built
and applied.

\subsection{Study I: how the graph's inputs change}
Figure~\ref{fig:graph} shows the edge values at three steps of a
development run with the trained controller (seed 66001, also used for
one training trajectory). For each photo,
the cosine calculation concatenates its two fields, $Q_i-E$ and $Q_i-J$,
all computed at the same latent, noise level and text. Four photos give
six undirected edge values. The
message network still processes twelve ordered pairs, because its input
puts the receiver's and the sender's encodings in different positions, so
the same cosine enters two different messages.

At step 20 the cosine between the teapot and the duck is about 0.80,
while that between the backpack and the robot is about 0.34, so the
teapot and duck fields are much more aligned than the backpack and robot
fields. The policy
uses these relations, together with the node inputs and its recurrent memory, to
choose the two weights of each photo.

\detailfigure{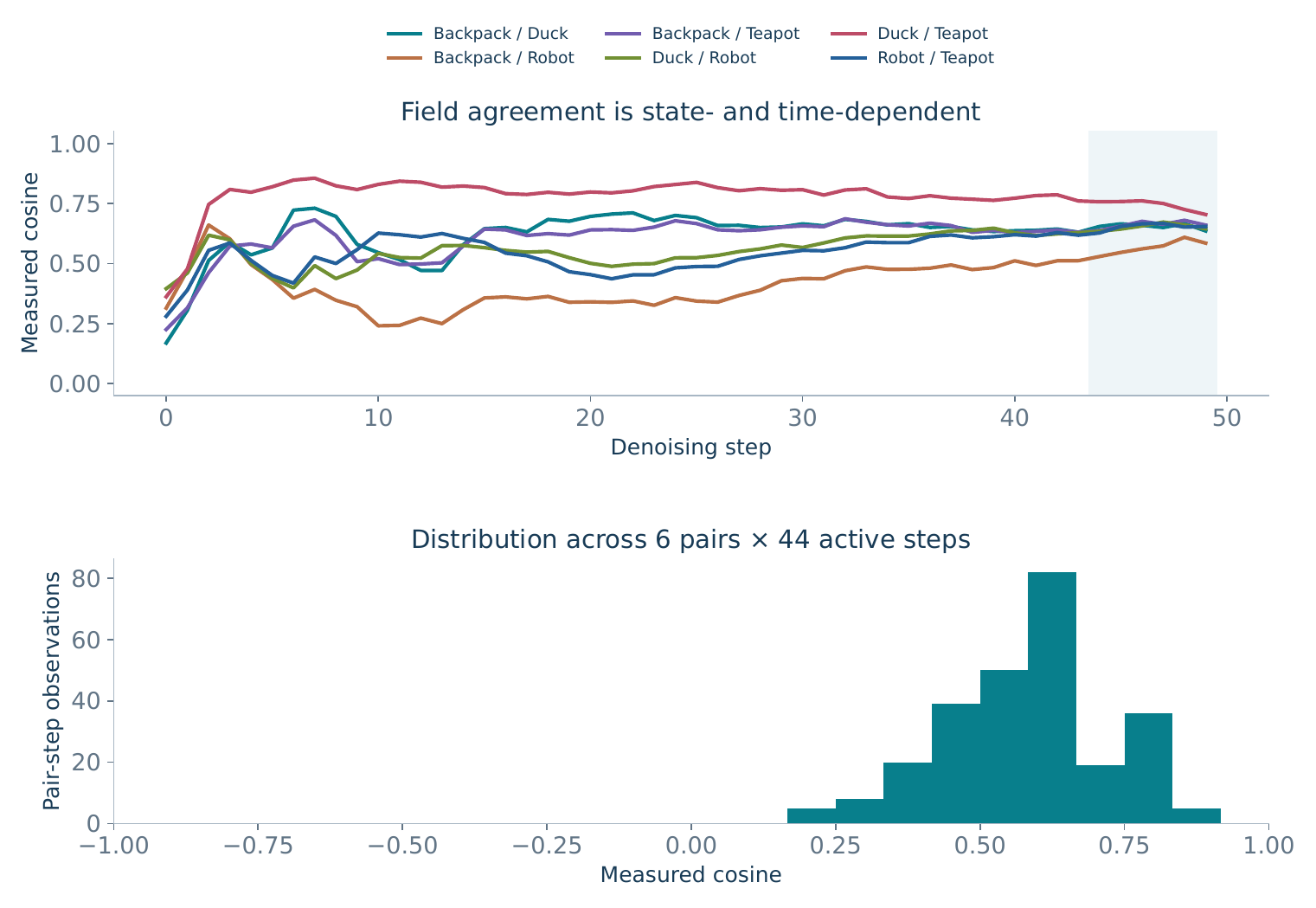}{.98}{Field cosines in the
Study I development run (seed 66001). Top: the six pairs of photos over
the sampling steps. Bottom: histogram of all $6\times44=264$ values from
the 44 active steps. Each cosine compares the concatenated fields
$Q_i-E$ and $Q_i-J$ of two photos.}
{fig:edge-history}

\subsection{Study I: where each field is large}
To see which parts of the latent receive a large field, divide a nonzero
action field $d$ into sixteen cells. Its share of energy in a cell is
\[
 \frac{\sum_{x\in\text{cell}}\norm{d(x)}^2}{\sum_x\norm{d(x)}^2},
\]
where $x$ runs over latent tokens and $d(x)\in\R^{128}$ is the field's
value at token $x$; the shares sum to one over the cells.

\detailfigure{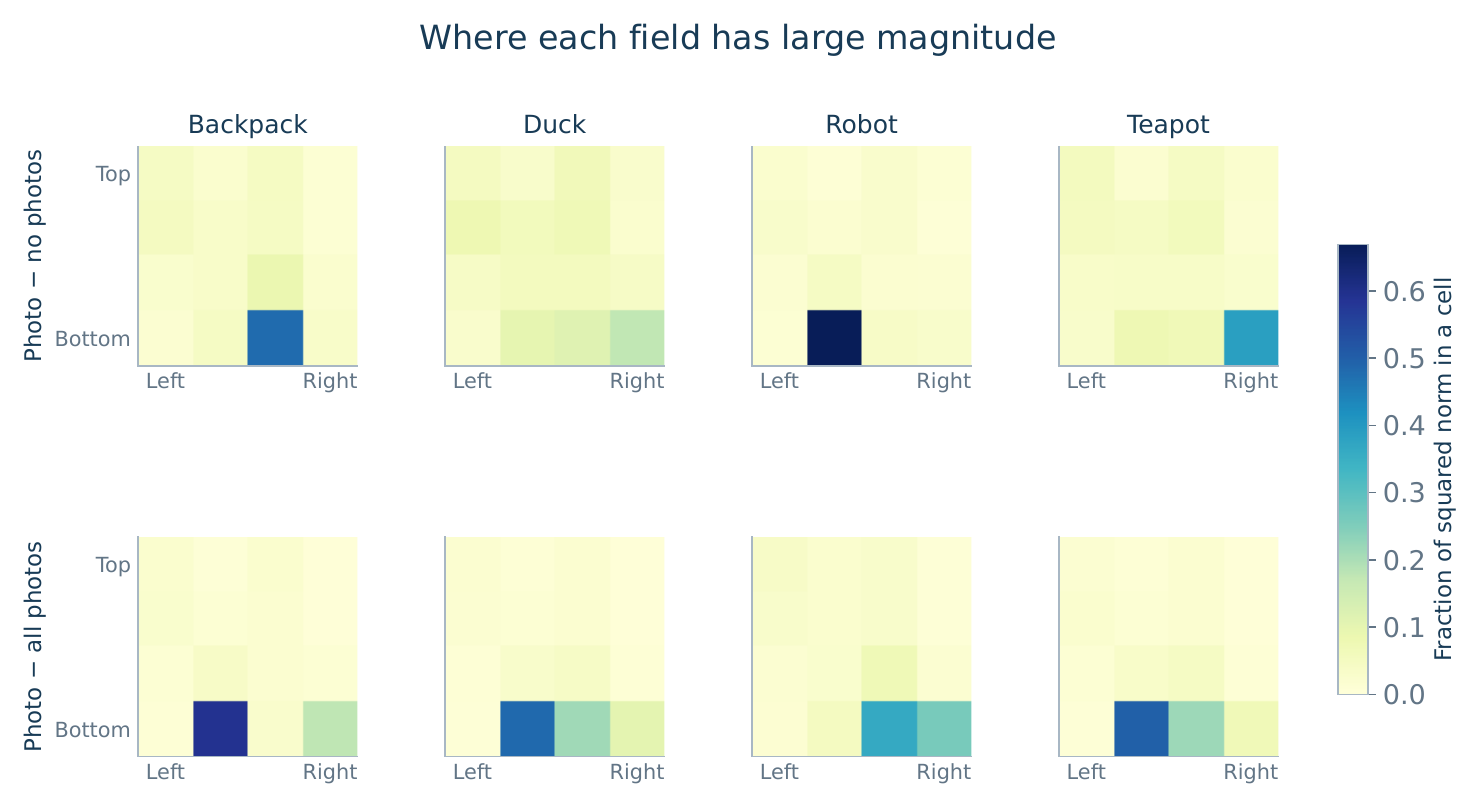}{.98}{Share of each field's
squared norm per cell, as given to the Study I graph at step 20 (seed
66001). Columns are photos. The top row shows the fields $Q_i-E$ and the
bottom row the fields $Q_i-J$. Each nonzero $4\times4$ map is normalized
on its own, so the color shows the share of that field's energy in a
cell.}{fig:field-energy}

\subsection{Study I: proposed weights, applied weights and the limits}
The policy proposes two signed weights per photo, and the executor
applies its weight and correction limits before adding the correction to
the joint prediction. In the development run, the ratio of applied to
proposed weight norm is at least 0.1719 and has median 1.0: early
proposals can be cut strongly, but most steps do not receive such a
reduction. The largest ratio of the applied correction's norm to the
joint prediction's norm is 0.249996, consistent with the limit of 0.25
and its small numerical margin.

\detailfigure{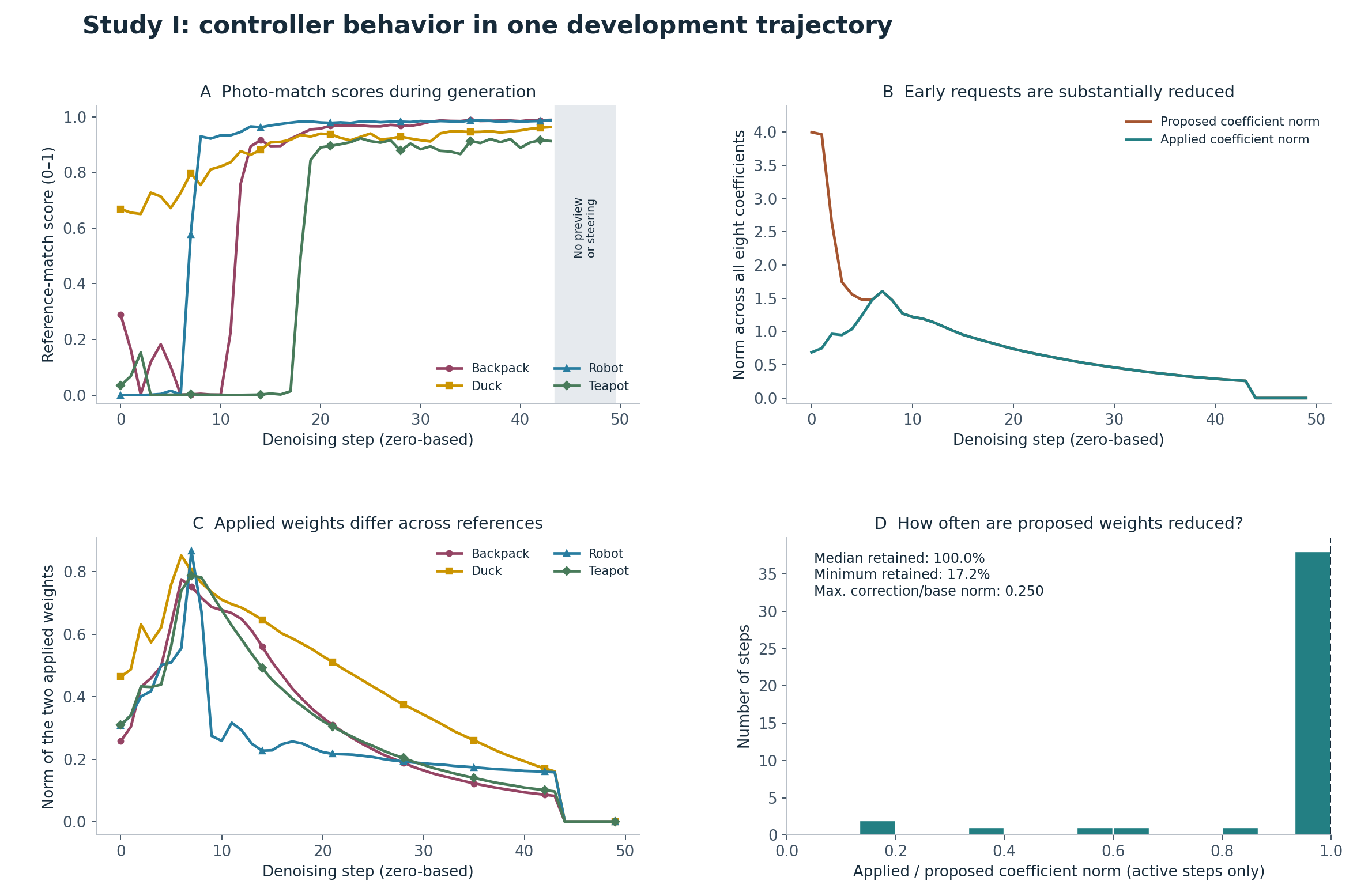}{.98}{From measurement to
correction in the Study I development run with the trained controller
(seed 66001). A: the four match scores during sampling. B: the norms of
the eight proposed and applied weights. C: the norm of each photo's two
applied weights. D: the number of active steps by ratio of applied to
proposed norm, which shows how often the executor reduces a proposal.}
{fig:control-execution}

\detailfigure{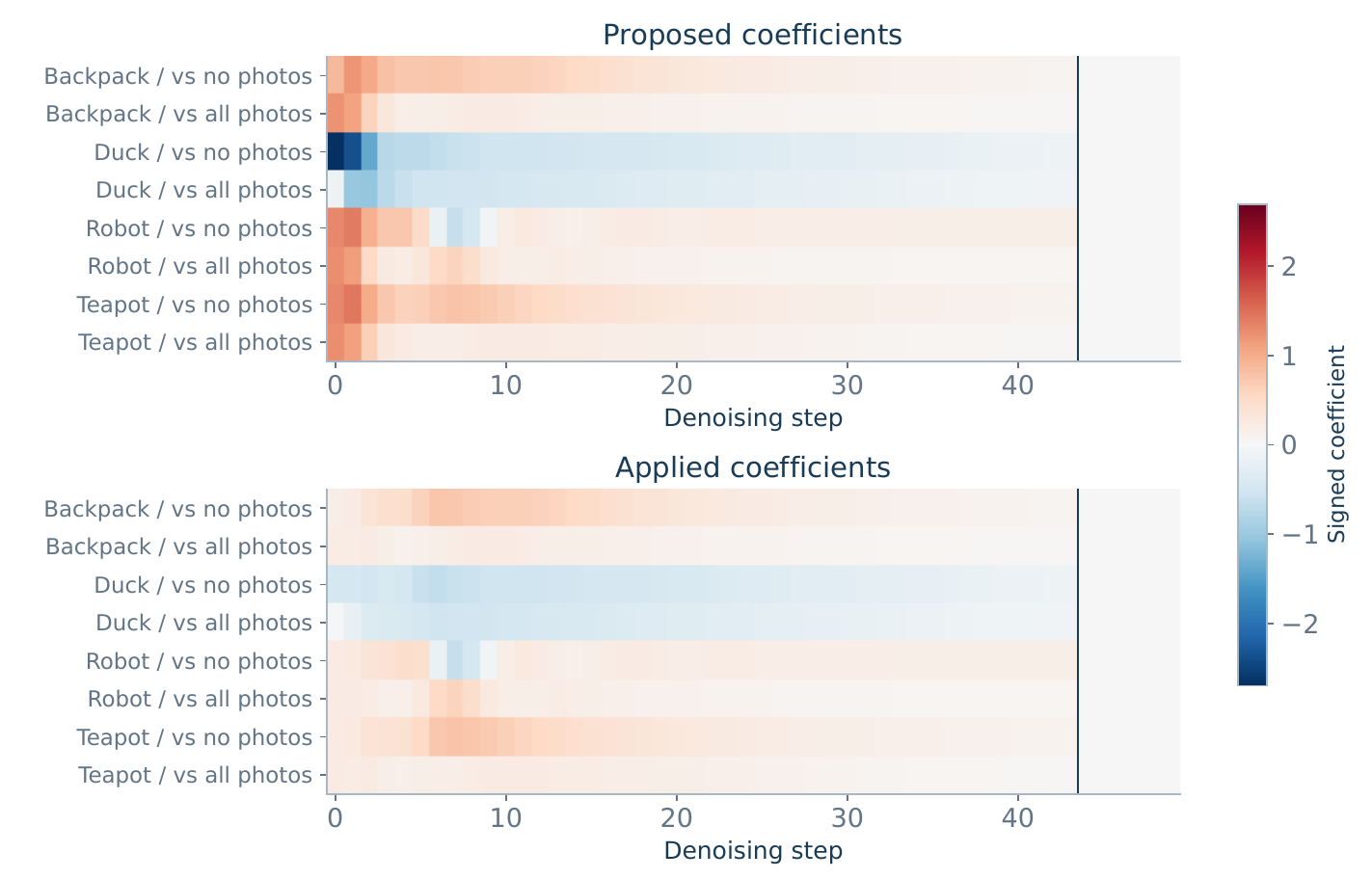}{.98}{Proposed (upper) and applied
(lower) signed weights in the Study I development run (seed 66001), on the
same color scale. Each row is one photo's weight on one of its two
fields, and each column is a sampling step. Comparing the two panels shows
the executor's reductions. White after step 43 marks steps without
correction; negative weights are allowed.}
{fig:signed-weights}

\subsection{Study I: development comparison at matched precision}
We ran the native sampler on all eleven development seeds with the
latent in FP32, as in the Study I controller (the model's predictions and
text guidance stay in bfloat16). In the table, an omission means that at
least one of the four match scores is below 0.1.

\begin{table*}[htbp]\centering\small
\begin{tabular}{rrrl}
\toprule
Seed & Native & Feedback & Run below 0.1\\
\midrule
74001 & 0.8446 & 0.8956 & Neither\\
74002 & 0.0032 & 0.9051 & Native only\\
74003 & 0.0007 & 0.9310 & Native only\\
74004 & 0.0098 & 0.9099 & Native only\\
74005 & 0.6806 & 0.9373 & Neither\\
74006 & 0.2525 & 0.8937 & Neither\\
74007 & 0.0630 & 0.9415 & Native only\\
74008 & 0.7252 & 0.6451 & Neither\\
74009 & 0.0022 & 0.0061 & Both\\
74010 & 0.5583 & 0.6425 & Neither\\
74011 & 0.9212 & 0.8515 & Neither\\
\bottomrule
\end{tabular}
\caption{Minimum match scores on all eleven development seeds for native
conditioning and Study I feedback, both with the latent in FP32. The last
column marks which run has a score below 0.1.}
\label{tab:historical-matched}
\end{table*}

Counting whether any score falls below 0.1, four pairs favor the
controller, none favors native conditioning and seven tie (two-sided
sign test, $p=2/16=0.125$). On the minimum score itself, the controller
wins nine of the eleven pairs (exact two-sided signed-rank test,
$p=0.0185547$). These development seeds are separate from the twenty-seed
evaluation.

\begin{figure*}[htbp]\centering
\includegraphics[width=\textwidth]{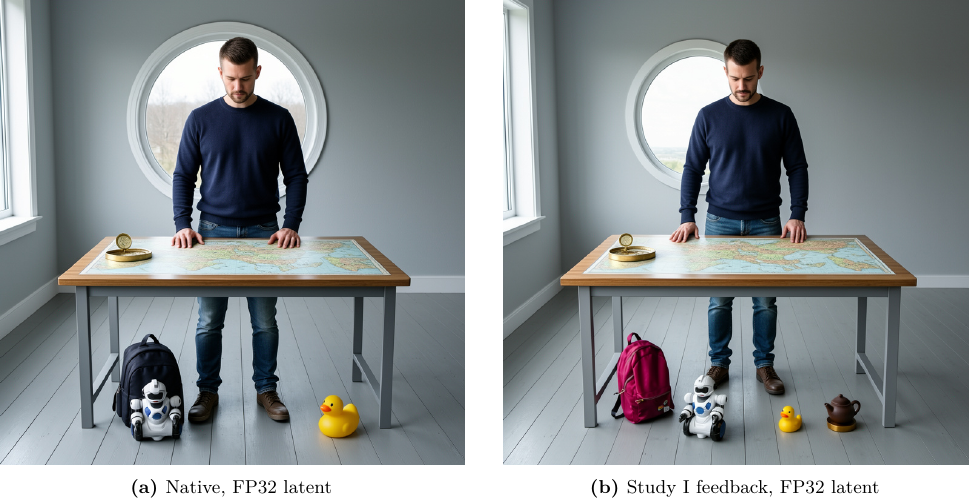}
\caption{Native conditioning (left) and Study I feedback (right) on seed
74003, both with the latent in FP32. Feedback recovers the teapot at
matched precision; the minimum match scores are 0.0007 and 0.9310.}
\label{fig:historical-fp32}
\end{figure*}

\subsection{Study I: what training through the response model changed in two fixed cases}
The starting checkpoint was trained only by imitation. In this test it
used the same match score, fields and executor as the Study I
controller, but without the later training through the response model.

\begin{table*}[htbp]\centering\small
\begin{tabular}{rrrrr}
\toprule
 & \multicolumn{2}{c}{Teapot score} & \multicolumn{2}{c}{Minimum of four scores}\\
Seed & Warm start & Added training & Warm start & Added training\\
\midrule
74002 & 0.957 & 0.921 & 0.801 & 0.905\\
74003 & 0.011 & 0.982 & 0.011 & 0.931\\
\bottomrule
\end{tabular}
\caption{Match scores of the imitation checkpoint (warm start) and of the
Study I checkpoint after training through the response model, on two
fixed seeds with the same match score and executor. The table gives the
teapot score and the minimum over all four photos. The warm start's
minimum on 74002 is the backpack's score, and the trained controller's
minimum on 74003 is the robot's.}
\end{table*}

Both checkpoints recover the teapot on 74002, but on 74003 only the fully
trained controller does, which illustrates the value of training through
the response model.

\begin{figure*}[htbp]\centering
\includegraphics[width=\textwidth]{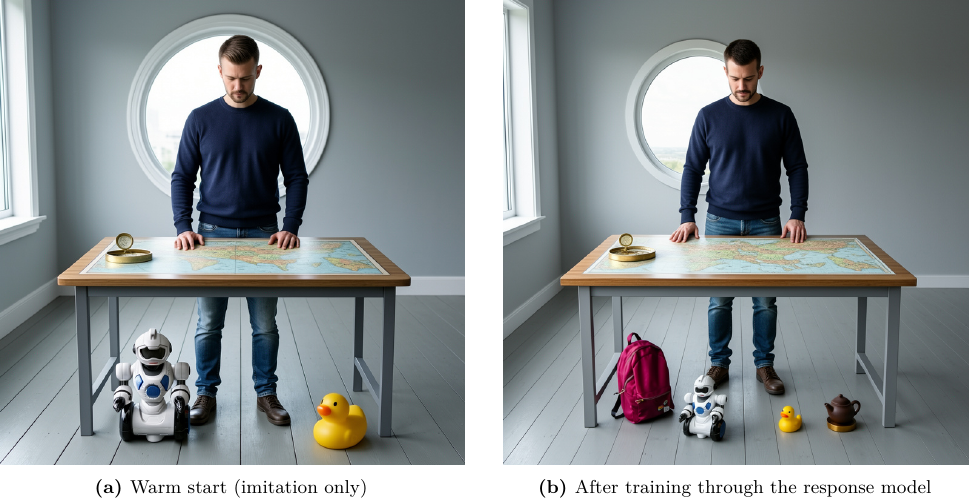}
\caption{Final images on seed 74003 from the warm start (left) and from
the checkpoint after training through the response model (right). The
extra training recovers the teapot; its match scores are 0.011 and
0.982.}
\label{fig:warmstart}
\end{figure*}

\subsection{Study I: preparing the reference photos}
\label{app:photo-prep}
How the photos are prepared matters. On development seed 66001, the
native run with the original photos scored 0.0006 for the teapot, while a
later run with each photo cropped to its object scored 0.976 (the two runs
also differed in sampler precision and in the preprocessing for scoring).
On 73001, native conditioning with cropped photos already gave all four
objects scores of at least 0.90. We therefore report the photos and
numerical settings of every comparison.

\subsection{Study II: field strengths}
The remaining plots use the eight trajectories of the four-scene
test and the eight trajectories of the variant without the
attention mask ($16\times50=800$ recorded steps). The variant removes the
attention mask but keeps the spatial weights on the fields.

Each photo's field $F_{i,k}$ is the difference between the predictions
with and without the photo under the same text. The spatial weights set
it to zero inside the other photos' boxes, where their masks are one, and
reduce it at their soft edges. Dividing its norm before weighting,
$\norm{F_{i,k}}$, and after weighting, $\norm{F^M_{i,k}}$, by the norm
$\norm{E_k}$ of the scene prediction without photos gives comparable
curves, and the ratio of the two norms gives the share of the field that
is kept. Over the 400 steps of the full method, the median share kept is
0.918 for the robot, 0.925 for the backpack, 0.892 for the teapot and
0.876 for the duck.

\detailfigure{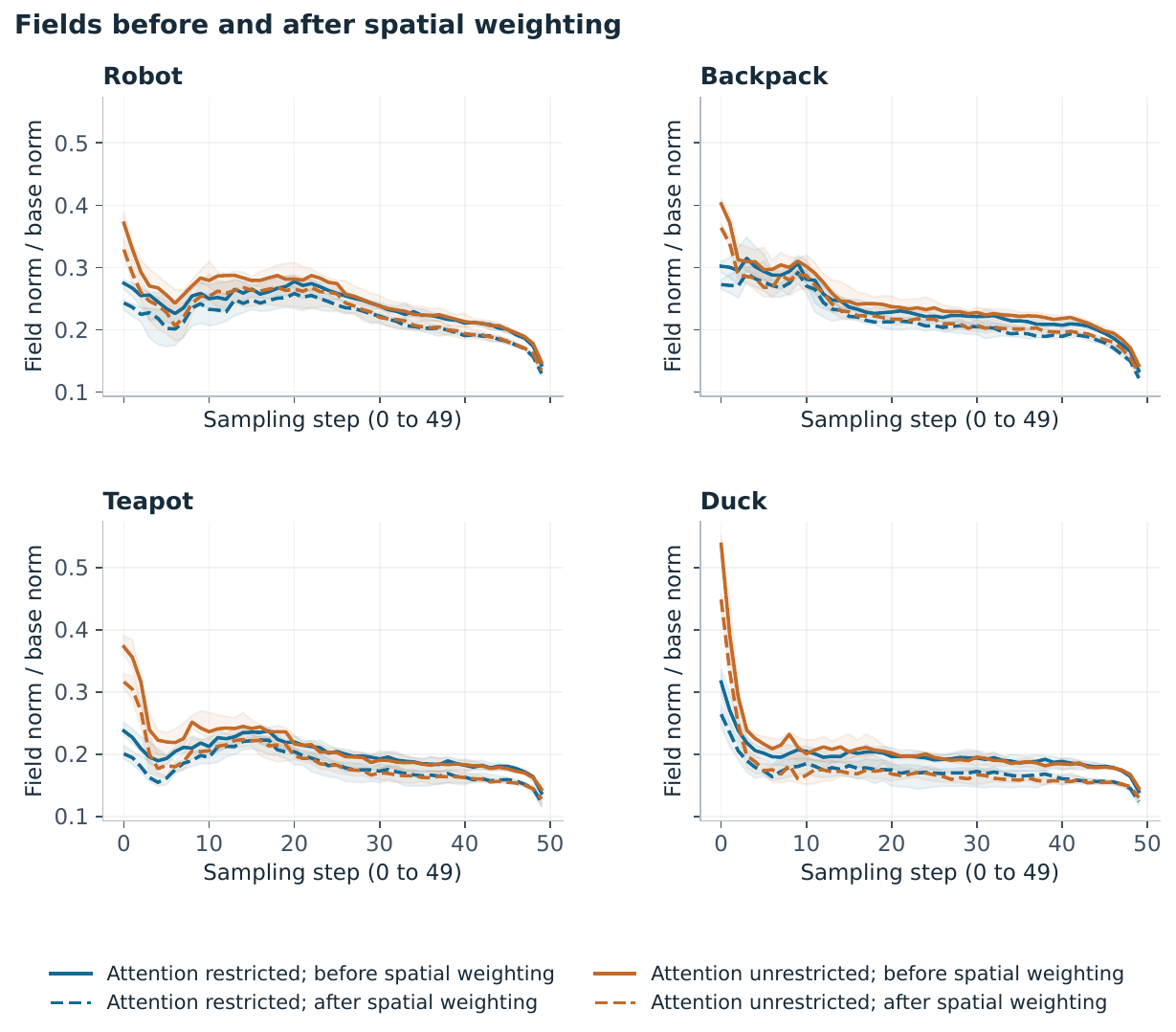}{.98}{Field norms of
single-photo composition relative to the norm of the scene prediction
without photos, before (solid) and after (dashed) the spatial weights.
Each panel follows one photo over the sampling steps and compares the
full method with the variant without the attention mask. Curves are
medians over the eight cases at each step; bands show the middle 50\% of
cases.}{fig:single-strengths}

\subsection{Study II: how often the sum is scaled down}
After summing the weighted fields, Study II applies one common scale
$\alpha_k$ to limit the size of the sum; a scale of one applies the full
sum. Let $\widehat u_k$ be the recorded velocity returned to the
sampler minus the prediction $E_k$, including the rounding of the final
addition. The median of $\norm{\widehat u_k}/\norm{E_k}$ over all
steps is 0.475 for the full method and 0.485 for the variant without the
attention mask. The scale is below one on 6 of the 400 steps of the full
method and on 23 of the 400 steps of the variant, with minimum scales of
0.9063 and 0.6811. The full method therefore rarely reaches its limit.

\subsection{Study II: corrections outside the boxes}
In Study II, the given masks assign regions of latent tokens to the photos. Let $\Omega$ be the latent tokens where every mask is zero. Every photo's
field can still act there. For a nonzero recorded correction, its share
of squared norm outside the boxes is
\[
 \kappa_k=\frac{\norm{\widehat u_k|_\Omega}^{2}}
             {\norm{\widehat u_k}^{2}},
\]
where the numerator uses only tokens in $\Omega$ and the denominator the
whole latent. The median share is 0.676 for the full method and 0.678 for
the variant. The region $\Omega$ covers 1,548 of the 2,304 tokens, or
67.2\%, so the correction is spread almost in proportion to area, and the
shared background receives its share of every photo's contribution.
Because the step sizes vary, we also report the correction norm
multiplied by $|h_k|$, which is the direct change of the latent at that
step.

\detailfigure{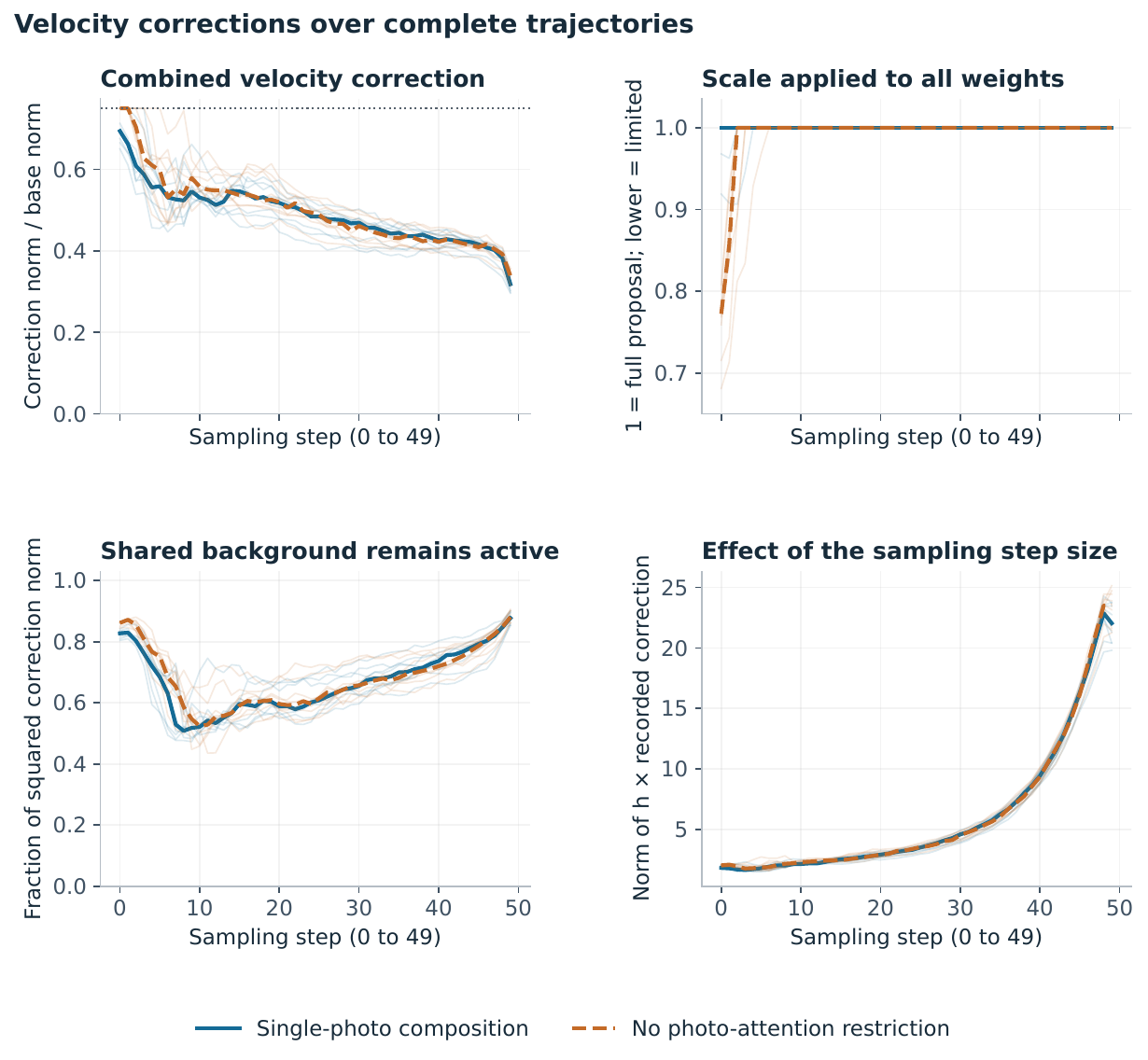}{.98}{How the
correction is applied in single-photo composition and in the variant
without the attention mask. The four panels show the ratio of the
correction norm to the norm of $E_k$, the common scale, the share of the
correction's squared norm outside all boxes, and the correction norm
multiplied by the Euler step size. Thin curves are single cases and thick
curves the medians at each step.}
{fig:single-execution}

\clearpage
\section{Complete image comparisons}
\label{app:fullimages}
These panels show the final images of all reported comparisons, without
any editing; the crops in the main text come from these images. The first
gallery shows all twenty pairs of native conditioning and learned feedback
(Study I), and the next two show every method and case of both human
evaluations of single-photo composition (Study II).

\subsection{Study I: learned feedback on all twenty unseen seeds}
\label{app:atlas-feedback}
\begin{figure}[h]\centering
\includegraphics[width=\linewidth]{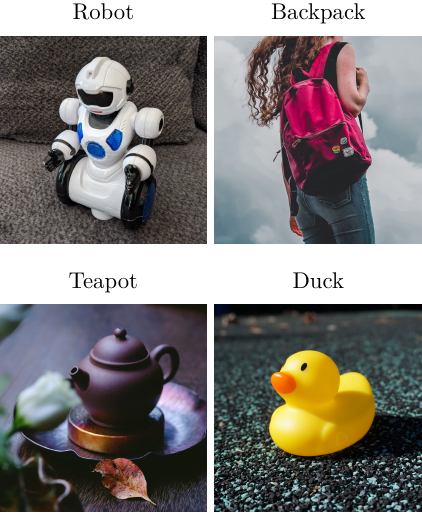}
\caption{The four reference photos of Study I and of the four-scene test of Study II.}
\label{fig:reference-photos}
\end{figure}

Each row compares native joint conditioning (left) with learned feedback
(right) for the same seed, prompt and photos. The four requested objects
are the robot, burgundy backpack, teapot and duck shown in
Figure~\ref{fig:reference-photos}. The printed
value is the lowest of the four match scores of the final image.

\begin{figure*}[p]\centering
\includegraphics{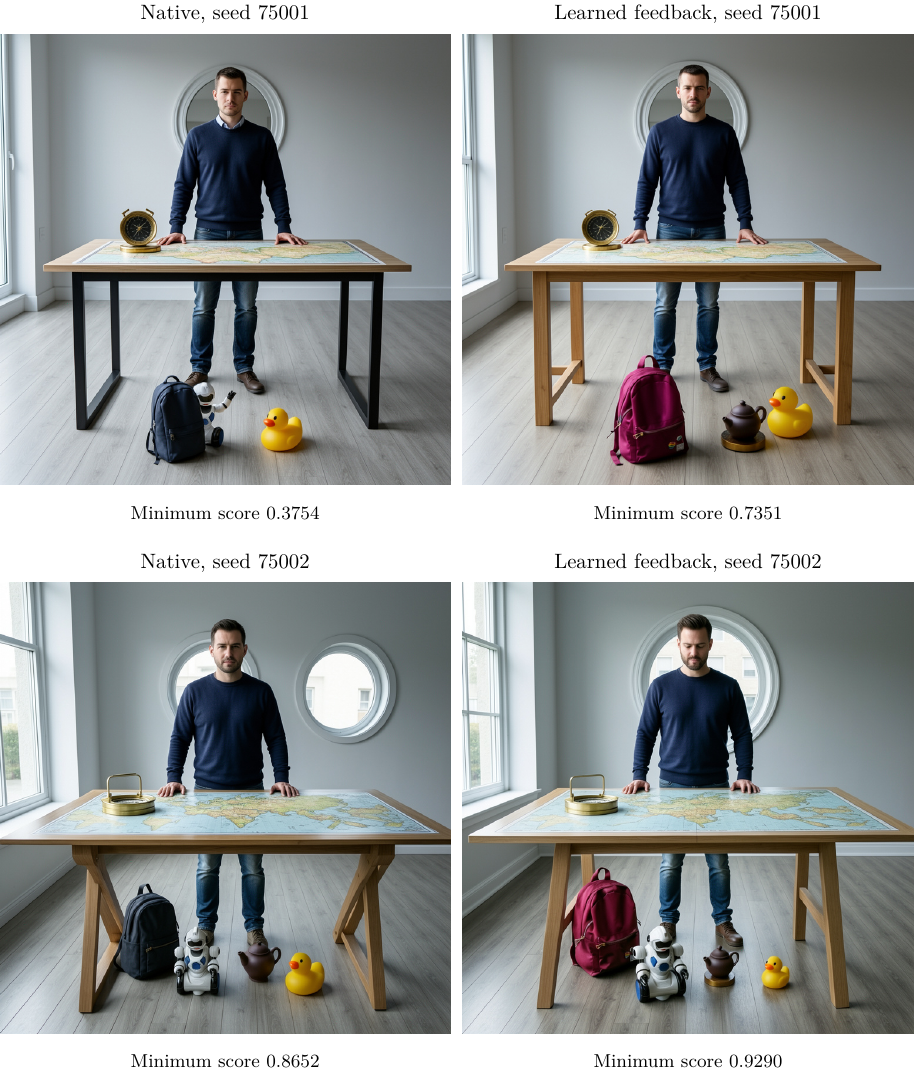}
\caption{Seeds 75001 and 75002: native joint conditioning (left) and learned feedback (right), with the same seed, prompt and photos in each row.}\end{figure*}
\clearpage

\begin{figure*}[p]\centering
\includegraphics{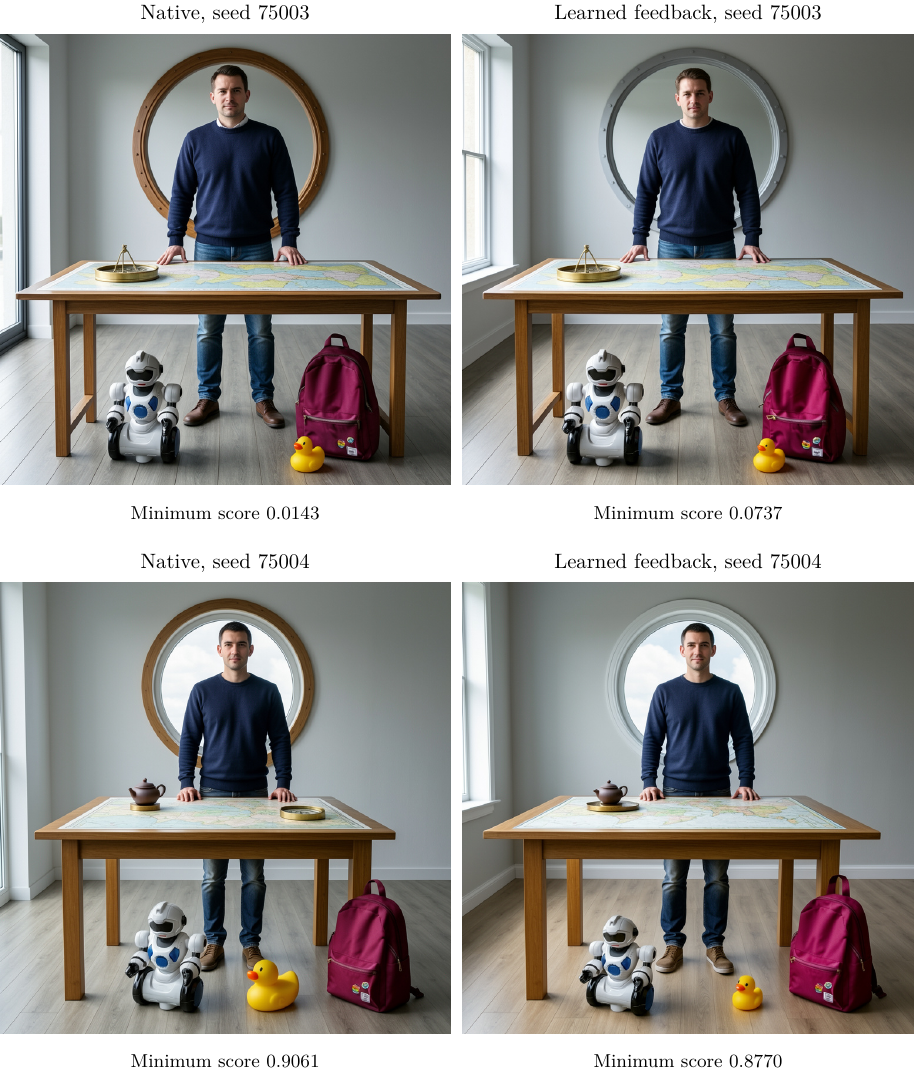}
\caption{Seeds 75003 and 75004: native joint conditioning (left) and learned feedback (right), with the same seed, prompt and photos in each row.}\end{figure*}
\clearpage

\begin{figure*}[p]\centering
\includegraphics{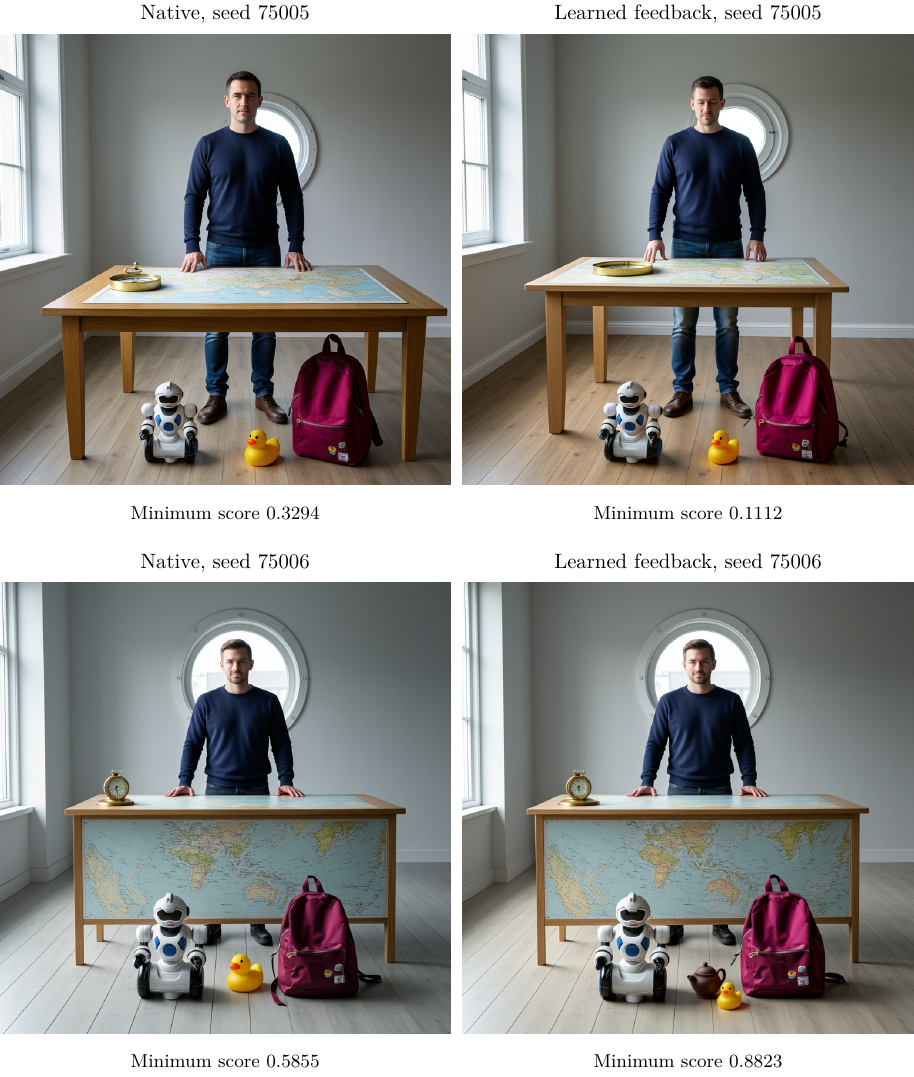}
\caption{Seeds 75005 and 75006: native joint conditioning (left) and learned feedback (right), with the same seed, prompt and photos in each row.}\end{figure*}
\clearpage

\begin{figure*}[p]\centering
\includegraphics{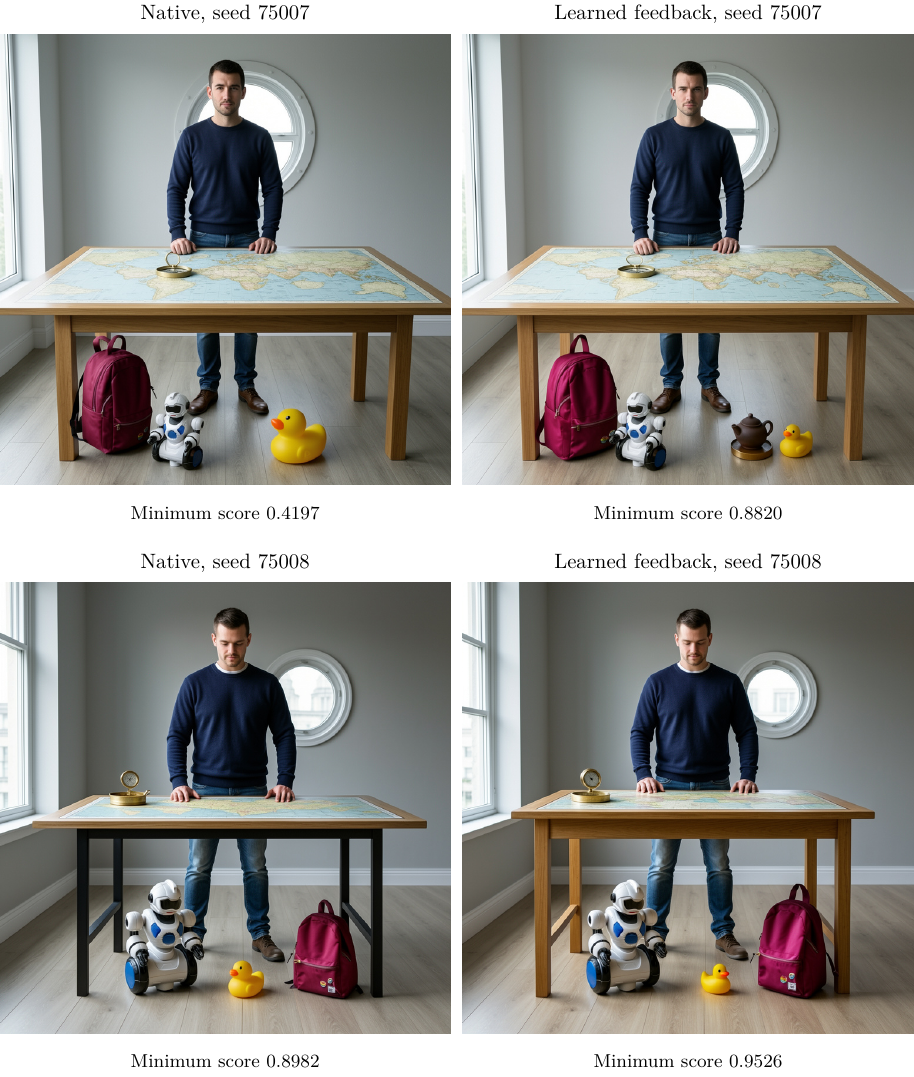}
\caption{Seeds 75007 and 75008: native joint conditioning (left) and learned feedback (right), with the same seed, prompt and photos in each row.}\end{figure*}
\clearpage

\begin{figure*}[p]\centering
\includegraphics{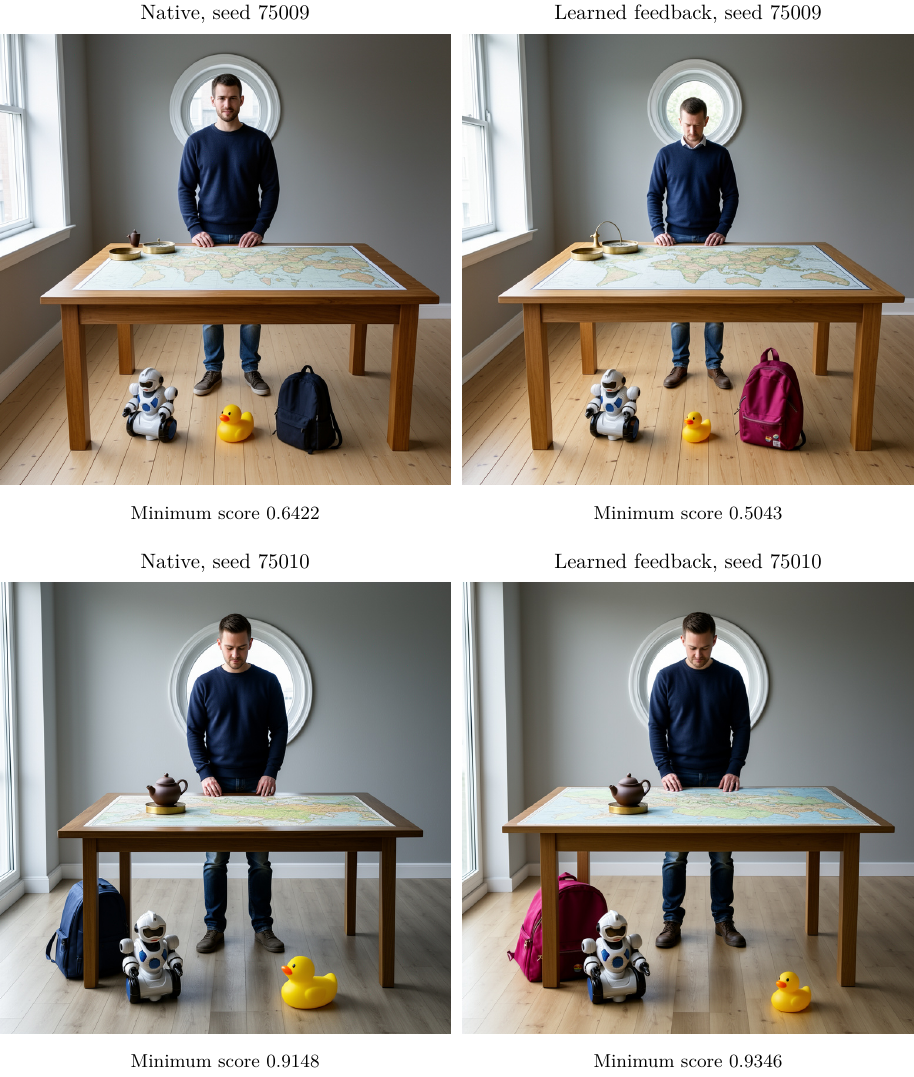}
\caption{Seeds 75009 and 75010: native joint conditioning (left) and learned feedback (right), with the same seed, prompt and photos in each row.}\end{figure*}
\clearpage

\begin{figure*}[p]\centering
\includegraphics{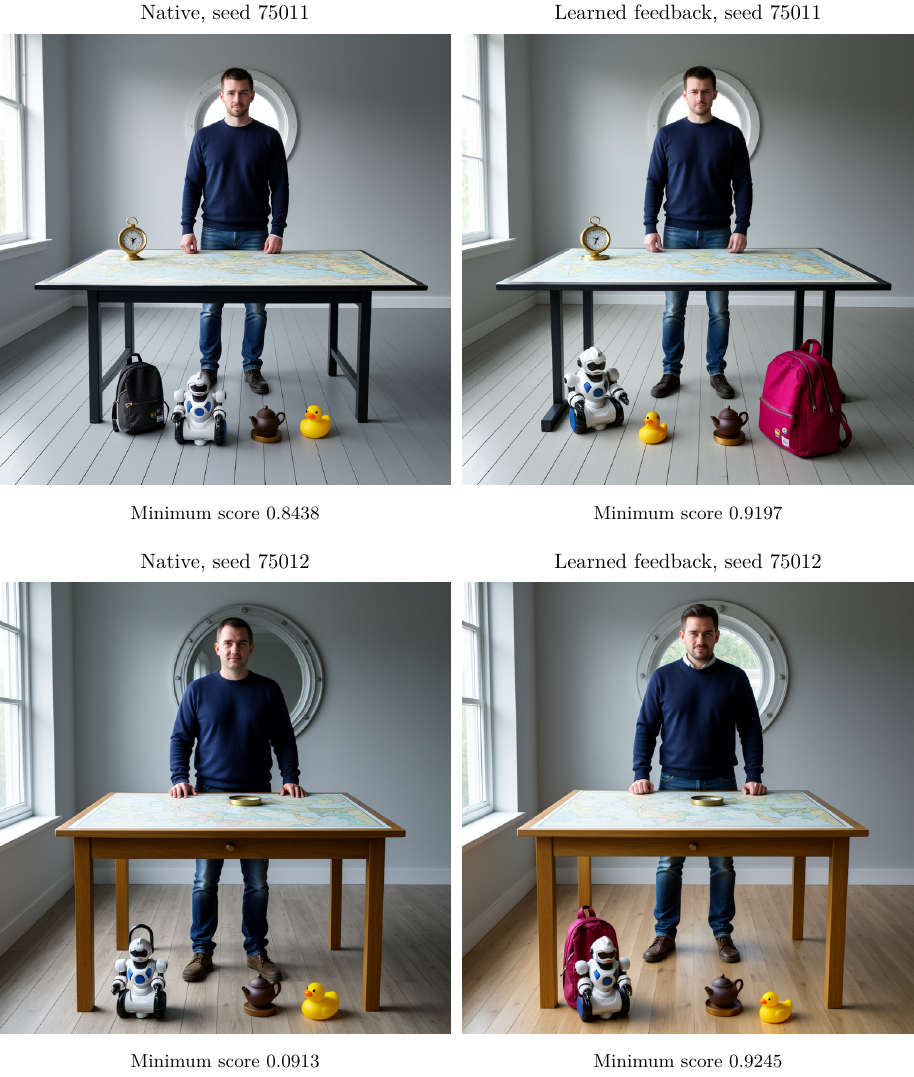}
\caption{Seeds 75011 and 75012: native joint conditioning (left) and learned feedback (right), with the same seed, prompt and photos in each row.}\end{figure*}
\clearpage

\begin{figure*}[p]\centering
\includegraphics{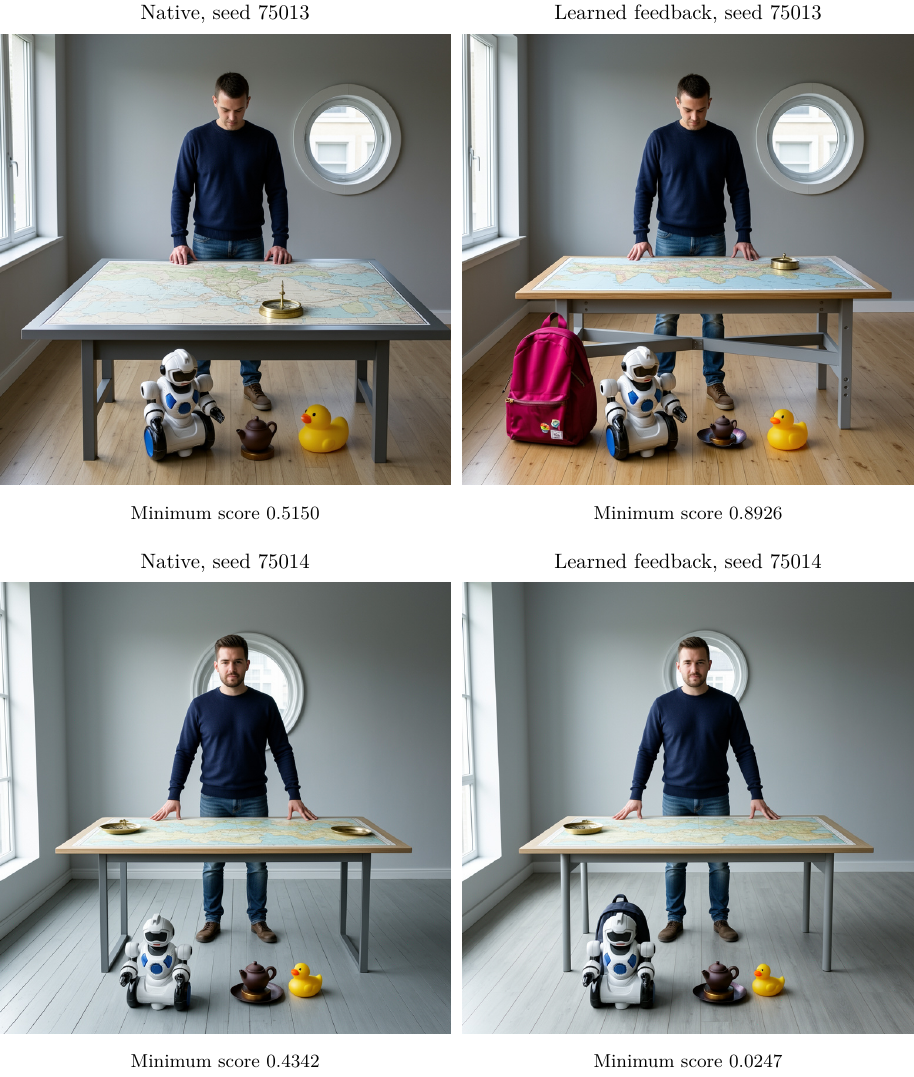}
\caption{Seeds 75013 and 75014: native joint conditioning (left) and learned feedback (right), with the same seed, prompt and photos in each row.}\end{figure*}
\clearpage

\begin{figure*}[p]\centering
\includegraphics{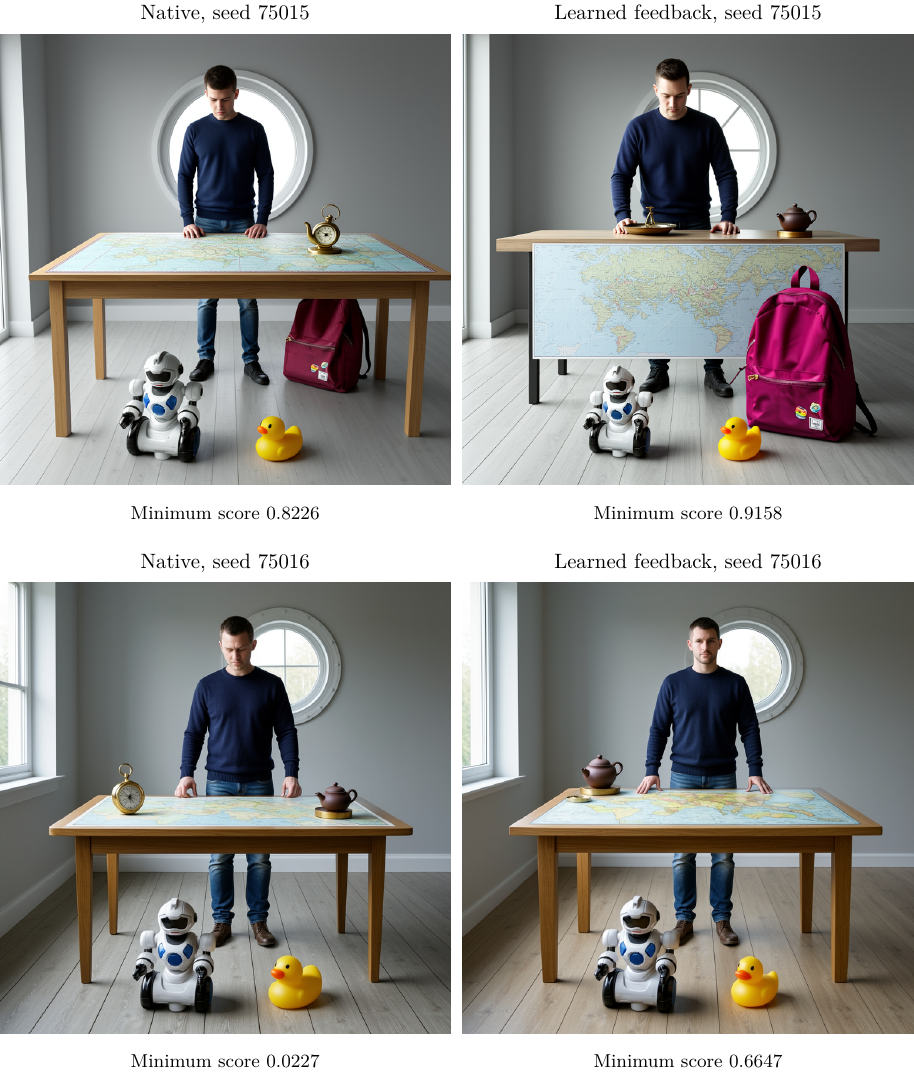}
\caption{Seeds 75015 and 75016: native joint conditioning (left) and learned feedback (right), with the same seed, prompt and photos in each row.}\end{figure*}
\clearpage

\begin{figure*}[p]\centering
\includegraphics{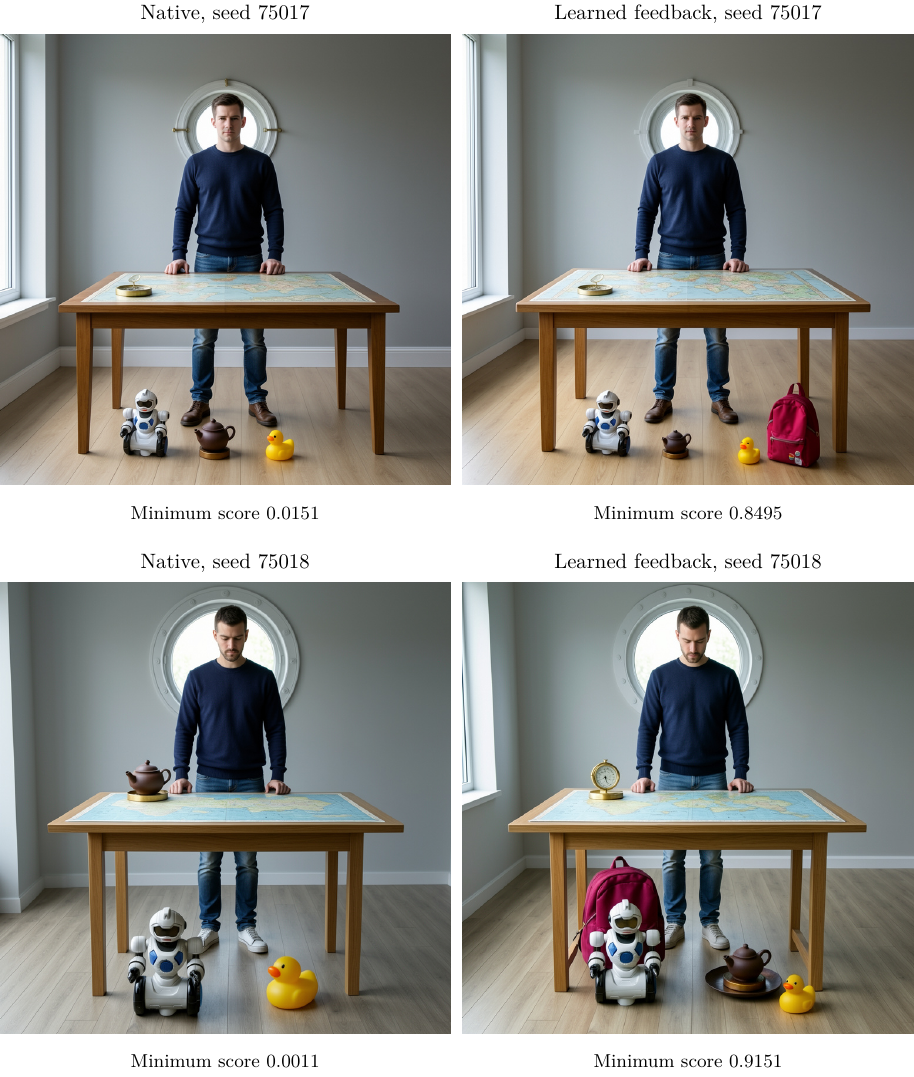}
\caption{Seeds 75017 and 75018: native joint conditioning (left) and learned feedback (right), with the same seed, prompt and photos in each row.}\end{figure*}
\clearpage

\begin{figure*}[p]\centering
\includegraphics{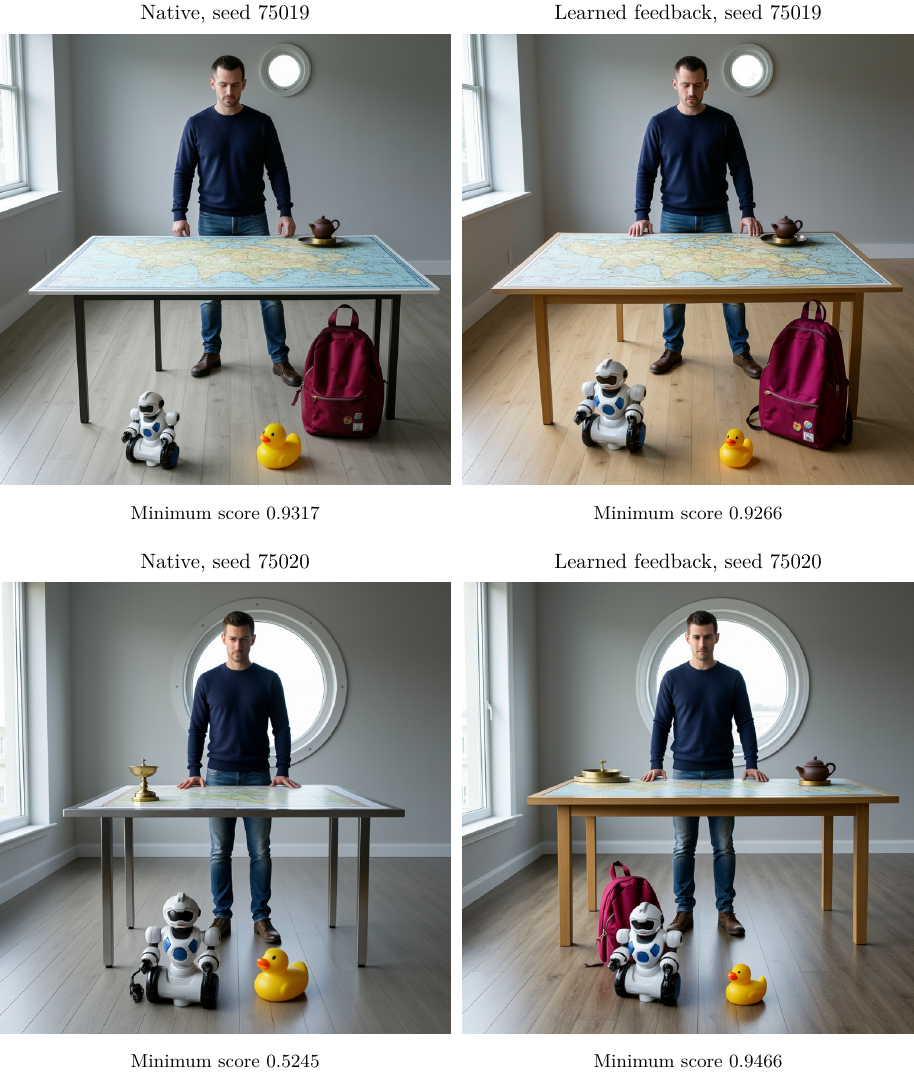}
\caption{Seeds 75019 and 75020: native joint conditioning (left) and learned feedback (right), with the same seed, prompt and photos in each row.}\end{figure*}
\clearpage
\subsection{Study II: single-photo composition on four scenes}
\label{app:atlas-initial}
The four photos in Figure~\ref{fig:reference-photos} define the objects used here and in Study I. ``Ours'' is single-photo composition. The middle
column is the same method without its attention mask, with the same
spatial weights, and the right column is LAMIC
(Appendix~\ref{app:comparators}). P, F and U in the captions mean pass,
fail and uncertain in the blind human ratings; a pass needs all four
objects to match their photos and no severe visual defect.

\begin{figure*}[htbp]\centering
\includegraphics[width=\textwidth]{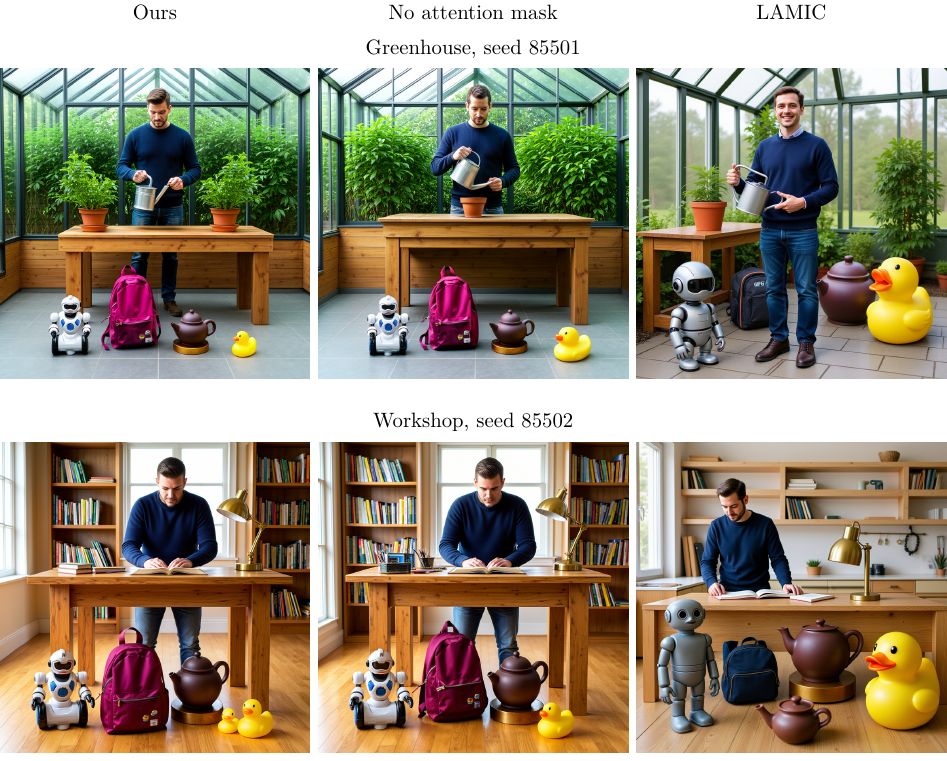}
\caption{Cases 1 and 2 of the four-scene test. Blind human ratings in column order: P / P / F (top), P / P / F (bottom).}\end{figure*}
\clearpage

\begin{figure*}[htbp]\centering
\includegraphics[width=\textwidth]{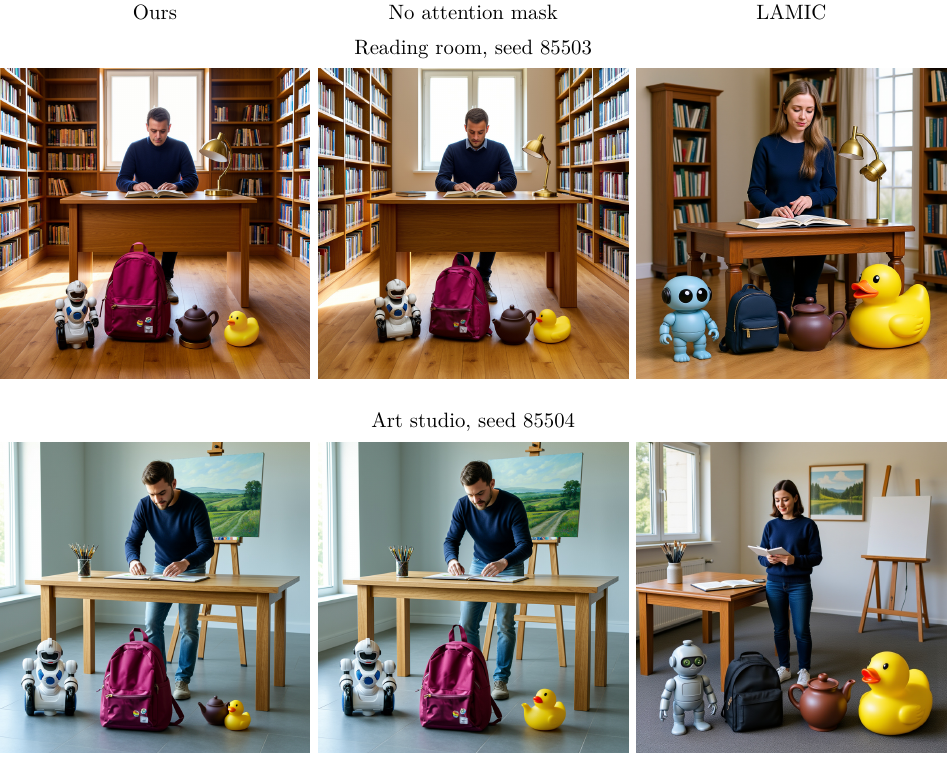}
\caption{Cases 3 and 4 of the four-scene test. Blind human ratings in column order: P / P / F (top), P / F / F (bottom).}\end{figure*}
\clearpage

\begin{figure*}[htbp]\centering
\includegraphics[width=\textwidth]{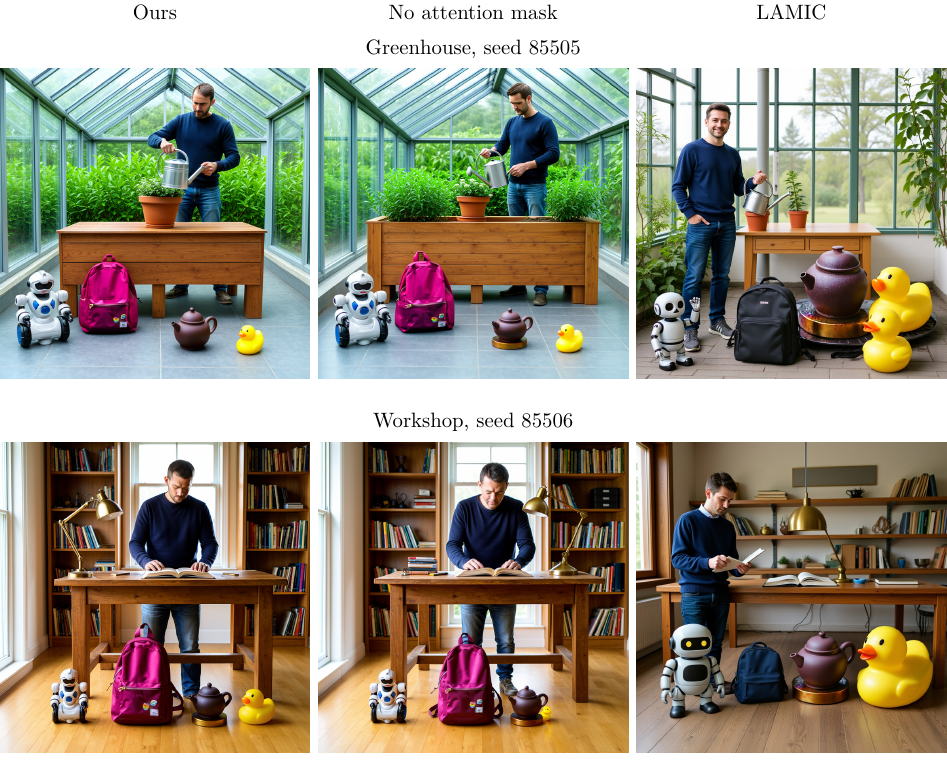}
\caption{Cases 5 and 6 of the four-scene test. Blind human ratings in column order: P / P / F (top), P / F / F (bottom).}\end{figure*}
\clearpage

\begin{figure*}[htbp]\centering
\includegraphics[width=\textwidth]{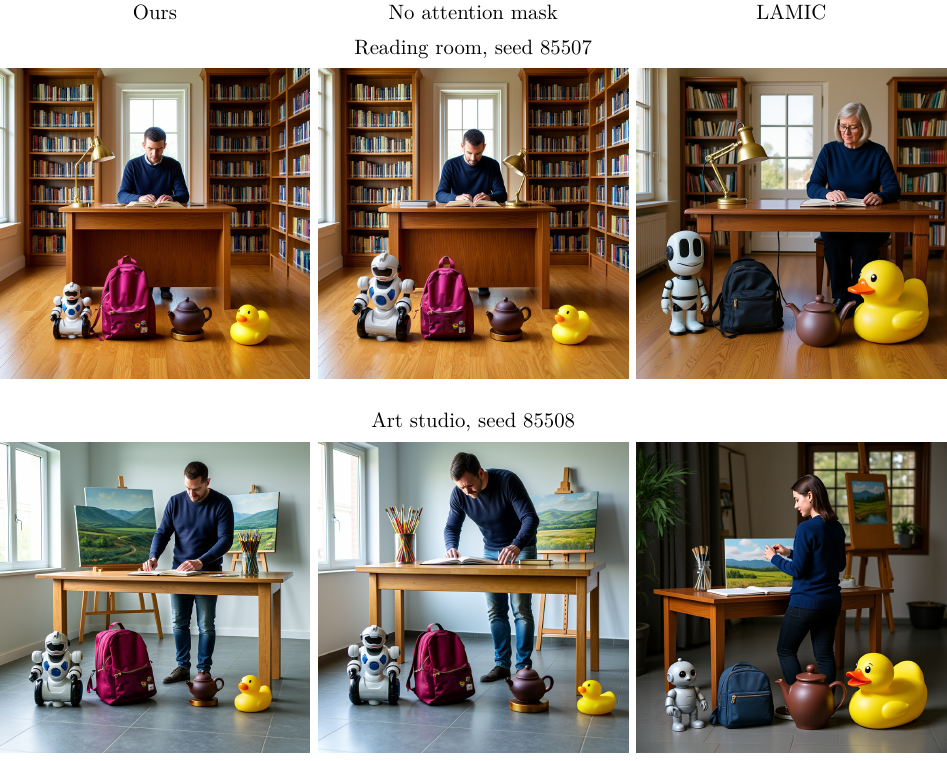}
\caption{Cases 7 and 8 of the four-scene test. Blind human ratings in column order: P / P / F (top), U / P / F (bottom).}\end{figure*}
\clearpage
\subsection{Study II: single-photo composition on all sixteen new photos}
\label{app:atlas-transfer}
Each page shows one set of four photos above the outputs for its two
scenes, which were fixed in advance. In each row the columns show
single-photo composition, native joint conditioning with all photos, and
regional fusion of full predictions with one photo, all on the same model
from the same initial latent (Appendix~\ref{app:comparators}).

The studio prompt asks for an artist and an easel, and the greenhouse
prompt for a greenhouse and a person; the objects also have requested
positions from left to right. Table~\ref{tab:transfer} reports success,
identity, scene and layout, and Table~\ref{tab:quartets} groups the
successes by photo set. The clock and the hair dryer shown enlarged in
the main text can be found here in the full scenes.

\begin{figure*}[htbp]\centering
\includegraphics[width=\textwidth]{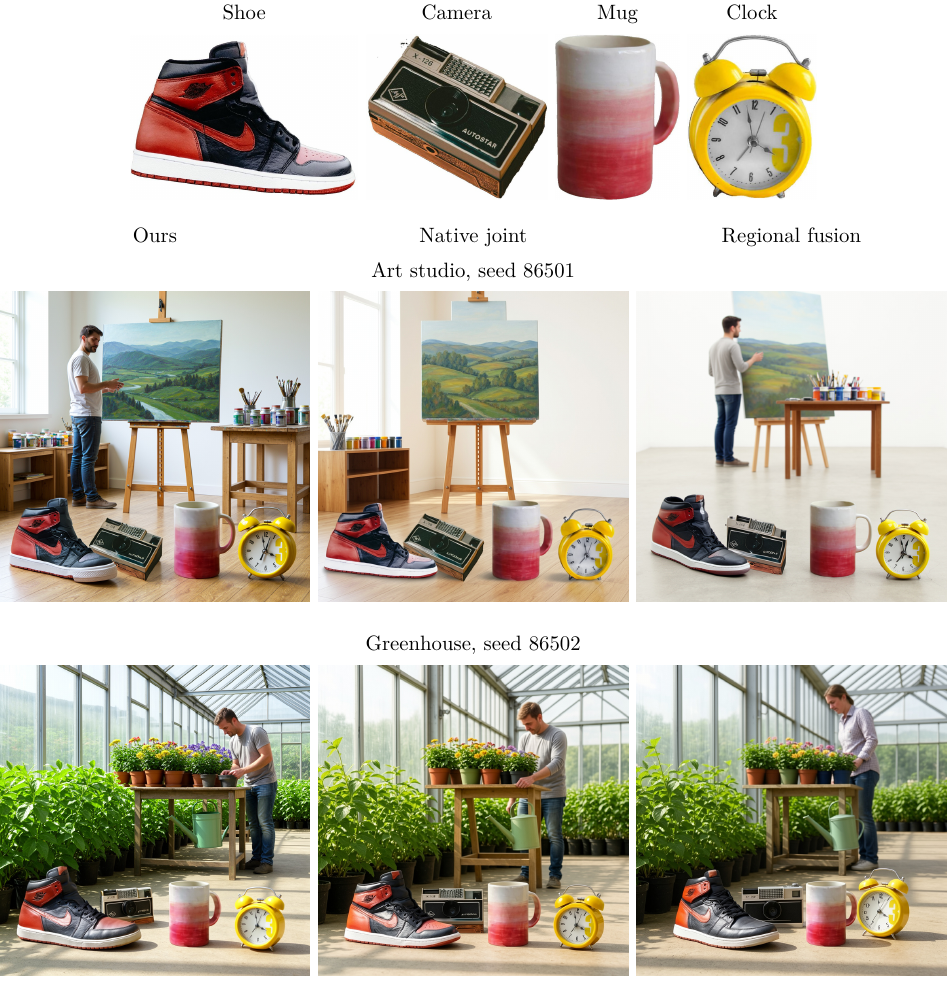}
\caption{New photo set 1: the four photos above the full outputs for the studio and greenhouse prompts. Each row compares single-photo composition, native joint conditioning and regional fusion from the same initial latent on the same model.}\end{figure*}
\clearpage

\begin{figure*}[htbp]\centering
\includegraphics[width=\textwidth]{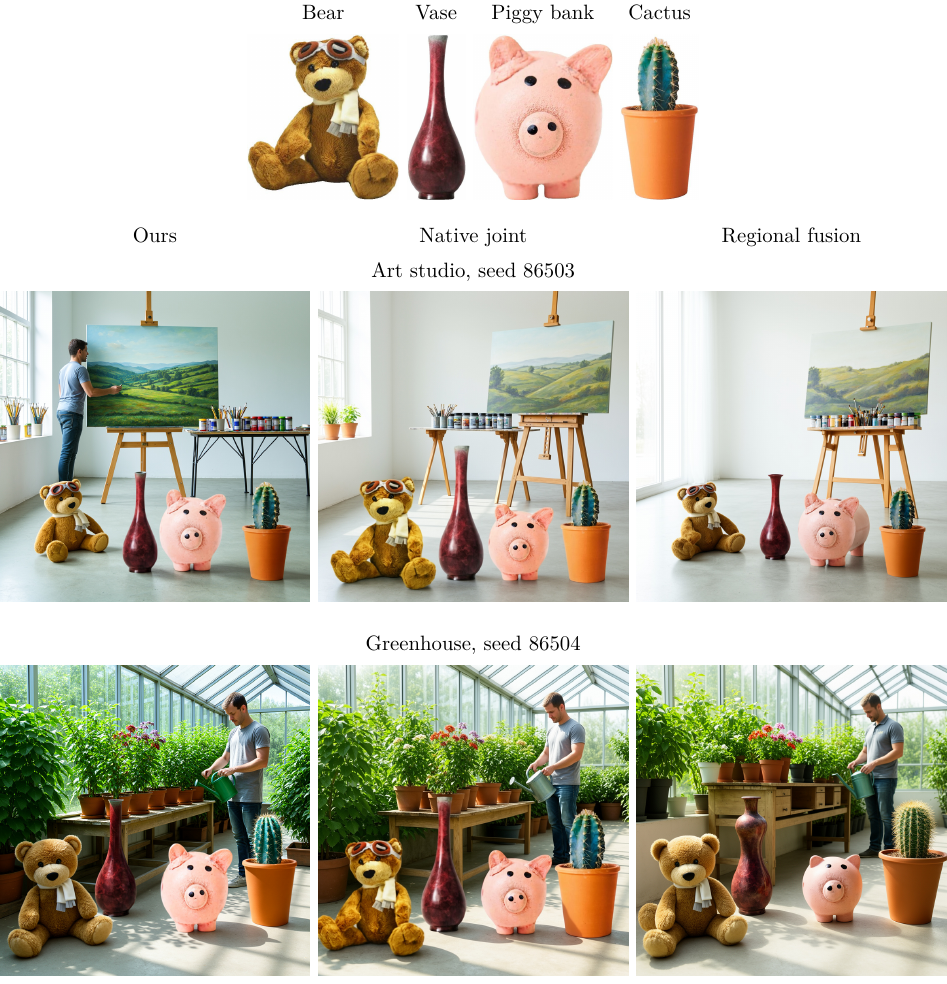}
\caption{New photo set 2: the four photos above the full outputs for the studio and greenhouse prompts. Each row compares single-photo composition, native joint conditioning and regional fusion from the same initial latent on the same model.}\end{figure*}
\clearpage

\begin{figure*}[htbp]\centering
\includegraphics[width=\textwidth]{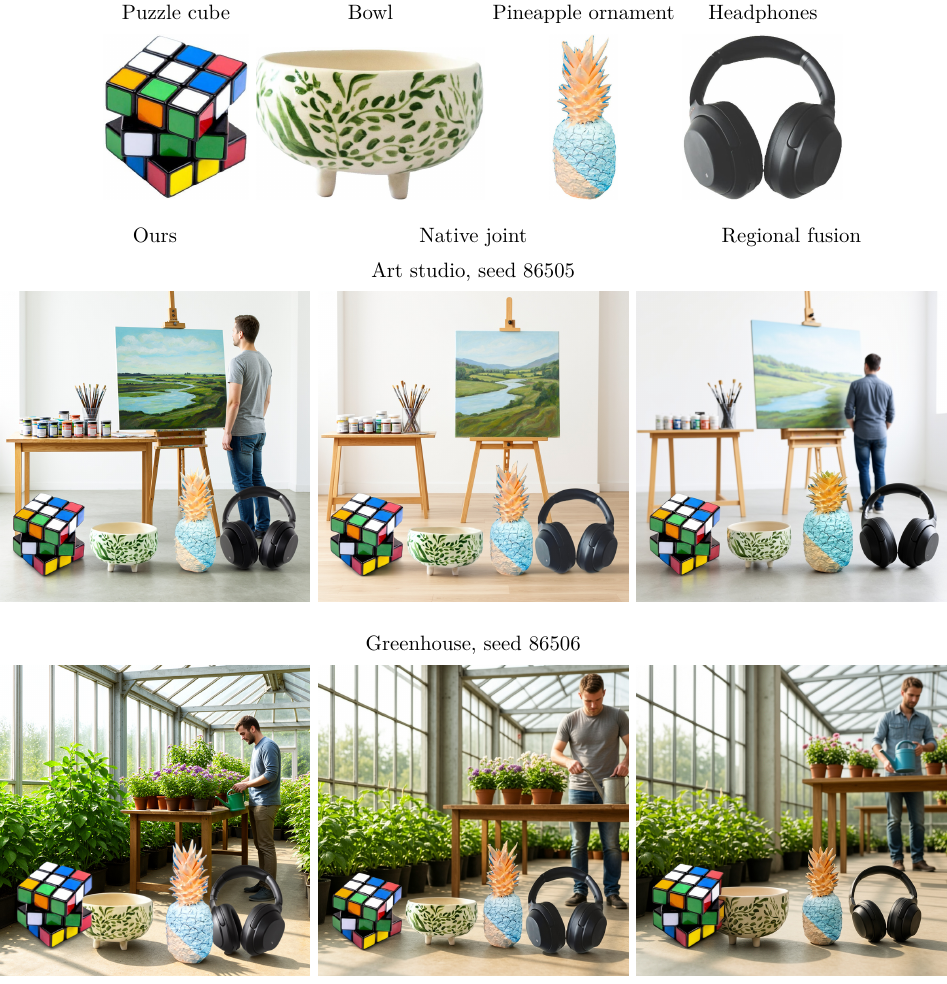}
\caption{New photo set 3: the four photos above the full outputs for the studio and greenhouse prompts. Each row compares single-photo composition, native joint conditioning and regional fusion from the same initial latent on the same model.}\end{figure*}
\clearpage

\begin{figure*}[htbp]\centering
\includegraphics[width=\textwidth]{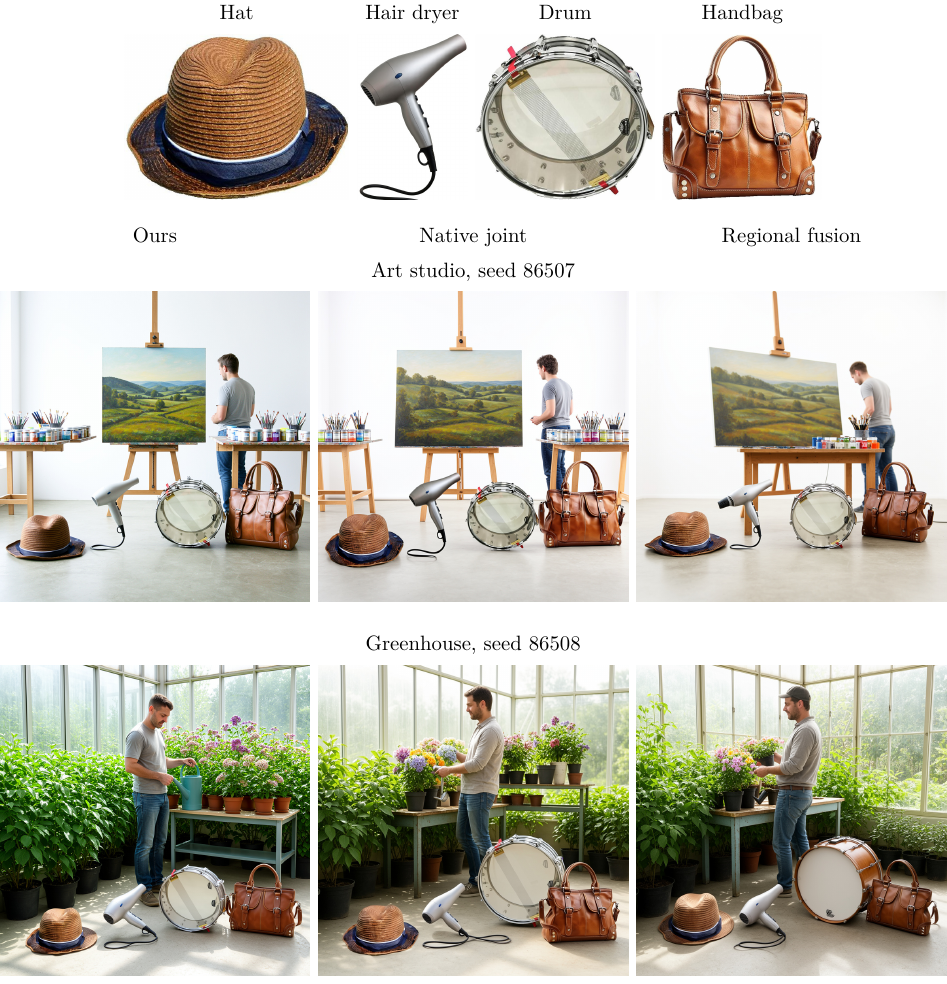}
\caption{New photo set 4: the four photos above the full outputs for the studio and greenhouse prompts. Each row compares single-photo composition, native joint conditioning and regional fusion from the same initial latent on the same model.}\end{figure*}
\clearpage

\subsection{Study I: all restarted requests}
\label{app:atlas-restart}
\begin{figure*}[htbp]\centering
\includegraphics[width=\textwidth]{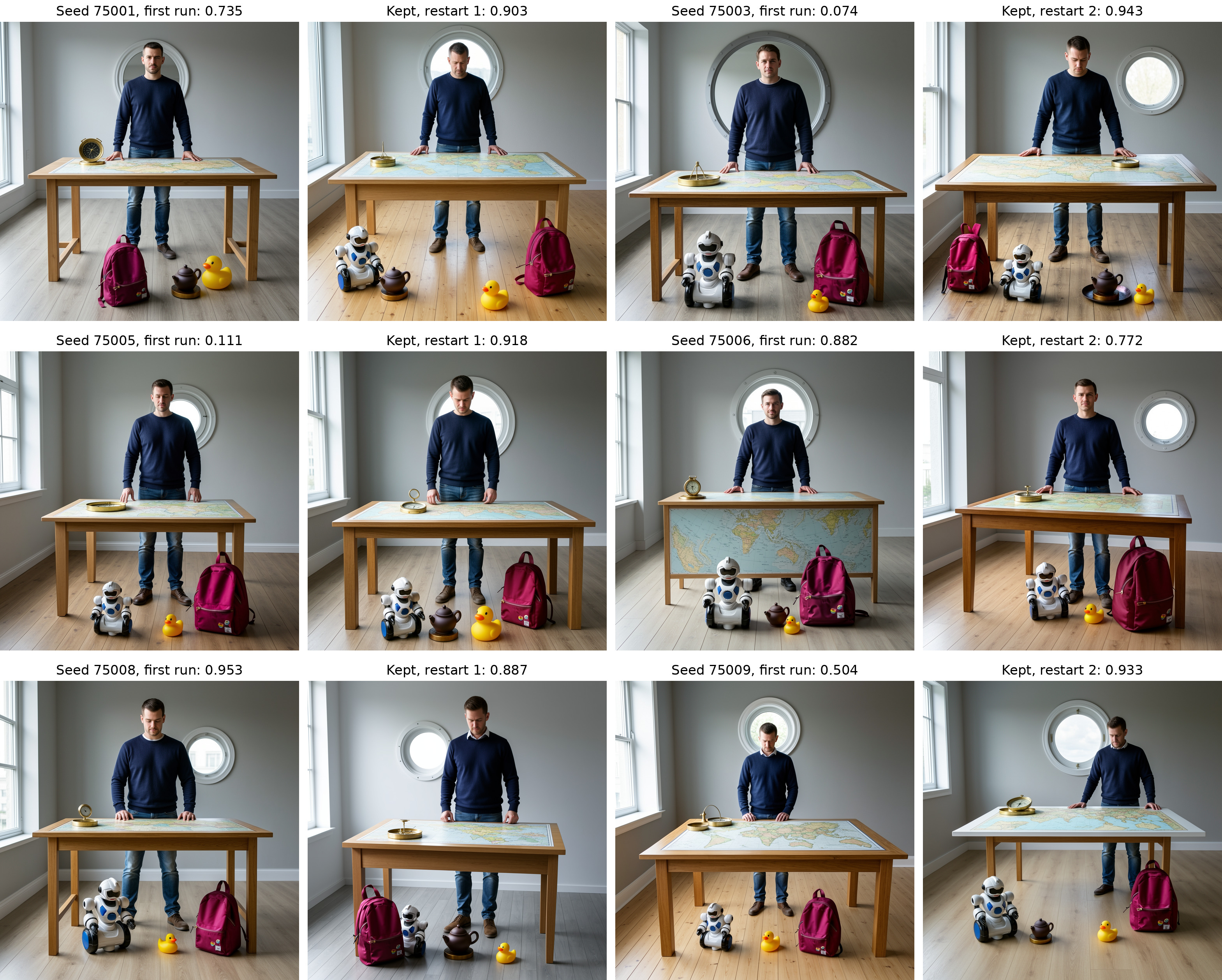}
\caption{Restarted requests 75001 to 75009: first run (left of each
pair) and kept run (right). Full, unedited images.}
\label{fig:restart-all-a}
\end{figure*}

\begin{figure*}[htbp]\centering
\includegraphics[width=\textwidth]{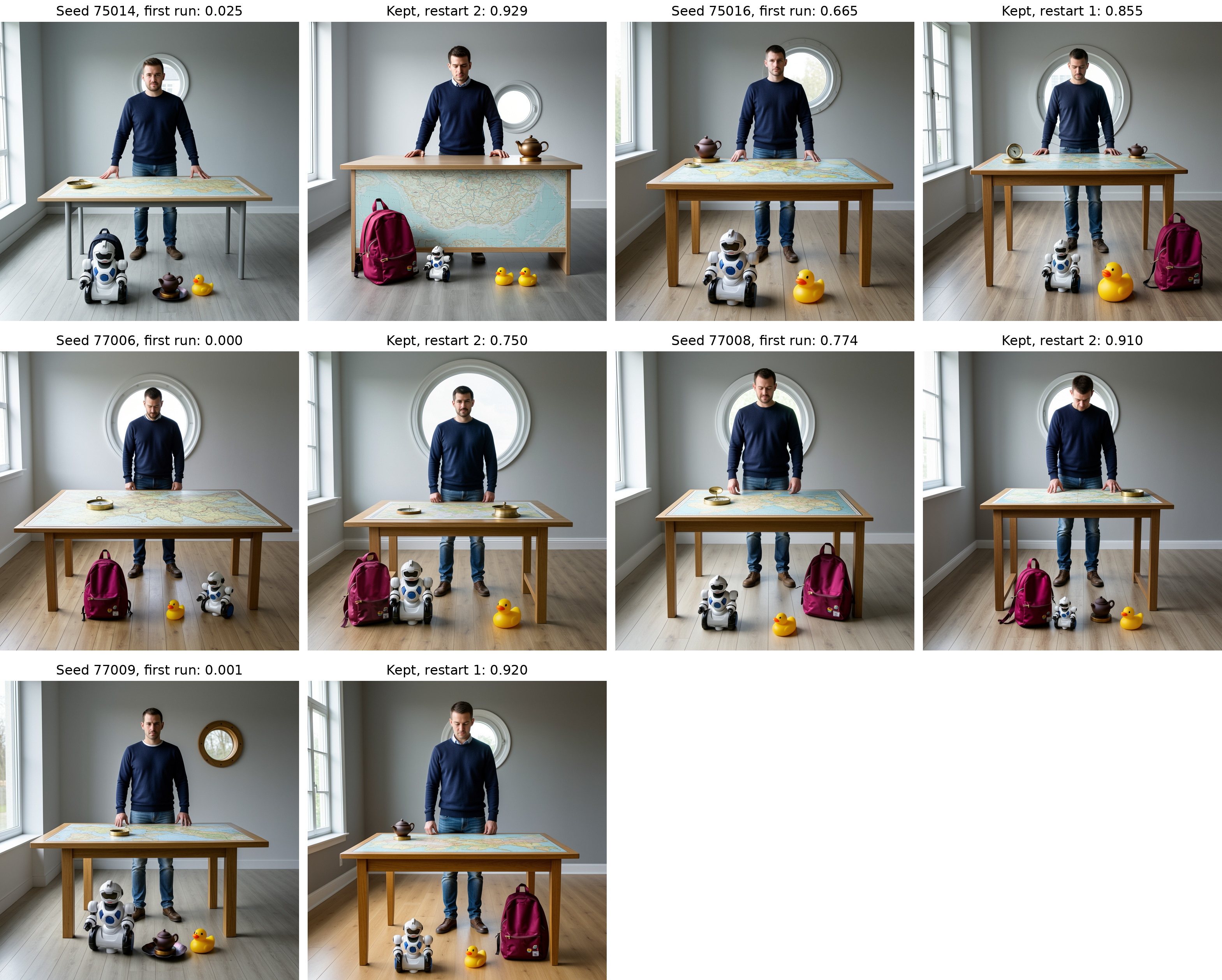}
\caption{Restarted requests 75014 to 77009: first run (left of each
pair) and kept run (right). Full, unedited images.}
\label{fig:restart-all-b}
\end{figure*}

Figures~\ref{fig:restart-all-a} and~\ref{fig:restart-all-b} show all
eleven restarted requests of Section~\ref{sec:restart}: the first run,
flagged at step 20, and the run that the rule keeps. The printed value is
the lowest of the four match scores of the final image
(Table~\ref{tab:restart-requests}).

\clearpage

\end{appendices}

\bibliography{references}

\begin{thebibliography}{}
\renewcommand{\doi}[1]{\url{https://doi.org/#1}}
\bibcommenthead

\bibitem [\protect \citeauthoryear {%
Avrahami%
, Aberman%
, Fried%
, Cohen-Or%
\BCBL {}\ \BBA {} Lischinski%
}{%
Avrahami%
\ \protect \BOthers {.}}{%
{\protect \APACyear {2023}}%
}]{%
breakascene}
\APACinsertmetastar {%
breakascene}%
\begin{APACrefauthors}%
Avrahami, O.%
, Aberman, K.%
, Fried, O.%
, Cohen-Or, D.%
\BCBL {} Lischinski, D.%
\end{APACrefauthors}%
\unskip\
\newblock
\APACrefYearMonthDay{2023}{}{}.
\newblock
{\BBOQ}\APACrefatitle {Break-A-Scene: Extracting Multiple Concepts from a
  Single Image} {Break-a-scene: Extracting multiple concepts from a single
  image}.{\BBCQ}
\newblock
 \APACrefbtitle {SIGGRAPH Asia 2023 Conference Papers.} {Siggraph asia 2023
  conference papers.}
\newblock
\APACaddressPublisher{New York, NY, USA}{Association for Computing Machinery}.
\newblock
\begin{APACrefURL} {https://doi.org/10.1145/3610548.3618154} \end{APACrefURL}
\PrintBackRefs{\CurrentBib}

\bibitem [\protect \citeauthoryear {%
Bansal%
\ \protect \BOthers {.}}{%
Bansal%
\ \protect \BOthers {.}}{%
{\protect \APACyear {2024}}%
}]{%
universalguidance}
\APACinsertmetastar {%
universalguidance}%
\begin{APACrefauthors}%
Bansal, A.%
, Chu, H\BHBI M.%
, Schwarzschild, A.%
, Sengupta, R.%
, Goldblum, M.%
, Geiping, J.%
\BCBL {} Goldstein, T.%
\end{APACrefauthors}%
\unskip\
\newblock
\APACrefYearMonthDay{2024}{}{}.
\newblock
{\BBOQ}\APACrefatitle {Universal Guidance for Diffusion Models} {Universal
  guidance for diffusion models}.{\BBCQ}
\newblock
 \APACrefbtitle {The Twelfth International Conference on Learning
  Representations.} {The twelfth international conference on learning
  representations.}
\newblock
\begin{APACrefURL} {https://openreview.net/forum?id=pzpWBbnwiJ}
  \end{APACrefURL}
\PrintBackRefs{\CurrentBib}

\bibitem [\protect \citeauthoryear {%
Bar-Tal%
, Yariv%
, Lipman%
\BCBL {}\ \BBA {} Dekel%
}{%
Bar-Tal%
\ \protect \BOthers {.}}{%
{\protect \APACyear {2023}}%
}]{%
multidiffusion}
\APACinsertmetastar {%
multidiffusion}%
\begin{APACrefauthors}%
Bar-Tal, O.%
, Yariv, L.%
, Lipman, Y.%
\BCBL {} Dekel, T.%
\end{APACrefauthors}%
\unskip\
\newblock
\APACrefYearMonthDay{2023}{}{}.
\newblock
{\BBOQ}\APACrefatitle {MultiDiffusion: Fusing Diffusion Paths for Controlled
  Image Generation} {Multidiffusion: Fusing diffusion paths for controlled
  image generation}.{\BBCQ}
\newblock
 \APACrefbtitle {International Conference on Machine Learning.} {International
  conference on machine learning.}
\newblock
\begin{APACrefURL} {https://api.semanticscholar.org/CorpusID:256900756}
  \end{APACrefURL}
\PrintBackRefs{\CurrentBib}

\bibitem [\protect \citeauthoryear {%
{Black Forest Labs}%
}{%
{Black Forest Labs}%
}{%
{\protect \APACyear {2025}}%
}]{%
flux}
\APACinsertmetastar {%
flux}%
\begin{APACrefauthors}%
{Black Forest Labs}%
\end{APACrefauthors}%
\unskip\
\newblock
\APACrefYearMonthDay{2025}{}{}.
\newblock
\APACrefbtitle {{FLUX.2: Frontier Visual Intelligence}.} {{FLUX.2: Frontier
  Visual Intelligence}.}
\newblock
\APAChowpublished {\url{https://bfl.ai/blog/flux-2}}.
\PrintBackRefs{\CurrentBib}

\bibitem [\protect \citeauthoryear {%
Chefer%
, Alaluf%
, Vinker%
, Wolf%
\BCBL {}\ \BBA {} Cohen-Or%
}{%
Chefer%
\ \protect \BOthers {.}}{%
{\protect \APACyear {2023}}%
}]{%
attendexcite}
\APACinsertmetastar {%
attendexcite}%
\begin{APACrefauthors}%
Chefer, H.%
, Alaluf, Y.%
, Vinker, Y.%
, Wolf, L.%
\BCBL {} Cohen-Or, D.%
\end{APACrefauthors}%
\unskip\
\newblock
\APACrefYearMonthDay{2023}{07}{}.
\newblock
{\BBOQ}\APACrefatitle {Attend-and-Excite: Attention-Based Semantic Guidance for
  Text-to-Image Diffusion Models} {Attend-and-excite: Attention-based semantic
  guidance for text-to-image diffusion models}.{\BBCQ}
\newblock
\APACjournalVolNumPages{ACM Transactions on Graphics}{42}{}{1-10,}
\newblock
\begin{APACrefDOI} \doi{10.1145/3592116} \end{APACrefDOI}
\newblock

\newblock

\PrintBackRefs{\CurrentBib}

\bibitem [\protect \citeauthoryear {%
A.~Chen%
\ \protect \BOthers {.}}{%
A.~Chen%
\ \protect \BOthers {.}}{%
{\protect \APACyear {2024}}%
}]{%
regionalprompting}
\APACinsertmetastar {%
regionalprompting}%
\begin{APACrefauthors}%
Chen, A.%
, Xu, J.%
, Zheng, W.%
, Dai, G.%
, Wang, Y.%
, Zhang, R.%
\BDBL {}Zhang, S.%
\end{APACrefauthors}%
\unskip\
\newblock
\APACrefYearMonthDay{2024}{}{}.
\newblock
\APACrefbtitle {Training-free Regional Prompting for Diffusion Transformers.}
  {Training-free regional prompting for diffusion transformers.}
\newblock
\begin{APACrefURL} {https://arxiv.org/abs/2411.02395} \end{APACrefURL}
\PrintBackRefs{\CurrentBib}

\bibitem [\protect \citeauthoryear {%
Y.~Chen%
\ \protect \BOthers {.}}{%
Y.~Chen%
\ \protect \BOthers {.}}{%
{\protect \APACyear {2025}}%
}]{%
lamic}
\APACinsertmetastar {%
lamic}%
\begin{APACrefauthors}%
Chen, Y.%
, Ma, Z.%
, Wang, J.%
, Kang, K.%
, Yao, S.%
\BCBL {} Zhang, W.%
\end{APACrefauthors}%
\unskip\
\newblock
\APACrefYearMonthDay{2025}{}{}.
\newblock
\APACrefbtitle {LAMIC: Layout-Aware Multi-Image Composition via Scalability of
  Multimodal Diffusion Transformer.} {Lamic: Layout-aware multi-image
  composition via scalability of multimodal diffusion transformer.}
\newblock
\begin{APACrefURL} {https://arxiv.org/abs/2508.00477} \end{APACrefURL}
\PrintBackRefs{\CurrentBib}

\bibitem [\protect \citeauthoryear {%
Dahary%
, Patashnik%
, Aberman%
\BCBL {}\ \BBA {} Cohen-Or%
}{%
Dahary%
\ \protect \BOthers {.}}{%
{\protect \APACyear {2025}}%
}]{%
boundedattention}
\APACinsertmetastar {%
boundedattention}%
\begin{APACrefauthors}%
Dahary, O.%
, Patashnik, O.%
, Aberman, K.%
\BCBL {} Cohen-Or, D.%
\end{APACrefauthors}%
\unskip\
\newblock
\APACrefYearMonthDay{2025}{}{}.
\newblock
{\BBOQ}\APACrefatitle {Be Yourself: Bounded Attention for Multi-subject
  Text-to-Image Generation} {Be yourself: Bounded attention for multi-subject
  text-to-image generation}.{\BBCQ}
\newblock
 A.~Leonardis, E.~Ricci, S.~Roth, O.~Russakovsky, T.~Sattler\BCBL {}\ \BBA {}
  G.~Varol\ (\BEDS), \APACrefbtitle {Computer Vision -- ECCV 2024} {Computer
  vision -- eccv 2024}\ (\BPGS\ 432--448).
\newblock
\APACaddressPublisher{Cham}{Springer Nature Switzerland}.
\PrintBackRefs{\CurrentBib}

\bibitem [\protect \citeauthoryear {%
Epstein%
, Jabri%
, Poole%
, Efros%
\BCBL {}\ \BBA {} Holynski%
}{%
Epstein%
\ \protect \BOthers {.}}{%
{\protect \APACyear {2023}}%
}]{%
selfguidance}
\APACinsertmetastar {%
selfguidance}%
\begin{APACrefauthors}%
Epstein, D.%
, Jabri, A.%
, Poole, B.%
, Efros, A.%
\BCBL {} Holynski, A.%
\end{APACrefauthors}%
\unskip\
\newblock
\APACrefYearMonthDay{2023}{}{}.
\newblock
{\BBOQ}\APACrefatitle {Diffusion Self-Guidance for Controllable Image
  Generation} {Diffusion self-guidance for controllable image
  generation}.{\BBCQ}
\newblock
 A.~Oh, T.~Naumann, A.~Globerson, K.~Saenko, M.~Hardt\BCBL {}\ \BBA {}
  S.~Levine\ (\BEDS), \APACrefbtitle {Advances in Neural Information Processing
  Systems} {Advances in neural information processing systems}\ (\BVOL~36,
  \BPGS\ 16222--16239).
\newblock
\APACaddressPublisher{}{Curran Associates, Inc.}
\newblock
\begin{APACrefURL}
  {https://proceedings.neurips.cc/paper_files/paper/2023/file/3469b211b829b39d2b0cfd3b880a869c-Paper-Conference.pdf}
  \end{APACrefURL}
\PrintBackRefs{\CurrentBib}

\bibitem [\protect \citeauthoryear {%
Eyring%
, Karthik%
, Roth%
, Dosovitskiy%
\BCBL {}\ \BBA {} Akata%
}{%
Eyring%
\ \protect \BOthers {.}}{%
{\protect \APACyear {2024}}%
}]{%
reno}
\APACinsertmetastar {%
reno}%
\begin{APACrefauthors}%
Eyring, L.%
, Karthik, S.%
, Roth, K.%
, Dosovitskiy, A.%
\BCBL {} Akata, Z.%
\end{APACrefauthors}%
\unskip\
\newblock
\APACrefYearMonthDay{2024}{}{}.
\newblock
{\BBOQ}\APACrefatitle {ReNO: Enhancing One-step Text-to-Image Models through
  Reward-based Noise Optimization} {Reno: Enhancing one-step text-to-image
  models through reward-based noise optimization}.{\BBCQ}
\newblock
\APACjournalVolNumPages{Neural Information Processing Systems (NeurIPS)}{}{}{,}
\newblock

\newblock

\PrintBackRefs{\CurrentBib}

\bibitem [\protect \citeauthoryear {%
Fan%
, Xue%
, Zhang%
\BCBL {}\ \BBA {} Chen%
}{%
Fan%
\ \protect \BOthers {.}}{%
{\protect \APACyear {2024}}%
}]{%
refdrop}
\APACinsertmetastar {%
refdrop}%
\begin{APACrefauthors}%
Fan, J.%
, Xue, H.%
, Zhang, Q.%
\BCBL {} Chen, Y.%
\end{APACrefauthors}%
\unskip\
\newblock
\APACrefYearMonthDay{2024}{}{}.
\newblock
{\BBOQ}\APACrefatitle {RefDrop: Controllable Consistency in Image or Video
  Generation via Reference Feature Guidance} {Refdrop: Controllable consistency
  in image or video generation via reference feature guidance}.{\BBCQ}
\newblock
 A.~Globerson\ \BOthers {.}\ (\BEDS), \APACrefbtitle {Advances in Neural
  Information Processing Systems} {Advances in neural information processing
  systems}\ (\BVOL~37, \BPGS\ 33602--33637).
\newblock
\APACaddressPublisher{}{Curran Associates, Inc.}
\newblock
\begin{APACrefURL}
  {https://proceedings.neurips.cc/paper_files/paper/2024/file/3b057de5a2e38bd8fa10201866c20dbf-Paper-Conference.pdf}
  \end{APACrefURL}
\PrintBackRefs{\CurrentBib}

\bibitem [\protect \citeauthoryear {%
Gaintseva%
\ \protect \BOthers {.}}{%
Gaintseva%
\ \protect \BOthers {.}}{%
{\protect \APACyear {2026}}%
}]{%
casteer}
\APACinsertmetastar {%
casteer}%
\begin{APACrefauthors}%
Gaintseva, T.%
, Oncescu, A\BHBI M.%
, Ma, C.%
, Liu, Z.%
, Benning, M.%
, Slabaugh, G.%
\BDBL {}Elezi, I.%
\end{APACrefauthors}%
\unskip\
\newblock
\APACrefYearMonthDay{2026}{}{}.
\newblock
{\BBOQ}\APACrefatitle {{CAS}teer: Cross-Attention Steering for Controllable
  Concept Erasure} {{CAS}teer: Cross-attention steering for controllable
  concept erasure}.{\BBCQ}
\newblock
 \APACrefbtitle {The Fourteenth International Conference on Learning
  Representations.} {The fourteenth international conference on learning
  representations.}
\newblock
\begin{APACrefURL} {https://openreview.net/forum?id=6D5Odqol1B}
  \end{APACrefURL}
\PrintBackRefs{\CurrentBib}

\bibitem [\protect \citeauthoryear {%
Gilmer%
, Schoenholz%
, Riley%
, Vinyals%
\BCBL {}\ \BBA {} Dahl%
}{%
Gilmer%
\ \protect \BOthers {.}}{%
{\protect \APACyear {2017}}%
}]{%
messagepassing}
\APACinsertmetastar {%
messagepassing}%
\begin{APACrefauthors}%
Gilmer, J.%
, Schoenholz, S.S.%
, Riley, P.F.%
, Vinyals, O.%
\BCBL {} Dahl, G.E.%
\end{APACrefauthors}%
\unskip\
\newblock
\APACrefYearMonthDay{2017}{06--11 Aug}{}.
\newblock
{\BBOQ}\APACrefatitle {Neural Message Passing for Quantum Chemistry} {Neural
  message passing for quantum chemistry}.{\BBCQ}
\newblock
 D.~Precup\ \BBA {} Y.W.~Teh\ (\BEDS), \APACrefbtitle {Proceedings of the 34th
  International Conference on Machine Learning} {Proceedings of the 34th
  international conference on machine learning}\ (\BVOL~70, \BPGS\ 1263--1272).
\newblock
\APACaddressPublisher{}{PMLR}.
\newblock
\begin{APACrefURL} {https://proceedings.mlr.press/v70/gilmer17a.html}
  \end{APACrefURL}
\PrintBackRefs{\CurrentBib}

\bibitem [\protect \citeauthoryear {%
Gu%
\ \protect \BOthers {.}}{%
Gu%
\ \protect \BOthers {.}}{%
{\protect \APACyear {2023}}%
}]{%
mixofshow}
\APACinsertmetastar {%
mixofshow}%
\begin{APACrefauthors}%
Gu, Y.%
, Wang, X.%
, Wu, J.Z.%
, Shi, Y.%
, Chen, Y.%
, Fan, Z.%
\BDBL {}Shou, M.Z.%
\end{APACrefauthors}%
\unskip\
\newblock
\APACrefYearMonthDay{2023}{}{}.
\newblock
\APACrefbtitle {Mix-of-Show: Decentralized Low-Rank Adaptation for
  Multi-Concept Customization of Diffusion Models.} {Mix-of-show: Decentralized
  low-rank adaptation for multi-concept customization of diffusion models.}
\newblock
\begin{APACrefURL} {https://arxiv.org/abs/2305.18292} \end{APACrefURL}
\PrintBackRefs{\CurrentBib}

\bibitem [\protect \citeauthoryear {%
Ho%
, Jain%
\BCBL {}\ \BBA {} Abbeel%
}{%
Ho%
\ \protect \BOthers {.}}{%
{\protect \APACyear {2020}}%
}]{%
ddpm}
\APACinsertmetastar {%
ddpm}%
\begin{APACrefauthors}%
Ho, J.%
, Jain, A.%
\BCBL {} Abbeel, P.%
\end{APACrefauthors}%
\unskip\
\newblock
\APACrefYearMonthDay{2020}{}{}.
\newblock
\APACrefbtitle {Denoising Diffusion Probabilistic Models.} {Denoising diffusion
  probabilistic models.}
\newblock
\begin{APACrefURL} {https://arxiv.org/abs/2006.11239} \end{APACrefURL}
\PrintBackRefs{\CurrentBib}

\bibitem [\protect \citeauthoryear {%
Ho%
\ \BBA {} Salimans%
}{%
Ho%
\ \BBA {} Salimans%
}{%
{\protect \APACyear {2022}}%
}]{%
cfg}
\APACinsertmetastar {%
cfg}%
\begin{APACrefauthors}%
Ho, J.%
\BCBT {}\ \BBA {} Salimans, T.%
\end{APACrefauthors}%
\unskip\
\newblock
\APACrefYearMonthDay{2022}{}{}.
\newblock
\APACrefbtitle {Classifier-Free Diffusion Guidance.} {Classifier-free diffusion
  guidance.}
\newblock
\begin{APACrefURL} {https://arxiv.org/abs/2207.12598} \end{APACrefURL}
\PrintBackRefs{\CurrentBib}

\bibitem [\protect \citeauthoryear {%
Holm%
}{%
Holm%
}{%
{\protect \APACyear {1979}}%
}]{%
holm}
\APACinsertmetastar {%
holm}%
\begin{APACrefauthors}%
Holm, S.%
\end{APACrefauthors}%
\unskip\
\newblock
\APACrefYearMonthDay{1979}{}{}.
\newblock
{\BBOQ}\APACrefatitle {A Simple Sequentially Rejective Multiple Test Procedure}
  {A simple sequentially rejective multiple test procedure}.{\BBCQ}
\newblock
\APACjournalVolNumPages{Scandinavian Journal of Statistics}{6}{2}{65--70,}
\newblock
\begin{APACrefURL} [{2026-10-26}]{http://www.jstor.org/stable/4615733}
  \end{APACrefURL}
\newblock

\newblock

\PrintBackRefs{\CurrentBib}

\bibitem [\protect \citeauthoryear {%
Koulischer%
, Handke%
, Deleu%
, Demeester%
\BCBL {}\ \BBA {} Ambrogioni%
}{%
Koulischer%
\ \protect \BOthers {.}}{%
{\protect \APACyear {2025}}%
}]{%
feedback}
\APACinsertmetastar {%
feedback}%
\begin{APACrefauthors}%
Koulischer, F.%
, Handke, F.%
, Deleu, J.%
, Demeester, T.%
\BCBL {} Ambrogioni, L.%
\end{APACrefauthors}%
\unskip\
\newblock
\APACrefYearMonthDay{2025}{}{}.
\newblock
{\BBOQ}\APACrefatitle {Feedback Guidance of Diffusion Models} {Feedback
  guidance of diffusion models}.{\BBCQ}
\newblock
 D.~Belgrave\ \BOthers {.}\ (\BEDS), \APACrefbtitle {Advances in Neural
  Information Processing Systems} {Advances in neural information processing
  systems}\ (\BVOLS\ 38, Main Conference, \BPGS\ 80482--80513).
\newblock
\APACaddressPublisher{}{Curran Associates, Inc.}
\newblock
\begin{APACrefURL}
  {https://proceedings.neurips.cc/paper_files/paper/2025/file/73c90c0c16fe835bc58a815d4a8f28be-Paper-Conference.pdf}
  \end{APACrefURL}
\PrintBackRefs{\CurrentBib}

\bibitem [\protect \citeauthoryear {%
Kumari%
, Zhang%
, Zhang%
, Shechtman%
\BCBL {}\ \BBA {} Zhu%
}{%
Kumari%
\ \protect \BOthers {.}}{%
{\protect \APACyear {2023}}%
}]{%
customdiffusion}
\APACinsertmetastar {%
customdiffusion}%
\begin{APACrefauthors}%
Kumari, N.%
, Zhang, B.%
, Zhang, R.%
, Shechtman, E.%
\BCBL {} Zhu, J\BHBI Y.%
\end{APACrefauthors}%
\unskip\
\newblock
\APACrefYearMonthDay{2023}{}{}.
\newblock
{\BBOQ}\APACrefatitle {Multi-Concept Customization of Text-to-Image Diffusion}
  {Multi-concept customization of text-to-image diffusion}.{\BBCQ}
\newblock
 \APACrefbtitle {CVPR.} {Cvpr.}
\PrintBackRefs{\CurrentBib}

\bibitem [\protect \citeauthoryear {%
Li%
\ \protect \BOthers {.}}{%
Li%
\ \protect \BOthers {.}}{%
{\protect \APACyear {2023}}%
}]{%
gligen}
\APACinsertmetastar {%
gligen}%
\begin{APACrefauthors}%
Li, Y.%
, Liu, H.%
, Wu, Q.%
, Mu, F.%
, Yang, J.%
, Gao, J.%
\BDBL {}Lee, Y.J.%
\end{APACrefauthors}%
\unskip\
\newblock
\APACrefYearMonthDay{2023}{{\APACmonth{06}}}{}.
\newblock
{\BBOQ}\APACrefatitle {{ GLIGEN: Open-Set Grounded Text-to-Image Generation }}
  {{ GLIGEN: Open-Set Grounded Text-to-Image Generation }}.{\BBCQ}
\newblock
 \APACrefbtitle {2023 IEEE/CVF Conference on Computer Vision and Pattern
  Recognition (CVPR)} {2023 ieee/cvf conference on computer vision and pattern
  recognition (cvpr)}\ (\BPG~22511-22521).
\newblock
\APACaddressPublisher{Los Alamitos, CA, USA}{IEEE Computer Society}.
\newblock
\begin{APACrefURL}
  {https://doi.ieeecomputersociety.org/10.1109/CVPR52729.2023.02156}
  \end{APACrefURL}
\PrintBackRefs{\CurrentBib}

\bibitem [\protect \citeauthoryear {%
Lipman%
, Chen%
, Ben-Hamu%
, Nickel%
\BCBL {}\ \BBA {} Le%
}{%
Lipman%
\ \protect \BOthers {.}}{%
{\protect \APACyear {2023}}%
}]{%
flowmatching}
\APACinsertmetastar {%
flowmatching}%
\begin{APACrefauthors}%
Lipman, Y.%
, Chen, R.T.Q.%
, Ben-Hamu, H.%
, Nickel, M.%
\BCBL {} Le, M.%
\end{APACrefauthors}%
\unskip\
\newblock
\APACrefYearMonthDay{2023}{}{}.
\newblock
{\BBOQ}\APACrefatitle {{Flow Matching for Generative Modeling}} {{Flow Matching
  for Generative Modeling}}.{\BBCQ}
\newblock
 \APACrefbtitle {International Conference on Learning Representations.}
  {International conference on learning representations.}
\newblock
\begin{APACrefURL} {https://mlanthology.org/iclr/2023/lipman2023iclr-flow/}
  \end{APACrefURL}
\PrintBackRefs{\CurrentBib}

\bibitem [\protect \citeauthoryear {%
Liu%
, Li%
, Du%
, Torralba%
\BCBL {}\ \BBA {} Tenenbaum%
}{%
Liu%
\ \protect \BOthers {.}}{%
{\protect \APACyear {2023}}%
}]{%
composable}
\APACinsertmetastar {%
composable}%
\begin{APACrefauthors}%
Liu, N.%
, Li, S.%
, Du, Y.%
, Torralba, A.%
\BCBL {} Tenenbaum, J.B.%
\end{APACrefauthors}%
\unskip\
\newblock
\APACrefYearMonthDay{2023}{}{}.
\newblock
\APACrefbtitle {Compositional Visual Generation with Composable Diffusion
  Models.} {Compositional visual generation with composable diffusion models.}
\newblock
\begin{APACrefURL} {https://arxiv.org/abs/2206.01714} \end{APACrefURL}
\PrintBackRefs{\CurrentBib}

\bibitem [\protect \citeauthoryear {%
Ma%
\ \protect \BOthers {.}}{%
Ma%
\ \protect \BOthers {.}}{%
{\protect \APACyear {2025}}%
}]{%
inferencescaling}
\APACinsertmetastar {%
inferencescaling}%
\begin{APACrefauthors}%
Ma, N.%
, Tong, S.%
, Jia, H.%
, Hu, H.%
, Su, Y\BHBI C.%
, Zhang, M.%
\BDBL {}others%
\end{APACrefauthors}%
\unskip\
\newblock
\APACrefYearMonthDay{2025}{}{}.
\newblock
{\BBOQ}\APACrefatitle {Scaling inference time compute for diffusion models}
  {Scaling inference time compute for diffusion models}.{\BBCQ}
\newblock
 \APACrefbtitle {2025 IEEE/CVF Conference on Computer Vision and Pattern
  Recognition (CVPR)} {2025 ieee/cvf conference on computer vision and pattern
  recognition (cvpr)}\ (\BPGS\ 2523--2534).
\PrintBackRefs{\CurrentBib}

\bibitem [\protect \citeauthoryear {%
Oquab%
\ \protect \BOthers {.}}{%
Oquab%
\ \protect \BOthers {.}}{%
{\protect \APACyear {2024}}%
}]{%
dinov2}
\APACinsertmetastar {%
dinov2}%
\begin{APACrefauthors}%
Oquab, M.%
, Darcet, T.%
, Moutakanni, T.%
, Vo, H.V.%
, Szafraniec, M.%
, Khalidov, V.%
\BDBL {}Bojanowski, P.%
\end{APACrefauthors}%
\unskip\
\newblock
\APACrefYearMonthDay{2024}{}{}.
\newblock
{\BBOQ}\APACrefatitle {{DINO}v2: Learning Robust Visual Features without
  Supervision} {{DINO}v2: Learning robust visual features without
  supervision}.{\BBCQ}
\newblock
\APACjournalVolNumPages{Transactions on Machine Learning Research}{}{}{,}
\newblock
\begin{APACrefURL} {https://openreview.net/forum?id=a68SUt6zFt}
  \end{APACrefURL}
\newblock
\APACrefnote{Featured Certification}
\newblock

\newblock

\PrintBackRefs{\CurrentBib}

\bibitem [\protect \citeauthoryear {%
{PyTorch contributors}%
}{%
{PyTorch contributors}%
}{%
{\protect \APACyear {{\protect \bibnodate {}}}}%
}]{%
gru}
\APACinsertmetastar {%
gru}%
\begin{APACrefauthors}%
{PyTorch contributors}%
\end{APACrefauthors}%
\unskip\
\newblock
\APACrefYearMonthDay{{\protect \bibnodate {}}}{}{}.
\newblock
\APACrefbtitle {GRUCell.} {Grucell.}
\newblock
\APAChowpublished {PyTorch 2.6 documentation}.
\newblock
\begin{APACrefURL} [{21 October
  2026}]{https://docs.pytorch.org/docs/2.6/generated/torch.nn.GRUCell.html}
  \end{APACrefURL}
\PrintBackRefs{\CurrentBib}

\bibitem [\protect \citeauthoryear {%
Ruiz%
\ \protect \BOthers {.}}{%
Ruiz%
\ \protect \BOthers {.}}{%
{\protect \APACyear {2023}}%
}]{%
dreambooth}
\APACinsertmetastar {%
dreambooth}%
\begin{APACrefauthors}%
Ruiz, N.%
, Li, Y.%
, Jampani, V.%
, Pritch, Y.%
, Rubinstein, M.%
\BCBL {} Aberman, K.%
\end{APACrefauthors}%
\unskip\
\newblock
\APACrefYearMonthDay{2023}{{\APACmonth{06}}}{}.
\newblock
{\BBOQ}\APACrefatitle {{ DreamBooth: Fine Tuning Text-to-Image Diffusion Models
  for Subject-Driven Generation }} {{ DreamBooth: Fine Tuning Text-to-Image
  Diffusion Models for Subject-Driven Generation }}.{\BBCQ}
\newblock
 \APACrefbtitle {2023 IEEE/CVF Conference on Computer Vision and Pattern
  Recognition (CVPR)} {2023 ieee/cvf conference on computer vision and pattern
  recognition (cvpr)}\ (\BPG~22500-22510).
\newblock
\APACaddressPublisher{Los Alamitos, CA, USA}{IEEE Computer Society}.
\newblock
\begin{APACrefURL}
  {https://doi.ieeecomputersociety.org/10.1109/CVPR52729.2023.02155}
  \end{APACrefURL}
\PrintBackRefs{\CurrentBib}

\bibitem [\protect \citeauthoryear {%
Ryu%
\ \BBA {} Boyd%
}{%
Ryu%
\ \BBA {} Boyd%
}{%
{\protect \APACyear {2016}}%
}]{%
ryuboyd}
\APACinsertmetastar {%
ryuboyd}%
\begin{APACrefauthors}%
Ryu, E.%
\BCBT {}\ \BBA {} Boyd, S.%
\end{APACrefauthors}%
\unskip\
\newblock
\APACrefYearMonthDay{2016}{01}{}.
\newblock
{\BBOQ}\APACrefatitle {A PRIMER ON MONOTONE OPERATOR METHODS SURVEY} {A primer
  on monotone operator methods survey}.{\BBCQ}
\newblock
\APACjournalVolNumPages{Applied and computational mathematics}{15}{}{3-43,}
\newblock

\newblock

\PrintBackRefs{\CurrentBib}

\bibitem [\protect \citeauthoryear {%
She%
\ \protect \BOthers {.}}{%
She%
\ \protect \BOthers {.}}{%
{\protect \APACyear {2025}}%
}]{%
mosaic}
\APACinsertmetastar {%
mosaic}%
\begin{APACrefauthors}%
She, D.%
, Fu, S.%
, Liu, M.%
, Jin, Q.%
, Wang, H.%
, Liu, M.%
\BCBL {} Jiang, J.%
\end{APACrefauthors}%
\unskip\
\newblock
\APACrefYearMonthDay{2025}{}{}.
\newblock
\APACrefbtitle {MOSAIC: Multi-Subject Personalized Generation via
  Correspondence-Aware Alignment and Disentanglement.} {Mosaic: Multi-subject
  personalized generation via correspondence-aware alignment and
  disentanglement.}
\newblock
\begin{APACrefURL} {https://arxiv.org/abs/2509.01977} \end{APACrefURL}
\PrintBackRefs{\CurrentBib}

\bibitem [\protect \citeauthoryear {%
Tewel%
\ \protect \BOthers {.}}{%
Tewel%
\ \protect \BOthers {.}}{%
{\protect \APACyear {2024}}%
}]{%
consistory}
\APACinsertmetastar {%
consistory}%
\begin{APACrefauthors}%
Tewel, Y.%
, Kaduri, O.%
, Gal, R.%
, Kasten, Y.%
, Wolf, L.%
, Chechik, G.%
\BCBL {} Atzmon, Y.%
\end{APACrefauthors}%
\unskip\
\newblock
\APACrefYearMonthDay{2024}{{\APACmonth{07}}}{}.
\newblock
{\BBOQ}\APACrefatitle {Training-Free Consistent Text-to-Image Generation}
  {Training-free consistent text-to-image generation}.{\BBCQ}
\newblock
\APACjournalVolNumPages{ACM Trans. Graph.}{43}{4}{,}
\newblock
\begin{APACrefDOI} \doi{10.1145/3658157} \end{APACrefDOI}
\newblock
\begin{APACrefURL} {https://doi.org/10.1145/3658157} \end{APACrefURL}
\newblock

\newblock

\PrintBackRefs{\CurrentBib}

\bibitem [\protect \citeauthoryear {%
Wang%
, Fu%
, Huang%
, He%
\BCBL {}\ \BBA {} Jiang%
}{%
Wang%
\ \protect \BOthers {.}}{%
{\protect \APACyear {2025}}%
}]{%
msdiffusion}
\APACinsertmetastar {%
msdiffusion}%
\begin{APACrefauthors}%
Wang, X.%
, Fu, S.%
, Huang, Q.%
, He, W.%
\BCBL {} Jiang, H.%
\end{APACrefauthors}%
\unskip\
\newblock
\APACrefYearMonthDay{2025}{}{}.
\newblock
{\BBOQ}\APACrefatitle {{MS}-Diffusion: Multi-subject Zero-shot Image
  Personalization with Layout Guidance} {{MS}-diffusion: Multi-subject
  zero-shot image personalization with layout guidance}.{\BBCQ}
\newblock
 \APACrefbtitle {The Thirteenth International Conference on Learning
  Representations.} {The thirteenth international conference on learning
  representations.}
\newblock
\begin{APACrefURL} {https://openreview.net/forum?id=PJqP0wyQek}
  \end{APACrefURL}
\PrintBackRefs{\CurrentBib}

\bibitem [\protect \citeauthoryear {%
Wu%
\ \protect \BOthers {.}}{%
Wu%
\ \protect \BOthers {.}}{%
{\protect \APACyear {2025}}%
}]{%
uno}
\APACinsertmetastar {%
uno}%
\begin{APACrefauthors}%
Wu, S.%
, Huang, M.%
, Wu, W.%
, Cheng, Y.%
, Ding, F.%
\BCBL {} He, Q.%
\end{APACrefauthors}%
\unskip\
\newblock
\APACrefYearMonthDay{2025}{04}{}.
\newblock
\APACrefbtitle {Less-to-More Generalization: Unlocking More Controllability by
  In-Context Generation.} {Less-to-more generalization: Unlocking more
  controllability by in-context generation.}
\PrintBackRefs{\CurrentBib}

\bibitem [\protect \citeauthoryear {%
Xiao%
\ \protect \BOthers {.}}{%
Xiao%
\ \protect \BOthers {.}}{%
{\protect \APACyear {2024}}%
}]{%
omnigen}
\APACinsertmetastar {%
omnigen}%
\begin{APACrefauthors}%
Xiao, S.%
, Wang, Y.%
, Zhou, J.%
, Yuan, H.%
, Xing, X.%
, Yan, R.%
\BDBL {}Liu, Z.%
\end{APACrefauthors}%
\unskip\
\newblock
\APACrefYearMonthDay{2024}{09}{}.
\newblock
\APACrefbtitle {OmniGen: Unified Image Generation.} {Omnigen: Unified image
  generation.}
\PrintBackRefs{\CurrentBib}

\bibitem [\protect \citeauthoryear {%
Xie%
\ \protect \BOthers {.}}{%
Xie%
\ \protect \BOthers {.}}{%
{\protect \APACyear {2023}}%
}]{%
boxdiff}
\APACinsertmetastar {%
boxdiff}%
\begin{APACrefauthors}%
Xie, J.%
, Li, Y.%
, Huang, Y.%
, Liu, H.%
, Zhang, W.%
, Zheng, Y.%
\BCBL {} Shou, M.%
\end{APACrefauthors}%
\unskip\
\newblock
\APACrefYearMonthDay{2023}{10}{}.
\newblock
{\BBOQ}\APACrefatitle {BoxDiff: Text-to-Image Synthesis with Training-Free
  Box-Constrained Diffusion} {Boxdiff: Text-to-image synthesis with
  training-free box-constrained diffusion}.{\BBCQ}
\newblock
 (\BPG~7418-7427).
\PrintBackRefs{\CurrentBib}

\bibitem [\protect \citeauthoryear {%
Ye%
, Zhang%
, Liu%
, Han%
\BCBL {}\ \BBA {} Yang%
}{%
Ye%
\ \protect \BOthers {.}}{%
{\protect \APACyear {2023}}%
}]{%
ipadapter}
\APACinsertmetastar {%
ipadapter}%
\begin{APACrefauthors}%
Ye, H.%
, Zhang, J.%
, Liu, S.%
, Han, X.%
\BCBL {} Yang, W.%
\end{APACrefauthors}%
\unskip\
\newblock
\APACrefYearMonthDay{2023}{}{}.
\newblock
{\BBOQ}\APACrefatitle {IP-Adapter: Text Compatible Image Prompt Adapter for
  Text-to-Image Diffusion Models} {Ip-adapter: Text compatible image prompt
  adapter for text-to-image diffusion models}.{\BBCQ}
\newblock
\APACjournalVolNumPages{ArXiv}{abs/2308.06721}{}{,}
\newblock
\begin{APACrefURL} {https://api.semanticscholar.org/CorpusID:260886966}
  \end{APACrefURL}
\newblock

\newblock

\PrintBackRefs{\CurrentBib}

\bibitem [\protect \citeauthoryear {%
Zaheer%
\ \protect \BOthers {.}}{%
Zaheer%
\ \protect \BOthers {.}}{%
{\protect \APACyear {2017}}%
}]{%
deepsets}
\APACinsertmetastar {%
deepsets}%
\begin{APACrefauthors}%
Zaheer, M.%
, Kottur, S.%
, Ravanbakhsh, S.%
, Poczos, B.%
, Salakhutdinov, R.R.%
\BCBL {} Smola, A.%
\end{APACrefauthors}%
\unskip\
\newblock
\APACrefYearMonthDay{2017}{}{}.
\newblock
{\BBOQ}\APACrefatitle {Deep Sets} {Deep sets}.{\BBCQ}
\newblock
 I.~Guyon\ \BOthers {.}\ (\BEDS), \APACrefbtitle {Advances in Neural
  Information Processing Systems} {Advances in neural information processing
  systems}\ (\BVOL~30).
\newblock
\APACaddressPublisher{}{Curran Associates, Inc.}
\newblock
\begin{APACrefURL}
  {https://proceedings.neurips.cc/paper_files/paper/2017/file/f22e4747da1aa27e363d86d40ff442fe-Paper.pdf}
  \end{APACrefURL}
\PrintBackRefs{\CurrentBib}

\end{thebibliography}

\end{document}